%% file: iclr2027_conference.tex
\documentclass{article} 
\let\originaladdcontentsline\addcontentsline
\usepackage{iclr2027_conference,times}
\let\addcontentsline\originaladdcontentsline

\input{math_commands.tex}

\usepackage{hyperref}
\usepackage{url}
\usepackage{tcolorbox}
\usepackage{colortbl}
\usepackage{makecell}
\usepackage{multirow}
\usepackage{booktabs}
\usepackage{amsthm}
\usepackage{amssymb}
\usepackage{aliascnt}
\usepackage{bbm}
\usepackage{caption}
\usepackage[ruled,vlined,linesnumbered]{algorithm2e}
\newcommand{\rot}[1]{\rotatebox{90}{#1}}
\usepackage{mathtools}
\usepackage{titletoc}
\DeclarePairedDelimiter{\norm}{\lVert}{\rVert}
\DeclareMathOperator{\dist}{dist}
\DeclareMathOperator{\Span}{Span}

\newcommand\DoToC{%
  \startcontents[appendix]
  \printcontents[appendix]{}{1}{\setcounter{tocdepth}{2}\normalsize{\textbf{Appendix Contents}\par}\vskip3pt\hrule\vskip5pt}
  \vskip3pt\hrule\vskip5pt
}
\definecolor{clrOwn}{RGB}{83,74,183}
\definecolor{clrRoute}{RGB}{24,95,165}
\definecolor{clrCtrl}{RGB}{133,79,11}
\definecolor{clrOut}{RGB}{15,110,86}
\definecolor{clrGate}{RGB}{153,60,29}
\definecolor{clrComment}{RGB}{29,158,117}

\definecolor{moccolor}{HTML}{FFF3E6} 

\newcommand{\up}[1]{\textcolor{green!60!black}{\scriptsize$\uparrow$#1}}
\newcommand{\dn}[1]{\textcolor{red}{\scriptsize$\downarrow$#1}}
\colorlet{surfcolor}{blue!8}

\theoremstyle{plain}

\newtheorem{theorem}{Theorem}[section]

\newaliascnt{proposition}{theorem}
\newtheorem{proposition}[proposition]{Proposition}
\aliascntresetthe{proposition}

\newaliascnt{lemma}{theorem}

\aliascntresetthe{lemma}

\newaliascnt{corollary}{theorem}

\aliascntresetthe{corollary}

\theoremstyle{definition}
\newaliascnt{definition}{theorem}

\aliascntresetthe{definition}

\newaliascnt{assumption}{theorem}
\newtheorem{assumption}[assumption]{Assumption}
\aliascntresetthe{assumption}

\theoremstyle{remark}
\newaliascnt{remark}{theorem}
\newtheorem{remark}[remark]{Remark}
\aliascntresetthe{remark}

\DeclareMathOperator{\rank}{rank}

\usepackage{pifont}

\definecolor{boxline}{HTML}{0E8088}
\definecolor{boxground}{HTML}{B0E3E6}

\newtcolorbox{question}{
    colback=black!3,
    colframe=black!30,
    boxrule=0.35pt,
    arc=2pt,
    left=5pt,
    right=5pt,
    top=4pt,
    bottom=4pt,
    before skip=6pt,
    after skip=6pt
}

\newtcolorbox{bottleneckbox}{
    colback=orange!20,
    colframe=orange!25!black,
    boxrule=0.35pt,
    arc=2pt,
    left=5pt,
    right=5pt,
    top=4pt,
    bottom=4pt,
    before skip=6pt,
    after skip=6pt
}

\newtcolorbox{takeawaybox}{
    colback=cyan!15,
    colframe=cyan!25!black,
    boxrule=0.35pt,
    arc=2pt,
    left=5pt,
    right=5pt,
    top=4pt,
    bottom=4pt,
    before skip=6pt,
    after skip=6pt
}

\newtcolorbox{lessonbox}{
    colback=green!10,
    colframe=green!20!black,
    boxrule=0.35pt,
    arc=2pt,
    left=5pt,
    right=5pt,
    top=4pt,
    bottom=4pt,
    before skip=6pt,
    after skip=6pt
}
\usepackage{hyperref}
\usepackage{cleveref}
\usepackage{wrapfig}

\title{Rethinking State-Control Dynamics for Unified and Efficient Transformer Adaptation}

\author{
Duc-Anh Nguyen$^{1,2,\ddagger,\dagger}$,
Minh Phuc Truong$^{1}$,
Truong Nguyen$^{1}$,
Dinh Phung$^{1,3}$,
Toan Tran$^{1,4,\ddagger,\S}$
\\[4pt]
$^{1}$Qualcomm AI Research%
\thanks{Qualcomm AI Research is an initiative of Qualcomm Technologies, Inc. This work was conducted at Qualcomm Vietnam Company Limited.}
\quad
$^{2}$University of Virginia \quad
$^{3}$Monash University \\
$^{4}$Posts and Telecommunications Institute of Technology
\\[4pt]
$^{\ddagger}$Corresponding authors:
\texttt{nguyenducanh909.bkhn@gmail.com, toantm@ptit.edu.vn}
}

\iclrfinalcopy 

\usepackage{xcolor}

\newcommand{\da}[1]{{#1}}

\begin{document}

\maketitle
\begingroup
\renewcommand{\thefootnote}{\ensuremath{\dagger}}
\footnotetext{This work was primarily done during Duc-Anh's internship at Qualcomm.}
\renewcommand{\thefootnote}{\ensuremath{\S}}
\footnotetext{This work was done while Toan Tran was at Qualcomm.}
\endgroup

\begin{abstract}
State-based fine-tuning adapts pretrained models by injecting lightweight controls into model states, potentially reducing training memory. 
However, these controls generally cannot be merged into the pretrained weights and must be evaluated at every discretization step, limiting inference throughput and practical deployment. Existing approaches incur two avoidable overheads: (1) they employ fine-grained subblock-level discretization, which requires frequent control evaluation, and (2) they instantiate separate controls across layers, forcing multiple control features to share a single routing during communication, limiting adaptation flexibility. In this work, we introduce \textbf{SURF} (\textbf{S}imilarity-Guided \textbf{U}nified \textbf{R}outing of \textbf{F}eatures), a unified state-based adaptation framework that integrates coarse-grained discretization with similarity-guided routing of shared control features. SURF composes consecutive residual subblocks into layer-wise transitions, reducing control evaluations without altering the pretrained transformations. It then groups layers with similar representations and applies sparse, token-dependent routing over a shared pool of rank-one control features, enabling feature reuse across depth while preserving input-specific adaptation. Experiments on 34 datasets and 10 pretrained models show that SURF substantially narrows the inference-efficiency gap with mergeable weight-based methods while matching or outperforming existing state-based approaches at comparable training cost. These results highlight discretization granularity and control sharing as two key design principles for efficient state-based adaptation.
\end{abstract}

\input{section/introduction_ver2}

\input{section/motivation_ver7}
\input{section/methodology_ver14}
\input{section/experiments}
\input{section/related_work}

\input{section/conclusion}

\subsection*{AI use statement}


In this work, we used generative AI tools to assist in proof reasoning and to co-implement methods. We did not use generative AI tools to generate synthetic datasets, develop theoretical models or conceptual frameworks, formulate mathematical claims, provide critical ingredients for proving mathematical claims, propose or refine hypotheses, design or provide feedback on research methodology or experiments, assist with translation, clean or reformat datasets, support qualitative or thematic data analysis, or interpret results.

Additionally, we used generative AI tools to create or modify scientific figures or images, suggest experimental parameters, summarize or analyze existing literature, and edit the paper to improve readability. We reviewed all AI-assisted work. LLM-generated code was verified and tested for correctness by three authors, and each step of AI-assisted proofs was independently verified by two authors. We take responsibility for the final content of this work, including all text, claims, code, and artifacts produced with the aid of generative AI.


\subsection*{Ethics statement}

This work uses publicly available benchmark datasets and pretrained models and does not involve human subjects, personally identifiable information, or the collection of sensitive data. We are not aware of any specific ethical concerns arising from the methodology or experiments presented in this work.


\subsection*{Reproducibility statement}

We provide the implementation details, training configurations, hyperparameters, dataset and evaluation protocols, and additional ablations required to reproduce our experiments in the main paper and appendix. Complete derivations and proofs for the theoretical results are included in the appendix, together with detailed descriptions of the SURF grouping and routing procedures. An anonymous implementation with configuration files is provided in the supplementary materials to facilitate reproduction of the reported results.


\input{section/acknowledgement}
\nocite{nguyen_selective_2025}
\bibliography{references}
\bibliographystyle{iclr2027_conference}
\newpage
\appendix

\input{section/notation}
\input{section/appendix_theory_ver8}
\input{section/appendix_exp}

\end{document}

%% file: math_commands.tex
\usepackage{amsmath,amsfonts,bm}

\def\eqref#1{equation~\ref{#1}}

\def\1{\bm{1}}

\def\vzero{{\bm{0}}}

\def\va{{\bm{a}}}
\def\vb{{\bm{b}}}

\def\vd{{\bm{d}}}

\def\vh{{\bm{h}}}

\def\vt{{\bm{t}}}
\def\vu{{\bm{u}}}

\def\vw{{\bm{w}}}
\def\vx{{\bm{x}}}
\def\vy{{\bm{y}}}
\def\vz{{\bm{z}}}

\def\mA{{\bm{A}}}
\def\mB{{\bm{B}}}

\def\mI{{\bm{I}}}

\def\mR{{\bm{R}}}
\def\mS{{\bm{S}}}

\def\mU{{\bm{U}}}

\def\mW{{\bm{W}}}
\def\mX{{\bm{X}}}
\def\mY{{\bm{Y}}}

\DeclareMathAlphabet{\mathsfit}{\encodingdefault}{\sfdefault}{m}{sl}
\SetMathAlphabet{\mathsfit}{bold}{\encodingdefault}{\sfdefault}{bx}{n}

\newcommand{\R}{\mathbb{R}}



%% file: section/introduction_ver2.tex
\section{Introduction}
\label{sec:intro}

Fine-tuning foundation models is effective but costly because each task requires updating and storing a full model. Parameter-efficient fine-tuning (PEFT) reduces this burden by freezing the backbone and learning lightweight task-specific parameters. LoRA~\citep{hu2022lora} uses low-rank weight updates, while variants such as VeRA~\citep{kopiczko2023vera}, BinaryLoRA~\citep{zhang2024optimal}, MoLE~\citep{wu2024mixture}, DoRA~\citep{liu2024dora}, and MoDE \citep{ning2025mode} further improve the performance--efficiency trade-off. However, reducing the number of trainable parameters does not necessarily translate into comparable savings in activation memory or runtime. Because weight-based PEFT still retains intermediate activations for storage and backpropagation, lowering adapter rank may yield only modest memory savings; for example, halving DoRA's rank saves only $0.256$ GB on an 8B model~\citep{zhangweight}. In addition, most methods use layer-specific adapters, limiting information sharing across depth. MoLEx~\citep{teo2025molex} enables cross-layer interaction, but requires at least twice as many layer forward passes, leading to substantially higher computational cost as model depth and layer complexity increase.


These limitations motivate state-based fine-tuning, which adapts hidden states rather than model weights. Parallel Control~\citep{zhangweight} applies low-rank controls to hidden states, \da{potentially reducing training memory by avoiding some intermediate activations associated with weight-level adaptation},
 while Mixture-of-Control (MoC)~\citep{nguyen2026mixture} shares control information across layers to improve memory efficiency and adaptation quality. However, state controls cannot be merged into the pretrained weights and must be evaluated during every forward pass. Existing methods typically intervene after each attention and feed-forward subblock, causing inference overhead to scale with model depth. Moreover, MoC routes complete low-rank controls, forcing their constituent features to share one routing decision and limiting adaptation flexibility.

Together, these observations suggest that efficient state-based adaptation requires jointly reconsidering where state interventions are evaluated and how adaptation capacity is communicated across the remaining intervention sites. This distinguishes the problem from weight-based parameter sharing or feature routing. Because state-dependent controls cannot be merged into the pretrained weights, their placement directly determines inference overhead, raising the following research questions:

$(\boldsymbol{\mathcal{RQ}1})$ 
How can the inference throughput of existing state-based adaptation methods be improved while maintaining competitive training memory efficiency?

$(\boldsymbol{\mathcal{RQ}2})$ How should inter-layer communication be formulated to improve efficiency without compromising performance?

To address these questions, we introduce SURF (\textbf{S}imilarity-Guided \textbf{U}nified \textbf{R}outing of \textbf{F}eatures). SURF first replaces subblock-level discretization with coarser layer-wise transitions, directly reducing how often control is evaluated. It then measures hidden-state similarity in the pretrained model and groups consecutive layers with similar representations. Within each group, SURF evaluates a control only once and applies one intervention at the coarse-transition boundary. A sparse, token-dependent router selects rank-one features from a shared pool, enabling model-aware sharing across depth with input-dependent adaptation at the token level.  

Our contributions are summarized as follows:
\begin{itemize}
    \item We identify frequent control evaluations and control-level routing as two key bottlenecks in state-based methods. We then introduce \textbf{SURF}, a unified state-based adaptation framework that integrates coarse-grained control placement with similarity-guided layer grouping, and sparse token-dependent routing over shared rank-one control features.

    \item We theoretically characterize the intervention--capacity trade-off induced by coarse state-control discretization and establish when shared feature compression necessarily induces cross-group reuse.

    \item Across 10 pretrained architectures on 34 datasets spanning language, reasoning, vision, and time-series benchmarks, SURF achieves a favorable accuracy--efficiency trade-off, matching or outperforming existing state-based methods while improving inference throughput and maintaining competitive training costs.
\end{itemize}

%% file: section/motivation_ver7.tex
\section{Motivation}
\label{sec3:motivation}
We identify two sources of avoidable overhead of \da{the current} state-based fine-tuning \da{methods \citep{zhangweight,nguyen2026mixture}}: frequent control interventions and coarse adaptation sharing.

\begin{figure}[ht]
\vspace{-0.4cm}

\centering

\begin{minipage}[t]{0.55\linewidth}
\vspace{0.5pt}
\centering
\includegraphics[width=0.95\linewidth]{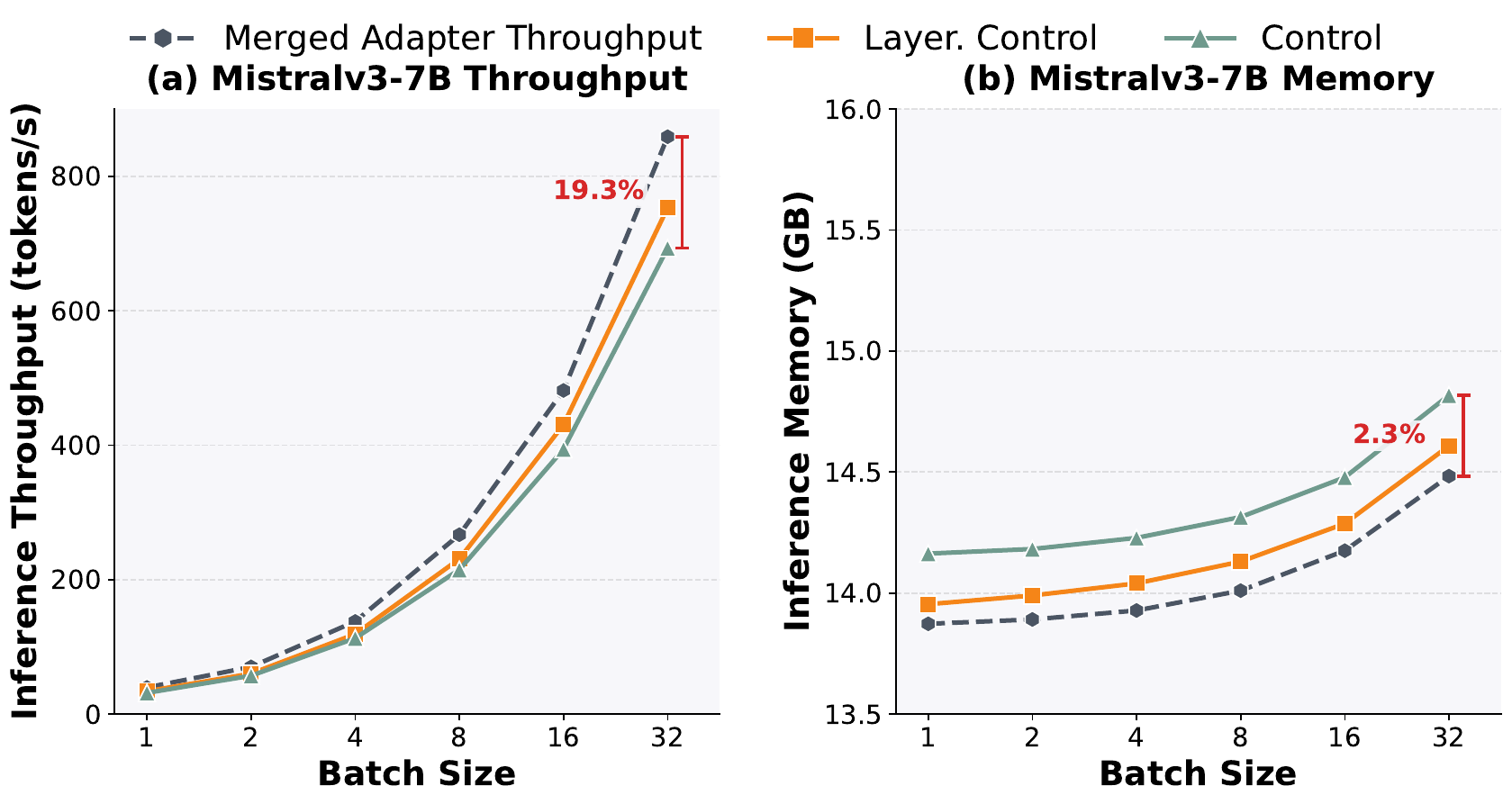}

\vspace{-2.2pt}
\caption{Inference throughput and memory comparison on Mistralv3-7B-Instruct across control granularities and the merged adapter.}
\label{fig:inference_throughput_memory_mistral}
\end{minipage}
\hfill
\begin{minipage}[t]{0.4\linewidth}
\centering
\captionof{table}{Average commonsense reasoning accuracy of subblock-level and Layerwise Control across four LLM backbones.}
\label{tab:control_granularity}

\renewcommand\arraystretch{1.8}

\resizebox{\linewidth}{!}{
\begin{tabular}{l|cc}
\Xhline{1.2pt}

\rowcolor{cyan!20}
\textbf{Model}
& \textbf{Control}
& \textbf{Layer. Control} \\
\Xhline{1.2pt}

LLaMA2-7B
& 79.6
& \textbf{79.8} \\

\rowcolor{gray!10}
Mistralv3-7B
& 83.1
& \textbf{84.5} \\

Gemma3-12B
& 83.7
& \textbf{85.7} \\

\rowcolor{gray!10}
Qwen2.5-14B
& 87.2
& \textbf{89.1} \\

\Xhline{1.2pt}
\end{tabular}
}

\end{minipage}
\vspace{-0.5cm}
\end{figure}

\subsection{Discretization as the Inference Bottleneck in State-Based Adaptation}
\label{sec:motivation_discretization}

Consider hidden states $\mX\in\R^{B\times m_X\times d}$, where $B$, $m_X$, and $d$ denote the batch size, sequence length, and hidden dimension, respectively. An $L$-layer Transformer has the total pretrained forward cost of 
$
\mathcal{O}\left(
LBm_X^2d + LBm_Xd^2 + LBm_X d d_{\mathrm{ff}}
\right).
$
A rank-$r$ state control $g(\mX)$ adds only $\mathcal{O}(SBm_Xdr)$ across $S$ intervention sites, which appears negligible since $r\ll d$. Nevertheless, subblock-level control incurs substantial throughput overhead. In \Cref{fig:inference_throughput_memory_mistral}, it intervenes after both attention and FFN modules ($S=2L$) at batch size $32$, reducing inference throughput by approximately $20\%$ relative to the merged weight-based baseline, while increasing peak inference memory by only $2.3\%$. The widening gap at larger batch sizes suggests that repeated control operations and activation movement, rather than FLOPs and peak memory alone, drive the slowdown. This raises a central question: \emph{``Do state-based methods intervene more frequently than necessary?''}
\paragraph{From subblock-level to layer-wise control.}
We treat each Transformer layer $\ell$ as a single frozen state transition with one layer-wise control:
\begin{align}
\vz_{\ell}
&=
\displaystyle \Phi_\ell(\vz_{\ell-1})
+ g_{\ell}(\vz_{\ell-1}),
\label{eq:layer-transition}
\end{align}
where $\Phi_\ell=\vz_{\ell-1}
+
\operatorname{Attn}_{\ell}(\vz_{\ell-1})
+
\operatorname{FFN}_{\ell}
\!\left(
\vz_{\ell-1}
+
\operatorname{Attn}_{\ell}(\vz_{\ell-1})
\right)$ is the complete frozen transition, and $g_{\ell}$ is its control (normalization operators and architecture-specific details are omitted for simplicity). This coarsening reduces the intervention count from approximately $2L$ to $L$ without modifying the frozen backbone. Under matched parameter budgets on $32$-layer Mistralv3-7B-Instruct, rank-$128$ Layer-wise Control consistently narrows the throughput gap to the merged baseline, retaining approximately $86$--$89\%$ of its throughput, compared with about $80\%$ for rank-$64$ subblock-level Control (\Cref{fig:inference_throughput_memory_mistral}(a)), while maintaining comparable peak inference memory to the merged baseline and improving downstream accuracy (\Cref{fig:inference_throughput_memory_mistral}(b), \Cref{tab:control_granularity}), indicating that subblock-level interventions may be unnecessarily frequent.

\subsection{Rethinking the Granularity of Control Communication}
\label{sec:motivation-communication}

Coarser discretization reduces state-based control evaluations but raises a complementary question: \textit{$``$How should adaptation information be shared across the remaining control sites?$"$}. Independent control limits adaptation capacity to individual depths, whereas cross-control communication allows useful task-specific information to be reused across states. Recent state-based approaches such as MoC \citep{nguyen2026mixture} support such sharing by routing among low-rank controllers. 

Given an input $\vx \in \R^d$, a rank-$r$ controller $g: \R^d \to \R^d$
can be decomposed as
\begin{equation}
g(\vx)
=
\mB \mA \vx
=
\sum_{q=1}^{r}
\vb_{q} \va_{q}^{\top}\vx,
\label{eq:motivation_2_2}
\end{equation}
where $\va_q$ and $\vb_q$ denote the $q$-th columns of $\mA^\top$ and $\mB$, respectively. Routing the entire controller therefore couples these components to the same communication decision, potentially limiting adaptation information reuse across control sites.

These observations motivate SURF’s two components: similarity-guided grouping to reduce control evaluations; and sparse, token-dependent routing over a shared pool of rank-one features.

%% file: section/methodology_ver14.tex
\section{Methodology}
\label{sec:method}
In this section, we develop a unified framework that addresses the two research questions mentioned in \Cref{sec:intro}, unifies existing state-based adaptation methods, and provides the theoretical basis. Detailed proofs are provided in Appendix, \Cref{app:theory}.

\begin{figure}
\vspace{-0.2in}
    \centering
    \includegraphics[width=0.9\linewidth]{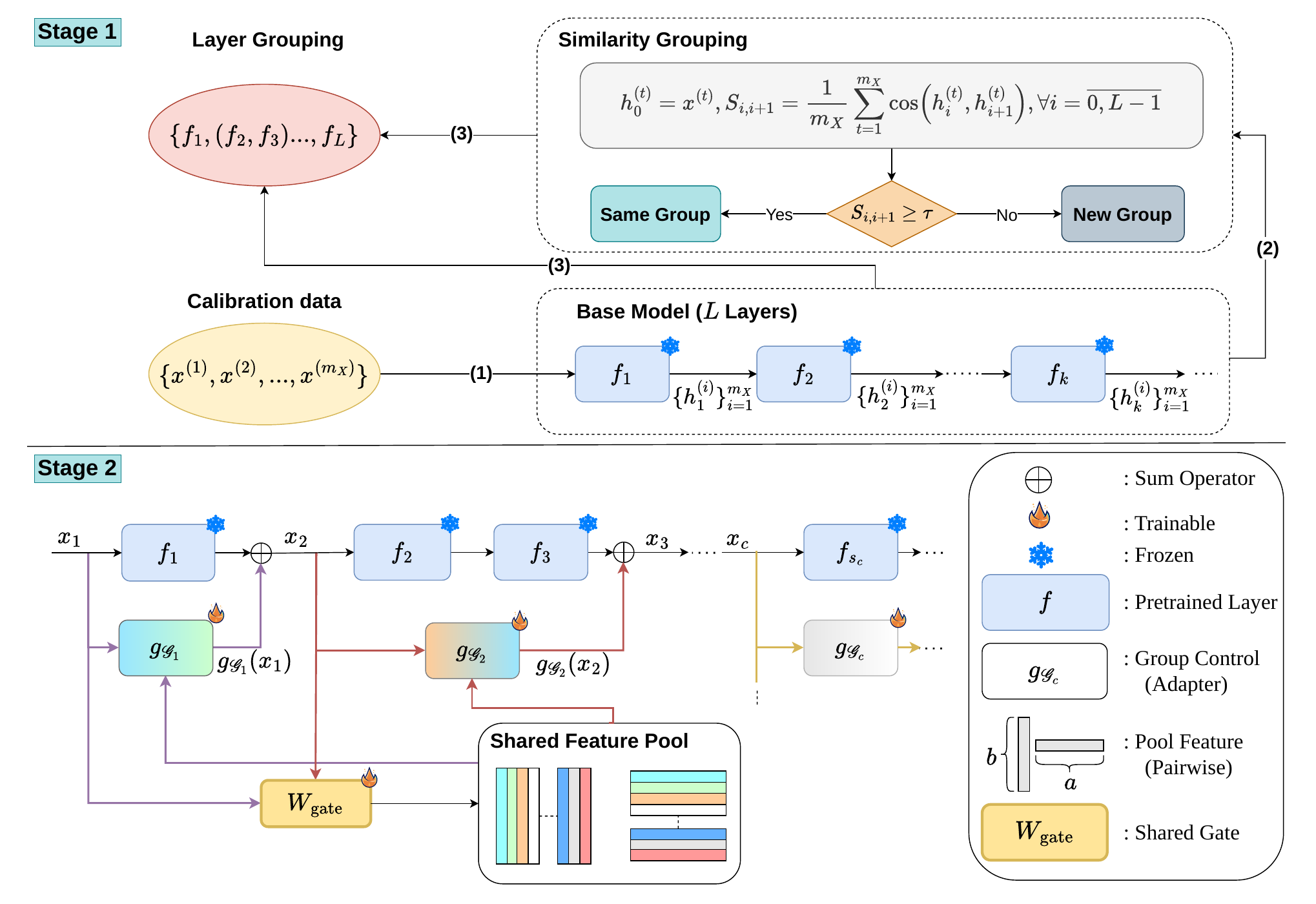}
    \caption{\textbf{SURF Architecture.} {\setlength{\fboxrule}{0.6pt}%
 \setlength{\fboxsep}{1.2pt}%
 \fcolorbox{boxline}{boxground}{\textbf{Stage 1}}} groups consecutive Transformer layers according to their pretrained hidden-state similarity and replaces fine-grained interventions with a single control evaluated at each group boundary. {\setlength{\fboxrule}{0.6pt}%
 \setlength{\fboxsep}{1.2pt}%
 \fcolorbox{boxline}{boxground}{\textbf{Stage 2}}} equips these group-level controls with a shared pool of rank-one adaptation features, where a sparse token-dependent router selects the features required for each group-entry state.}
    \label{fig:surf}
\vspace{-0.4cm}
\end{figure}

We introduce SURF, a model-aware framework consisting of two stages: \textbf{Stage 1}  groups layers by their pretrained model similarity, and \textbf{Stage 2}
 routes each group over a unified feature pool to incorporate cross-group sharing with group-specific adaptation (see \Cref{fig:surf} and Appendix \Cref{alg:surf} for more details).

\subsection{Stage 1: Similarity-Guided Layerwise Grouping}
\label{sec:surf-stage1}
SURF's Stage 1 reduces the frequency of state-dependent
interventions by grouping consecutive Transformer layers into coarser state transitions. To avoid task-specific boundary search during fine-tuning, we use pretrained representation similarity as a model-dependent grouping heuristic and evaluate it against alternative strategies in \Cref{sec:ablation}.

\paragraph{Population-level similarity and fixed grouping.}
Given an input sequence $\mX$ of length $m_{\mX}$. Let $\vh_i^{(0)}(\mX)=X$, $\vh_i^{(t)}(\mX)\in\mathbb{R}^d$ denote the representation of token $t$ after pretrained layer $i$, and $\hat{\vh}_i^{(t)}(\mX)  =
    \frac{\vh_i^{(t)}(\mX)} {\|\vh_i^{(t)}(\mX)\|_2}$. The population similarity between layers $i$ and $j$ is defined as
\begin{align}
    S_{i,j}
    =
    \mathbb{E}_{\mX\sim\mathcal{D}}
    \left[
        \frac{1}{m_{\mX}}
        \sum_{t=1}^{m_{\mX}}
        \left\langle
            \hat{\vh}_i^{(t)}(\mX),
            \hat{\vh}_j^{(t)}(\mX)
        \right\rangle
    \right].
    \label{eq:surf-population-similarity}
\end{align}
SURF estimates \Cref{eq:surf-population-similarity} once using a fixed
calibration set $\mathcal{D}_{\mathrm{cal}}\subset\mathcal{D}$, and keeps the resulting grouping unchanged throughout fine-tuning and inference. For each task, $\mathcal{D}_{\mathrm{cal}}$ contains 128 examples sampled once and held fixed across all experimental settings. \da{This calibration size is motivated by prior activation-based
calibration methods, such as Wanda \citep{sun2024simple} and
LayerMerge \citep{choudhry2025layermerge}. We further validate
this choice through calibration-size sensitivity and grouping-stability
analyses in \Cref{sec:ablation}.}

Given the similarity matrix $\mS$, each contiguous group
$\mathcal{G}_c=\{s_c,s_c+1,\ldots,e_c\}$ is constructed by
\begin{align}
    S_{j,j+1}\geq\tau,
    \qquad
    \forall j\in\{s_c,\ldots,e_c-1\}.
    \label{eq:surf-group-threshold}
\end{align}
A new group starts when this condition is violated. Higher  $\tau$ yields more conservative groups and more frequent
interventions, whereas lower $\tau$ permits larger groups and fewer control evaluations.
\paragraph{Geometric interpretation.}
From \Cref{eq:surf-population-similarity,eq:surf-group-threshold}, it follows that
\[
\mathbb{E}_{\mX\sim\mathcal D}\!\left[
\frac{1}{m_{\mX}}\sum_{t=1}^{m_{\mX}}
\left\|
\hat{\vh}^{(t)}_j(\mX)-\hat{\vh}^{(t)}_{j+1}(\mX)
\right\|_2^2
\right]
=
2(1-S_{j,j+1})
\le 2(1-\tau).
\]
Thus, the grouping criterion $\tau$ bounds the average normalized representation drift between adjacent
layers retained within a group. In practice, this criterion is evaluated on the calibration set and
does not directly characterize the approximation error induced by merging control interventions.

\paragraph{One control per coarse transition.}
For each group
$\mathcal{G}_c=\{s_c,\ldots,e_c\}$, define the frozen $c$-th group transition
    $F_c
    =
    \Phi_{e_c}\circ\cdots\circ\Phi_{s_c}.$
Given its group-entry state $\vx_c$, SURF performs
\begin{align}
\vx_{c+1}=F_c(\vx_c)
    +
    g_{\mathcal{G}_c}(\vx_c),
    \label{eq:group_coarse_transition}
\end{align}
where $g_{\mathcal{G}_c}$ is evaluated once at the group boundary.
Thus, a group containing $|\mathcal{G}_c|$ layers requires only one state-dependent control evaluation rather than one
intervention at every internal transition.

\paragraph{Intervention--capacity trade-off.}
We characterize the capacity required for a single group-boundary
control to represent the effect of multiple fine-grained interventions.
Following prior state-based  methods
\citep{zhangweight,nguyen2026mixture}, we consider low-rank controls for parameter efficiency.

\begin{theorem}[Coarse-Control Expressivity via Capacity Aggregation]
\label{thm:coarse_control_expressivity}
Consider a group $\mathcal G_c=\{s_c,\dots,e_c\}$ with $M_c:=|\mathcal G_c|$ and
fine-grained controlled dynamics
\begin{align}
    \vz_\ell=\Phi_\ell(\vz_{\ell-1})+g_\ell(\vz_{\ell-1}),
    \qquad
    g_\ell=\mB_\ell\psi_\ell,\quad \mB_\ell\in\R^{d\times r_\ell},
    \quad \ell\in\mathcal G_c,
    \label{eq:fine_dynamics}
\end{align}
initialized at $\vz_{s_c-1}=\vx_c$, and the frozen group transition $F_c=\Phi_{e_c}\circ\cdots\circ\Phi_{s_c}$. We compare fine-grained controls with a single group-boundary one.

\emph{(i) Linear case.} If every $\Phi_\ell$ and $\psi_\ell$ is linear, there
exists a single linear group-boundary control $g_{\mathcal G_c}$ with
$\rank(g_{\mathcal G_c})\le\sum_{\ell=s_c}^{e_c}r_\ell$ such that
$\vz_{e_c}=F_c(\vx_c)+g_{\mathcal G_c}(\vx_c)=\vx_{c+1}$ for every $\vx_c$.

\emph{(ii) Nonlinear case.} Let $\vx^0_\ell$ denote the frozen trajectory from
$\vx_c$. Assume that on a compact region around it, each $\Phi_\ell$ is $C^1$
with bounded, Lipschitz Jacobian and each control $g_\ell$ is $L_{g}^{\ell}$-Lipschitz, let
$\gamma:=\max_{\ell\in\mathcal G_c} \{\|g_\ell(\vx^0_{\ell-1})\|,\ L_{g}^{\ell}\}$ be the \emph{control strength}. Assume that $\gamma$ is sufficiently small, with
$J_\ell:=D\Phi_\ell(\vx^0_{\ell-1})$ and $J_{j:i}:=J_j\cdots J_i$, the propagated group-boundary control
\begin{align}
    g_{\mathcal G_c}(\vx_c)
    :=\sum_{\ell=s_c}^{e_c}J_{e_c:\ell+1}\,\mB_\ell\psi_\ell(\vx^0_{\ell-1}),
    \qquad
    \vx_{c+1}:=F_c(\vx_c)+g_{\mathcal G_c}(\vx_c)
    \label{eq:coarse_control}
\end{align}
lies, for each fixed input $\vx_c$, in an input-dependent subspace of dimension 
$\le \sum_{\ell=s_c}^{e_c}r_\ell$, and for
every threshold $\gamma_0>0$ there is a constant
$C_c=C_c(M_c,\Lambda,H,\gamma_0)$, independent of $\gamma$ and $\vx_c$, such that
\begin{align}
    \bigl\|\vz_{e_c}-\vx_{c+1}\bigr\|_2\;\le\;C_c\,\gamma^{2},
    \quad\text{for all }\gamma\le\gamma_0,
    \label{eq:coarse_gap_main}
\end{align}
where $\Lambda$ and $H$ bound the Jacobian and its Lipschitz modulus. Moreover, $C_c=0$ when $M_c=1$, and
$\norm{\vz_{e_c}-\vx_{c+1}}_2=O(\gamma^2)\to0$ as $\gamma\to0$.
\end{theorem}

\paragraph{Scope of the theoretical guarantee.} \Cref{thm:coarse_control_expressivity} characterizes an
intervention--capacity trade-off: fine-grained controls
can be consolidated exactly in linear dynamics and
approximately in smooth nonlinear dynamics under the stated assumptions. Notably, the Jacobian-transported control directions are input-dependent and need not form a globally fixed subspace.

\subsection{Stage 2: Mixture of Features (MoF) for Group-Level Routing}
\label{sec:surf-stage2}
Stage 2 routes each group over a shared pool of rank-one features, enabling cross-depth reuse and state-dependent specialization. Let
$\mA\in\mathbb{R}^{R\times d}$ and
$\mB\in\mathbb{R}^{d\times R}$
contain $R$ shared rank-one feature pairs
$\{(a_q,b_q)\}_{q=1}^{R}$, and let $\mW_{\mathrm{gate}}\in\mathbb{R}^{R\times d}$
be the shared router.
For each token state $\vx_c\in\mathbb{R}^{d}$ entering
$\mathcal{G}_c$, with feature budget $k_c\leq R$,
\textbf{Mixture-of-Features (MoF)} computes
\begin{equation}
g_{\mathcal{G}_c}(\vx_c)
=
\alpha \mB
\left(
\rho_c(\vx_c)\odot \mA\vx_c
\right)
=
\alpha
\sum_{q=1}^{R}
\rho_{c,q}(\vx_c)\,
\vb_{q} \va_{q}^{\top}\vx_c ,
\label{eq:surf-group-controller}
\end{equation}
where $\alpha$ are scaling hyperparameter and $\rho_{c,q}(\vx_c)
= \operatorname{softmax} \left(\operatorname{TopK}\left(\mW_{\mathrm{gate}}\vx_c,k_c \right) \right)_q
\in\mathbb{R}$. 
For simplicity, we set $\alpha$ default as 1 in all of our experiments, $\operatorname{TopK}(\vu,k_c)$ retains the $k_c$ largest entries of $\vu$ and masks all others to $-\infty$ before the softmax, so that $\rho_{c,q}(\vx_c)$ has exactly $k_c$ nonzero entries. Both the feature pool and router are shared across groups, while the routing pattern and feature budget vary across group-entry states.

\paragraph{Computational complexity.} MoF computes routing scores over \(R\) shared features, requiring \(\mathcal{O}(Bm_XdR)\) computation per group boundary. Evaluating the Top-\(k\) selected rank-one features adds \(\mathcal{O}(Bm_Xdk_c)\), yielding a total control complexity of \(\mathcal{O}(Bm_Xd(CR+\sum_c k_c))\) across $C$ groups. Although MoF introduces a higher per-boundary cost than a conventional low-rank control, SURF uses substantially fewer intervention boundaries (\(C\ll 2L\)); we evaluate the resulting throughput in \Cref{sec5:exp}.

\paragraph{Connection to \Cref{thm:coarse_control_expressivity}.}
Unlike the input-dependent Jacobian-based construction in \Cref{eq:coarse_control}, MoF uses a globally shared feature dictionary with sparse, input-dependent routing. Although the theorem provides no approximation guarantee for MoF, its intervention--capacity trade-off motivates our feature-allocation strategies, evaluated empirically
in \Cref{sec:ablation}.

\paragraph{\da{Number of Features per Group.}}
\da{Motivated by \Cref{thm:coarse_control_expressivity}, we consider two allocation schemes: \textbf{Fixed}, which assigns $k_c=k$, and \textbf{Adaptive}, which allocates $k_c=\min(k|G_c|,R)$. \textbf{Adaptive} increases the feature budget with group size, whereas \textbf{Fixed} maintains uniform capacity. We compare both schemes empirically in \Cref{sec:ablation}.}

SURF reduces control computation through fewer interventions and a compact shared feature pool, while feature-level routing enables state-dependent reuse across groups. A detailed comparison between SURF and existing state-based control frameworks is provided in Appendix \Cref{sec:appendix-state-based-relation}. We next establish when compression necessitates such reuse.

\begin{proposition}[Compression-Induced Feature Reuse]
\label{prop:compression-reuse}
Consider $C\geq 2$ control groups sharing a pool of $R$ features.
For a fixed routed token trajectory $(\vx_1,\ldots,\vx_C)$, let
$
    \mathcal{S}_c
    :=
    \operatorname{supp}\!\bigl(\rho_c(\vx_c)\bigr)
    \subseteq [R]$, where $[R] \coloneqq \{1,2,\ldots,R\}$ 
denote the active feature set of group $c$ with and 
    $|\mathcal{S}_c|=k_c$. Define the aggregate feature demand $K:=\sum_{c=1}^{C}k_c.$
Then we obtain
\begin{align}
    \sum_{m<n}
    |\mathcal{S}_m\cap\mathcal{S}_n|
    \geq
    \frac{K}{2}
    \left(
        \frac{K}{R}-1
    \right).
    \label{eq:compression-reuse-bound}
\end{align}
Consequently, if $R<K$, there is at least one feature reused across multiple groups. Moreover, letting $\bar{k}:=K/C$ denote the average feature budget, then 
\begin{align}
    \frac{1}{\binom{C}{2}}
    \sum_{m<n}
    \frac{|\mathcal{S}_m\cap\mathcal{S}_n|}{\bar{k}}
    \geq
    \frac{K/R-1}{C-1}.
    \label{eq:normalized-compression-reuse}
\end{align}
\end{proposition}


\Cref{prop:compression-reuse} shows that cross-group feature reuse is necessary when the aggregate feature demand exceeds the shared pool size ($K>R$); otherwise, reuse is learned rather than required. \Cref{eq:normalized-compression-reuse} quantifies budget-normalized overlap, and \Cref{app:add_exp} reports frequency-based reuse metrics under token-dependent routing.

%% file: section/experiments.tex
\section{Experiments}
\label{sec5:exp}
This section describes the experimental setup, reports the main results compared to Weight-FT and State-based baselines, and presents ablation studies. Additional results are provided in the Appendix. 

\subsection{Experimental Settings}
We evaluate SURF on eight commonsense-reasoning datasets using LLaMA2-7B~\citep{touvron2023llama}, Mistral-7B-Instruct~\citep{jiang2023mistral7b}, Gemma3-12B-Instruct~\citep{gemmateam2025gemma3technicalreport}, and Qwen2.5-14B-Instruct~\citep{qwen2025qwen25technicalreport}; 19 VTAB-1K~\citep{zhai2019large} tasks using ViT-Tiny and ViT-Base; three mathematical reasoning benchmarks using Qwen2.5-7B-Instruct \citep{qwen2025qwen25technicalreport}, Qwen3-30B-A3B-Instruct \citep{yang2025qwen3technicalreport}; and four long-term forecasting datasets~\citep{zhou2021informer,li2019enhancing} using GPT2 and GPT2-Large~\citep{radford2019language}. For simplicity, for instruction-tuned models, we use names with and without the ``Instruct'' suffix interchangeably throughout the paper. We compare our SURF with LoRA \citep{hu2022lora}, DoRA \citep{liu2024dora}, MoDE \citep{ning2025mode}, MoLEx \citep{teo2025molex}, Parallel Control \citep{zhangweight} (abbreviated as Control) and the recent MoC \citep{nguyen2026mixture}. For commonsense reasoning, vision, and mathematical reasoning tasks, we report accuracy across the eight reasoning benchmarks and 19 VTAB-1K datasets, respectively. For time-series forecasting, we evaluate performance using mean squared error (MSE) and mean absolute error (MAE), following standard forecasting protocols. Detailed datasets, models, and training configurations are provided in \Cref{subsec:datasets}.

\subsection{Main Results}
We use LoRA as the reference baseline; $\uparrow$ and $\downarrow$ denote improvement and degradation, respectively. Unless stated otherwise, we use the parameter-matched setting of SURF in subsequent experiments.

\begin{table*}[!t]
\vspace{-0.4cm}
\centering
\caption{Comparison on commonsense reasoning benchmarks.
Control$^{*}$ and MoC$^{*}$ results are taken from
\citet{zhangweight} and \citet{nguyen2026mixture},
respectively. Best results are in \textbf{bold}.
SURF is evaluated under reduced and matched parameter budgets.}
\label{tab:main_llm}
\renewcommand\tabcolsep{5pt}
\renewcommand\arraystretch{1.2}
\resizebox{\linewidth}{!}{
\begin{tabular}{c|l|c|ccccccccc|cc}
\Xhline{1.2pt}
\rowcolor{cyan!20}
\textbf{Model}
& \textbf{Method}
& \textbf{\% Params}
& \textbf{BoolQ}
& \textbf{PIQA}
& \textbf{SIQA}
& \textbf{HellaSwag}
& \textbf{WinoGrande}
& \textbf{ARC-e}
& \textbf{ARC-c}
& \textbf{OBQA}
& \textbf{Avg ($\uparrow$)}
& \makecell{\textbf{Time ($\downarrow$)} \textbf{(h)}}
& \makecell{\textbf{GPU Mem. ($\downarrow$)} \textbf{(GB)}}\\
\Xhline{1.2pt}

\multirow{8}{*}{\rotatebox{90}{LLaMA2-7B}}
& LoRA & 0.52
& 70.9 & 82.6 & 79.4
& 92.3 & 81.9 & 82.8
& 67.3 & 83.2 & 80.0
& 5.5 & 47.5\\

\cline{2-14}
\noalign{\vskip 0.1mm}

& \cellcolor{gray!10}DoRA
& \cellcolor{gray!10}0.53
& \cellcolor{gray!10}71.7\up{0.8}
& \cellcolor{gray!10}82.8\up{0.2}
& \cellcolor{gray!10}79.7\up{0.3}
& \cellcolor{gray!10}92.4\up{0.1}
& \cellcolor{gray!10}83.3\up{1.4}
& \cellcolor{gray!10}82.8\up{0.0}
& \cellcolor{gray!10}66.8\dn{0.5}
& \cellcolor{gray!10}79.0\dn{4.2}
& \cellcolor{gray!10}79.8\dn{0.2}
& \cellcolor{gray!10}10.7
& \cellcolor{gray!10}69.2\\

& MoDE & 0.53
& 70.4\dn{0.5}
& 81.6\dn{1.0}
& 79.5\up{0.1}
& 93.4\up{1.1}
& 81.9\up{0.0}
& 83.5\up{0.7}
& 69.5\up{2.2}
& 82.2\dn{1.0}
& 80.2\up{0.2}
& 8.7
& 56.6\\

& \cellcolor{gray!10}MoLEx
& \cellcolor{gray!10}0.53
& \cellcolor{gray!10}70.3\dn{0.6}
& \cellcolor{gray!10}82.6\up{0.0}
& \cellcolor{gray!10}79.3\dn{0.1}
& \cellcolor{gray!10}89.9\dn{2.4}
& \cellcolor{gray!10}78.5\dn{3.4}
& \cellcolor{gray!10}84.1\up{1.3}
& \cellcolor{gray!10}70.0\up{2.7}
& \cellcolor{gray!10}83.0\dn{0.2}
& \cellcolor{gray!10}79.7\dn{0.3}
& \cellcolor{gray!10}11.0
& \cellcolor{gray!10}76.9\\

& Control* & 0.50
& 72.3\up{1.4}
& 82.5\dn{0.1}
& 79.2\dn{0.2}
& 89.1\dn{3.2}
& 83.1\up{1.2}
& 83.0\up{0.2}
& 68.5\up{1.2}
& 79.0\dn{4.2}
& 79.6\dn{0.4}
& 4.0
& 42.6\\

& \cellcolor{gray!10}MoC*
& \cellcolor{gray!10}0.51
& \cellcolor{gray!10}71.8\up{0.9}
& \cellcolor{gray!10}83.2\up{0.6}
& \cellcolor{gray!10}79.6\up{0.2}
& \cellcolor{gray!10}93.3\up{1.0}
& \cellcolor{gray!10}\textbf{84.2}\up{2.3}
& \cellcolor{gray!10}83.6\up{0.8}
& \cellcolor{gray!10}68.6\up{1.3}
& \cellcolor{gray!10}80.4\dn{2.8}
& \cellcolor{gray!10}80.5\up{0.5}
& \cellcolor{gray!10}5.5
& \cellcolor{gray!10}47.6\\

\rowcolor{surfcolor}
\cellcolor{white} & SURF & 0.09
& 71.5\up{0.6}
& 81.6\dn{1.0}
& \textbf{80.3}\up{0.9}
& 93.2\up{0.9}
& 83.3\up{1.4}
& 84.6\up{1.8}
& 70.2\up{2.9}
& 81.6\dn{1.6}
& 80.8\up{0.8}
& 3.3
& 45.5\\

\rowcolor{surfcolor}
\cellcolor{white} & SURF & 0.50
& \textbf{72.5}\up{1.6}
& \textbf{83.7}\up{1.1}
& 80.0\up{0.6}
& \textbf{93.6}\up{1.3}
& 80.8\dn{1.1}
& \textbf{85.5}\up{2.7}
& \textbf{72.0}\up{4.7}
& \textbf{83.4}\up{0.2}
& \textbf{81.4}\up{1.4}
& 5.3
& 47.2\\
\hline

\multirow{8}{*}{\rotatebox{90}{Mistralv3-7B}}
& LoRA & 0.49
& 67.8 & 83.0 & 77.8
& 89.4 & 79.3 & 78.7
& 64.9 & 79.2 & 77.5
& 5.8 & 54.3\\

\cline{2-14}
\noalign{\vskip 0.1mm}

& \cellcolor{gray!10}DoRA
& \cellcolor{gray!10}0.50
& \cellcolor{gray!10}68.1\up{0.3}
& \cellcolor{gray!10}82.4\dn{0.6}
& \cellcolor{gray!10}77.7\dn{0.1}
& \cellcolor{gray!10}88.1\dn{1.3}
& \cellcolor{gray!10}78.7\dn{0.6}
& \cellcolor{gray!10}77.1\dn{1.6}
& \cellcolor{gray!10}64.3\dn{0.6}
& \cellcolor{gray!10}79.4\up{0.2}
& \cellcolor{gray!10}77.0\dn{0.5}
& \cellcolor{gray!10}9.5
& \cellcolor{gray!10}64.7\\

& MoDE & 0.50
& 72.6\up{4.8}
& 87.8\up{4.8}
& 80.0\up{2.2}
& 95.3\up{5.9}
& 86.2\up{6.9}
& 87.3\up{8.6}
& 77.5\up{12.6}
& 86.4\up{7.2}
& 84.1\up{6.6}
& 7.1
& 63.5\\

& \cellcolor{gray!10}MoLEx
& \cellcolor{gray!10}0.49
& \cellcolor{gray!10}69.5\up{1.7}
& \cellcolor{gray!10}83.5\up{0.5}
& \cellcolor{gray!10}77.9\up{0.1}
& \cellcolor{gray!10}89.4\up{0.0}
& \cellcolor{gray!10}82.2\up{2.9}
& \cellcolor{gray!10}80.1\up{1.4}
& \cellcolor{gray!10}67.6\up{2.7}
& \cellcolor{gray!10}81.0\up{1.8}
& \cellcolor{gray!10}78.9\up{1.4}
& \cellcolor{gray!10}10.0
& \cellcolor{gray!10}75.4\\

& Control* & 0.46
& 70.6\up{2.8}
& 86.9\up{3.9}
& 79.0\up{1.2}
& 94.2\up{4.8}
& 84.8\up{5.5}
& 87.9\up{9.2}
& 76.5\up{11.6}
& 84.8\up{5.6}
& 83.1\up{5.6}
& 4.0
& 53.2\\

& \cellcolor{gray!10}MoC*
& \cellcolor{gray!10}0.48
& \cellcolor{gray!10}74.2\up{6.4}
& \cellcolor{gray!10}88.9\up{5.9}
& \cellcolor{gray!10}81.0\up{3.2}
& \cellcolor{gray!10}95.6\up{6.2}
& \cellcolor{gray!10}\textbf{87.9}\up{8.6}
& \cellcolor{gray!10}88.9\up{10.2}
& \cellcolor{gray!10}79.5\up{14.6}
& \cellcolor{gray!10}87.8\up{8.6}
& \cellcolor{gray!10}85.5\up{8.0}
& \cellcolor{gray!10}6.0
& \cellcolor{gray!10}55.6\\

\rowcolor{surfcolor}
\cellcolor{white} & SURF & 0.23
& 73.8\up{6.0}
& \textbf{90.7}\up{7.7}
& 81.4\up{3.6}
& \textbf{96.0}\up{6.6}
& 86.9\up{7.6}
& 91.0\up{12.3}
& 81.1\up{16.2}
& 89.2\up{10.0}
& 86.3\up{8.8}
& 3.9
& 52.1\\

\rowcolor{surfcolor}
\cellcolor{white} & SURF & 0.46
& \textbf{74.9}\up{7.1}
& 90.1\up{7.1}
& \textbf{81.9}\up{4.1}
& \textbf{96.0}\up{6.6}
& 87.0\up{7.7}
& \textbf{91.5}\up{12.8}
& \textbf{81.3}\up{16.4}
& \textbf{90.2}\up{11.0}
& \textbf{86.6}\up{9.1}
& 6.0
& 54.9\\
\hline

\multirow{8}{*}{\rotatebox{90}{Gemma3-12B}}
& LoRA & 0.44
& 72.8 & 89.3 & 81.1
& 94.8 & 86.7 & 91.3
& 78.8 & 88.2 & 85.4
& 10.5 & 69.5\\

\cline{2-14}
\noalign{\vskip 0.1mm}

& \cellcolor{gray!10}DoRA
& \cellcolor{gray!10}0.45
& \cellcolor{gray!10}70.5\dn{2.3}
& \cellcolor{gray!10}89.1\dn{0.2}
& \cellcolor{gray!10}80.5\dn{0.6}
& \cellcolor{gray!10}94.9\up{0.1}
& \cellcolor{gray!10}\textbf{87.8}\up{1.1}
& \cellcolor{gray!10}91.0\dn{0.3}
& \cellcolor{gray!10}81.2\up{2.4}
& \cellcolor{gray!10}88.6\up{0.4}
& \cellcolor{gray!10}85.4\up{0.0}
& \cellcolor{gray!10}19.7
& \cellcolor{gray!10}114.5\\

& MoDE & 0.41
& 72.8\up{0.0}
& 88.0\dn{1.3}
& 78.1\dn{3.0}
& 91.2\dn{3.6}
& 83.0\dn{3.7}
& 95.8\up{4.5}
& 88.3\up{9.5}
& 89.2\up{1.0}
& 85.8\up{0.4}
& 11.8
& 101.5\\

& \cellcolor{gray!10}MoLEx
& \cellcolor{gray!10}0.45
& \cellcolor{gray!10}72.4\dn{0.4}
& \cellcolor{gray!10}88.7\dn{0.6}
& \cellcolor{gray!10}80.9\dn{0.2}
& \cellcolor{gray!10}\textbf{95.3}\up{0.5}
& \cellcolor{gray!10}86.7\up{0.0}
& \cellcolor{gray!10}91.5\up{0.2}
& \cellcolor{gray!10}81.3\up{2.5}
& \cellcolor{gray!10}88.8\up{0.6}
& \cellcolor{gray!10}85.7\up{0.3}
& \cellcolor{gray!10}13.0
& \cellcolor{gray!10}117.8\\

& Control & 0.39
& 72.6\dn{0.2}
& 86.1\dn{3.2}
& 79.6\dn{1.5}
& 93.2\dn{1.6}
& 85.3\dn{1.4}
& 88.8\dn{2.5}
& 77.7\dn{1.1}
& 86.0\dn{2.2}
& 83.7\dn{1.7}
& 8.3
& 66.7\\

& \cellcolor{gray!10}MoC
& \cellcolor{gray!10}0.40
& \cellcolor{gray!10}71.3\dn{1.5}
& \cellcolor{gray!10}87.6\dn{1.7}
& \cellcolor{gray!10}\textbf{82.0}\up{0.9}
& \cellcolor{gray!10}95.1\up{0.3}
& \cellcolor{gray!10}86.7\up{0.0}
& \cellcolor{gray!10}91.5\up{0.2}
& \cellcolor{gray!10}83.2\up{4.4}
& \cellcolor{gray!10}88.4\up{0.2}
& \cellcolor{gray!10}85.7\up{0.3}
& \cellcolor{gray!10}11.7
& \cellcolor{gray!10}70.0\\

\rowcolor{surfcolor}
\cellcolor{white} & SURF & 0.13
& \textbf{75.0}\up{2.2}
& \textbf{89.9}\up{0.6}
& 79.6\dn{1.5}
& 93.8\dn{1.0}
& 84.1\dn{2.6}
& \textbf{96.0}\up{4.7}
& 87.2\up{8.4}
& 89.6\up{1.4}
& \textbf{86.9}\up{1.5}
& 7.9
& 67.6\\

\rowcolor{surfcolor}
\cellcolor{white} & SURF & 0.39
& 74.5\up{1.7}
& 89.4\up{0.1}
& 78.9\dn{2.2}
& 92.8\dn{2.0}
& 83.6\dn{3.1}
& 95.8\up{4.5}
& \textbf{89.2}\up{10.4}
& \textbf{89.8}\up{1.6}
& 86.8\up{1.4}
& 8.5
& 69.8\\
\hline

\multirow{8}{*}{\rotatebox{90}{Qwen2.5-14B}}
& LoRA & 0.43
& 72.9 & 88.0 & 80.7
& 94.4 & 87.3 & 92.8
& 85.8 & 93.6 & 86.9
& 7.9 & 60.9\\

\cline{2-14}
\noalign{\vskip 0.1mm}

& \cellcolor{gray!10}DoRA
& \cellcolor{gray!10}0.44
& \cellcolor{gray!10}73.8\up{0.9}
& \cellcolor{gray!10}88.8\up{0.8}
& \cellcolor{gray!10}81.5\up{0.8}
& \cellcolor{gray!10}95.6\up{1.2}
& \cellcolor{gray!10}88.2\up{0.9}
& \cellcolor{gray!10}94.3\up{1.5}
& \cellcolor{gray!10}86.6\up{0.8}
& \cellcolor{gray!10}89.0\dn{4.6}
& \cellcolor{gray!10}87.2\up{0.3}
& \cellcolor{gray!10}14.0
& \cellcolor{gray!10}90.4\\

& MoDE & 0.43
& 74.6\up{1.7}
& 92.0\up{4.0}
& 82.3\up{1.6}
& 96.2\up{1.8}
& 87.8\up{0.5}
& 97.5\up{4.7}
& 93.2\up{7.4}
& 94.2\up{0.6}
& 89.7\up{2.8}
& 14.3
& 97.8\\

& \cellcolor{gray!10}MoLEx
& \cellcolor{gray!10}0.43
& \cellcolor{gray!10}73.4\up{0.5}
& \cellcolor{gray!10}89.8\up{1.8}
& \cellcolor{gray!10}81.7\up{1.0}
& \cellcolor{gray!10}95.3\up{0.9}
& \cellcolor{gray!10}88.2\up{0.9}
& \cellcolor{gray!10}94.1\up{1.3}
& \cellcolor{gray!10}86.7\up{0.9}
& \cellcolor{gray!10}91.2\dn{2.4}
& \cellcolor{gray!10}87.6\up{0.7}
& \cellcolor{gray!10}19.4
& \cellcolor{gray!10}116.3\\

& Control* & 0.43
& 72.8\dn{0.1}
& 88.8\up{0.8}
& 81.3\up{0.6}
& 94.6\up{0.2}
& 87.5\up{0.2}
& 94.4\up{1.6}
& 86.9\up{1.1}
& 91.2\dn{2.4}
& 87.2\up{0.3}
& 6.5
& 58.7\\

& \cellcolor{gray!10}MoC*
& \cellcolor{gray!10}0.43
& \cellcolor{gray!10}75.5\up{2.6}
& \cellcolor{gray!10}91.8\up{3.8}
& \cellcolor{gray!10}82.4\up{1.7}
& \cellcolor{gray!10}\textbf{96.8}\up{2.4}
& \cellcolor{gray!10}\textbf{91.0}\up{3.7}
& \cellcolor{gray!10}96.6\up{3.8}
& \cellcolor{gray!10}90.2\up{4.4}
& \cellcolor{gray!10}96.4\up{2.8}
& \cellcolor{gray!10}90.1\up{3.2}
& \cellcolor{gray!10}8.0
& \cellcolor{gray!10}61.3\\

\rowcolor{surfcolor}
\cellcolor{white} & SURF & 0.14
& \textbf{76.8}\up{3.9}
& \textbf{93.3}\up{5.3}
& 82.4\up{1.7}
& 96.5\up{2.1}
& 90.3\up{3.0}
& 97.3\up{4.5}
& 92.7\up{6.9}
& \textbf{96.8}\up{3.2}
& \textbf{90.8}\up{3.9}
& 6.2
& 60.4\\

\rowcolor{surfcolor}
\cellcolor{white} & SURF & 0.43
& 76.0\up{3.1}
& 93.0\up{5.0}
& \textbf{83.2}\up{2.5}
& 96.6\up{2.2}
& 89.7\up{2.4}
& \textbf{97.7}\up{4.9}
& \textbf{93.4}\up{7.6}
& \textbf{96.8}\up{3.2}
& \textbf{90.8}\up{3.9}
& 6.6
& 62.0\\

\Xhline{1.2pt}
\end{tabular}
}

\vspace{-0.2cm}
\end{table*}

\begin{figure}
    \centering
    \includegraphics[width=0.94\linewidth]{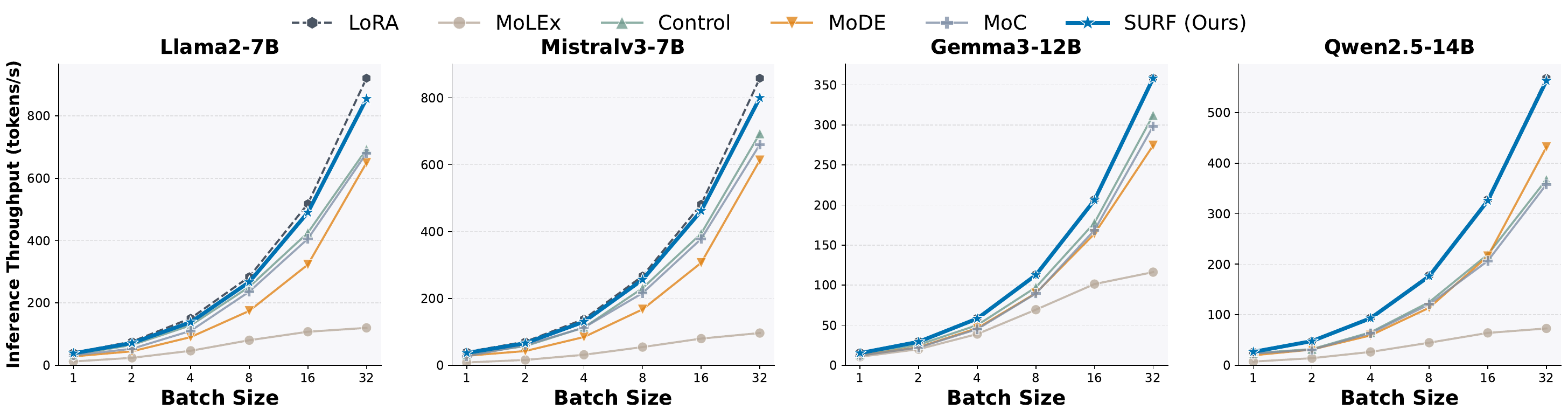}
    \caption{Inference Throughput of SURF compared to prior methods across LLMs and batch size.}
    \label{fig:inference_throughput}
\vspace{-0.35cm}    
\end{figure}

\paragraph{Language Tasks.}
\Cref{tab:main_llm} shows that SURF achieves the best average performance across four LLM backbones \& eight commonsense reasoning benchmarks. Under reduced and matched parameter budgets, it outperforms LoRA by $1.4\%$--$9.1\%$ and the strongest baseline, MoC, by $0.7\%$--$1.2\%$. On Gemma3-12B-Instruct and Qwen2.5-14B-Instruct, SURF achieves comparable averages ($86.9$ and $90.8$) with approximately $3\times$ fewer trainable parameters, highlighting the benefits of feature-level capacity reuse. SURF also improves inference efficiency while remaining competitive in training cost: grouping increases throughput over state-based methods, especially at scale (\Cref{fig:inference_throughput}), and single-token decoding latency remains close to the merged weight-based baseline (\Cref{app:add_exp}). Overall, SURF balances adaptation quality, parameter efficiency, and computational efficiency.

\paragraph{Training Memory Analysis.}
Isolating Stage 1 reduces peak training memory by 7.0 GB and 3.0 GB relative to LoRA on LLaMA2-7B and
Mistralv3-7B-Instruct, respectively. Adding MoF improves adaptation accuracy while bringing peak training
memory close to LoRA. Detailed stage-wise and parameter-scaling analyses are provided in \Cref{tab:stage1_memory,tab:memory_scaling}.

\begin{table*}[h]
\centering

\begin{minipage}[t]{0.47\textwidth}
\vspace{0pt}
\centering
\caption{\da{Comparison on mathematical reasoning benchmarks over three seeds (mean $\pm$ std.).}}
\label{tab:reasoning_qwen}
\renewcommand\tabcolsep{4pt}
\renewcommand\arraystretch{1.5}
\resizebox{\linewidth}{!}{
\begin{tabular}{l|l|cccc}
\Xhline{1.2pt}
\rowcolor{cyan!20}
\textbf{Model}
& \textbf{Method}
& \textbf{MATH-500}
& \textbf{AMC23}
& \textbf{GSM8K}
& \textbf{Avg.} ($\uparrow$) \\
\Xhline{1.2pt}

\multirow{4}{*}{\makecell{Qwen2.5-7B\\-Instruct}}
& LoRA
& $\mathbf{52.3 \pm 1.5}$
& $40.8 \pm 1.4$
& $88.2 \pm 0.8$
& $60.4 \pm 1.0$ \\

\cline{2-6}
\noalign{\vskip 0.1mm}

& \cellcolor{gray!10}Control
& \cellcolor{gray!10}$50.9 \pm 3.2$
& \cellcolor{gray!10}$40.8 \pm 3.8$
& \cellcolor{gray!10}$87.9 \pm 3.1$
& \cellcolor{gray!10}$59.9 \pm 3.1$ \\

& MoC
& $51.3 \pm 0.4$
& $38.3 \pm 5.2$
& $\mathbf{88.9 \pm 1.9}$
& $59.5 \pm 1.3$ \\

& \cellcolor{surfcolor}\textbf{SURF}
& \cellcolor{surfcolor}$52.1 \pm 0.8$
& \cellcolor{surfcolor}$\mathbf{43.3 \pm 5.8}$
& \cellcolor{surfcolor}$88.2 \pm 1.4$
& \cellcolor{surfcolor}$\mathbf{61.2 \pm 1.7}$ \\

\hline

\multirow{4}{*}{\makecell{Qwen3-30B-\\A3B-Instruct}}
& LoRA
& $62.5 \pm 0.4$
& $66.7 \pm 10.1$
& $94.1 \pm 0.2$
& $74.4 \pm 3.3$ \\

\cline{2-6}
\noalign{\vskip 0.1mm}

& \cellcolor{gray!10}Control
& \cellcolor{gray!10}$62.7 \pm 1.7$
& \cellcolor{gray!10}$65.8 \pm 9.5$
& \cellcolor{gray!10}$93.1 \pm 1.4$
& \cellcolor{gray!10}$73.9 \pm 4.2$ \\

& MoC
& $62.1 \pm 1.2$
& $69.2 \pm 3.8$
& $93.0 \pm 1.3$
& $74.7 \pm 1.3$ \\

& \cellcolor{surfcolor}\textbf{SURF}
& \cellcolor{surfcolor}$\mathbf{63.6 \pm 0.4}$
& \cellcolor{surfcolor}$\mathbf{73.3 \pm 3.8}$
& \cellcolor{surfcolor}$\mathbf{94.6 \pm 0.3}$
& \cellcolor{surfcolor}$\mathbf{77.2 \pm 1.2}$ \\
\Xhline{1.2pt}
\end{tabular}
}
\end{minipage}
\hfill%
\begin{minipage}[t]{0.5\textwidth}
\vspace{0pt}
\centering
\caption{Comparison on Long-Term Time-Series Forecasting (MSE/MAE).}
\label{tab:timeseries_gpt2}
\renewcommand\tabcolsep{4pt}
\renewcommand\arraystretch{1.56}
\resizebox{\linewidth}{!}{
\begin{tabular}{l|l|ccccc}
\Xhline{1.2pt}
\rowcolor{cyan!20}
\textbf{Model}
& \textbf{Method}
& \textbf{ETTh1}
& \textbf{ETTm1}
& \textbf{ECL}
& \textbf{Weather}
& \textbf{Avg} ($\downarrow$) \\
\Xhline{1.2pt}

\multirow{4}{*}{GPT2}
& LoRA
& 0.443/0.441
& 0.356/0.386
& 0.165/0.258
& 0.231/0.268
& 0.299/0.338 \\

& \cellcolor{gray!10}Control
& \cellcolor{gray!10}0.441/0.437
& \cellcolor{gray!10}0.357/0.387
& \cellcolor{gray!10}0.163/0.257
& \cellcolor{gray!10}0.231/0.269
& \cellcolor{gray!10}0.298/0.337 \\

& MoC
& 0.434/0.434
& 0.358/0.385
& 0.165/0.258
& 0.244/0.276
& 0.300/0.338 \\

& \cellcolor{surfcolor}\textbf{SURF}
& \cellcolor{surfcolor}\textbf{0.417/0.425}
& \cellcolor{surfcolor}\textbf{0.345/0.374}
& \cellcolor{surfcolor}\textbf{0.162/0.255}
& \cellcolor{surfcolor}\textbf{0.226/0.264}
& \cellcolor{surfcolor}\textbf{0.287/0.329} \\

\hline

\multirow{4}{*}{\makecell{GPT2-\\Large}}
& LoRA
& 0.457/0.453
& 0.379/0.401
& 0.167/0.262
& 0.275/0.294
& 0.319/0.353 \\

& \cellcolor{gray!10}Control
& \cellcolor{gray!10}0.446/0.444
& \cellcolor{gray!10}0.380/0.401
& \cellcolor{gray!10}0.165/0.260
& \cellcolor{gray!10}0.261/0.289
& \cellcolor{gray!10}0.313/0.349 \\

& MoC
& 0.469/0.461
& 0.375/0.399
& 0.169/0.264
& 0.256/0.288
& 0.317/0.353 \\

& \cellcolor{surfcolor}\textbf{SURF}
& \cellcolor{surfcolor}\textbf{0.427/0.429}
& \cellcolor{surfcolor}\textbf{0.360/0.390}
& \cellcolor{surfcolor}\textbf{0.160/0.255}
& \cellcolor{surfcolor}\textbf{0.230/0.268}
& \cellcolor{surfcolor}\textbf{0.294/0.335} \\

\Xhline{1.2pt}
\end{tabular}
}
\end{minipage}%

\vspace{-0.35cm}
\end{table*}

\paragraph{\da{Reasoning Tasks.}}
\da{We further evaluate SURF against LoRA, Control, and MoC on three challenging mathematical reasoning benchmarks: MATH-500, AMC23, and GSM8K. Across multiple random seeds, SURF achieves the highest mean accuracy on both Qwen2.5-7B-Instruct and Qwen3-30B-A3B-Instruct (\Cref{tab:reasoning_qwen}), outperforming LoRA by 0.8 and 2.8 percentage points, and the strongest competing baseline by 0.8 and 2.5 points on the two backbones, respectively. These consistent improvements across model scales demonstrate the effectiveness of state communication, feature-level sharing, and similarity-guided grouping for mathematical reasoning.}

\paragraph{Time-Series Tasks.}
We compare SURF against LoRA, Control, and MoC on long-term time-series forecasting across four datasets and two pretrained models. As shown in \Cref{tab:timeseries_gpt2}, SURF consistently achieves lower MSE and MAE than all baselines, further demonstrating its effectiveness as a general state-based adaptation framework across diverse modalities and task structures.

\begin{wraptable}{r}{8.5cm}
\vspace{-0.4cm}
\centering
\caption{Comparison on VTAB-style benchmarks.}
\label{tab:vtab_vit}
\renewcommand\tabcolsep{3pt}
\renewcommand\arraystretch{1.1}
\resizebox{1.0\linewidth}{!}{
\begin{tabular}{c|l|cccc|cc}
\Xhline{1.2pt}
\rowcolor{cyan!20}
\textbf{Model} & \textbf{Method} 
& \textbf{Natural} ($\uparrow$) 
& \textbf{Specialized} ($\uparrow$) 
& \textbf{Structured} ($\uparrow$) 
& \textbf{Avg} ($\uparrow$) 
& \textbf{Time (m)} ($\downarrow$)
& \textbf{GPU Mem. (GB)} ($\downarrow$)\\
\Xhline{1.2pt}

\multirow{7}{*}{\makecell{ViT-\\Tiny}}

& LoRA 
& 65.8 & 84.4 & 47.3 & 61.9 & 1.2 & 4.2 \\

\cline{2-8}
\noalign{\vskip 0.1mm}

& \cellcolor{gray!10}DoRA 
& \cellcolor{gray!10}66.3\up{0.5} 
& \cellcolor{gray!10}85.1\up{0.7} 
& \cellcolor{gray!10}46.4\dn{0.9} 
& \cellcolor{gray!10}61.9\up{0.0} 
& \cellcolor{gray!10}1.6\dn{0.4} 
& \cellcolor{gray!10}8.1\dn{3.9} \\

& MoDE 
& 66.9\up{1.1}
& 83.4\dn{1.0}
& 47.4\up{0.1}
& 62.2\up{0.3}
& 1.5\dn{0.3}
& 7.5\dn{3.3} \\

& \cellcolor{gray!10}MoLEx 
& \cellcolor{gray!10}66.1\up{0.3} 
& \cellcolor{gray!10}\textbf{85.5}\up{1.1} 
& \cellcolor{gray!10}46.3\dn{1.0} 
& \cellcolor{gray!10}61.8\dn{0.1} 
& \cellcolor{gray!10}2.4\dn{1.2} 
& \cellcolor{gray!10}10.6\dn{6.4} \\

& Control 
& 66.1\up{0.3} 
& 84.6\up{0.2} 
& 45.8\dn{1.5} 
& 61.5\dn{0.4} 
& 0.8\up{0.4} 
& 2.1\up{2.1} \\

& \cellcolor{gray!10}MoC 
& \cellcolor{gray!10}68.5\up{2.7} 
& \cellcolor{gray!10}82.6\dn{1.8} 
& \cellcolor{gray!10}46.0\dn{1.3} 
& \cellcolor{gray!10}62.0\up{0.1} 
& \cellcolor{gray!10}1.1\up{0.1} 
& \cellcolor{gray!10}2.4\up{1.8} \\

& \cellcolor{surfcolor}\textbf{SURF}
& \cellcolor{surfcolor}\textbf{69.4}\up{3.6}
& \cellcolor{surfcolor}\textbf{85.5}\up{1.1}
& \cellcolor{surfcolor}\textbf{49.3}\up{2.0}
& \cellcolor{surfcolor}\textbf{64.3}\up{2.4}
& \cellcolor{surfcolor}0.9\up{0.3}
& \cellcolor{surfcolor}2.1\up{2.1} \\

\hline

\multirow{7}{*}{\makecell{ViT-\\Base}}

& LoRA 
& 79.4 & 87.0 & 51.9 & 69.4 & 2.6 & 18.6 \\

\cline{2-8}
\noalign{\vskip 0.1mm}

& \cellcolor{gray!10}DoRA 
& \cellcolor{gray!10}79.0\dn{0.4} 
& \cellcolor{gray!10}86.4\dn{0.6} 
& \cellcolor{gray!10}51.3\dn{0.6} 
& \cellcolor{gray!10}68.9\dn{0.5} 
& \cellcolor{gray!10}6.7\dn{4.1} 
& \cellcolor{gray!10}33.1\dn{14.5} \\

& MoDE 
& 79.4\up{0.0}
& 87.3\up{0.3}
& 49.7\dn{2.2}
& 68.5\dn{0.9}
& 6.4\dn{3.8}
& 29.5\dn{10.9} \\

& \cellcolor{gray!10}MoLEx 
& \cellcolor{gray!10}79.1\dn{0.3} 
& \cellcolor{gray!10}87.5\up{0.5} 
& \cellcolor{gray!10}49.9\dn{2.0} 
& \cellcolor{gray!10}68.6\dn{0.8} 
& \cellcolor{gray!10}8.5\dn{5.9} 
& \cellcolor{gray!10}36.7\dn{18.1} \\

& Control 
& 78.8\dn{0.6} 
& 88.1\up{1.1} 
& 51.1\dn{0.8} 
& 69.1\dn{0.3} 
& 1.9\up{0.7} 
& 10.8\up{7.8} \\

& \cellcolor{gray!10}MoC 
& \cellcolor{gray!10}80.2\up{0.8} 
& \cellcolor{gray!10}87.3\up{0.3} 
& \cellcolor{gray!10}51.4\dn{0.5} 
& \cellcolor{gray!10}69.6\up{0.2} 
& \cellcolor{gray!10}2.2\up{0.4} 
& \cellcolor{gray!10}10.9\up{7.7} \\

& \cellcolor{surfcolor}\textbf{SURF}
& \cellcolor{surfcolor}\textbf{80.3}\up{0.9}
& \cellcolor{surfcolor}\textbf{88.5}\up{1.5}
& \cellcolor{surfcolor}\textbf{54.1}\up{2.2}
& \cellcolor{surfcolor}\textbf{71.0}\up{1.6}
& \cellcolor{surfcolor}2.0\up{0.6}
& \cellcolor{surfcolor}10.8\up{7.8} \\

\Xhline{1.2pt}
\end{tabular}
}
\vspace{-0.2cm}
\end{wraptable}

\paragraph{Vision Tasks.} To assess generalization beyond language, we evaluate SURF on VTAB-1K using ViT-Tiny and ViT-Base under matched parameter budgets. SURF achieves the highest average accuracy across $19$ Natural, Specialized, and Structured datasets (\Cref{tab:vtab_vit}). It outperforms LoRA by $2.4\%$ and $1.6\%$, and the strongest baseline by $2.1\%$ and $1.4\%$ on ViT-Tiny and ViT-Base, respectively. SURF also shows competitive training time and memory usage compared with LoRA, Control, and MoC, highlighting its advantages in performance, time, and memory efficiency. Detailed results are provided in the Appendix; (\Cref{fig:vit_radar_surf} and \Cref{table:vit_detailed_accuracy}).

\subsection{Ablation Studies}
\label{sec:ablation}
We ablate SURF's sensitivity, grouping and routing strategies, components and allocation schemes, and control types.


\paragraph{\da{Grouping and Routing Schemes.}}
\da{We evaluate grouping and routing strategies separately on
Mistralv3-7B-Instruct across three random seeds (0, 1, 2),
reporting mean accuracy and standard deviation over eight
commonsense benchmarks, alongside training efficiency.
In \Cref{tab:ablation_grouping}, similarity-guided grouping
achieves the highest accuracy ($85.9 \pm 0.1\%$), outperforming
the strongest alternative by 0.8 points while improving
throughput by 3.7\% over Layerwise Control.
In \Cref{tab:ablation_routing}, MoF achieves the highest accuracy
($86.0 \pm 0.1\%$), outperforming Layerwise Control,
Uniform Sharing, and MoC by 1.4, 1.0, and 0.9 points,
respectively, under matched parameter budgets. Despite a modest 1.3\% throughput reduction relative to MoC,
MoF maintains comparable training time and memory.
These results demonstrate the complementary benefits of
similarity-guided grouping and MoF:
grouping reduces intervention overhead, while MoF improves adaptation accuracy. We further compare control granularity and capacity under shared architectures in Appendix \ref{app:control_granularity}.}

\paragraph{Components and Allocation.}
We evaluate SURF's components and its \textbf{Fixed} and \textbf{Adaptive} schemes on Mistralv3-7B-Instruct and Gemma3-12B-Instruct (\Cref{tab:surf_component_ablation} in \Cref{appendix:ablation}), where ``--'' indicates that the two schemes are equivalent without grouping. Removing either component consistently degrades performance: by about $0.5\%$ on Mistralv3-7B-Instruct, and up to $1.6\%$ and $2.3\%$ on Gemma3-12B-Instruct. Fixed allocation performs better on Mistral, while Adaptive performs better on Gemma, indicating model-dependent preferences. 
\paragraph{Feature Budget $k$, Pool Size $R$, and Similarity Threshold $\tau$.}
Across feature budgets $k\in\{8,16,32,64\}$, Qwen2.5-14B-Instruct and Gemma3-12B-Instruct perform strongly at $k=16$, Mistralv3-7B-Instruct at $k=32$, and LLaMA2-7B at $k=64$, using far fewer features than fixed allocations of up to $128$ per layer and adding modest overhead (\Cref{fig:four_ablation_analysis}(a,b) in \Cref{appendix:ablation}). Across pool sizes $R\in\{512,1366,2731,4096\}$, strong performance persists at smaller pools: LLaMA2-7B and Gemma3-12B-Instruct remain competitive at $R=1366$ with only $33\%$--$50\%$ of the trainable parameters, while Mistralv3-7B-Instruct and Qwen2.5-14B-Instruct peak at $R=2731$ and $4096$, respectively (\Cref{fig:four_ablation_analysis}(c)). Cross-group reuse remains consistent across $k$ and $R$ (\Cref{fig:surf-f-k16,fig:surf-f-k32,fig:surf-f-k64,fig:surf-a-k16,fig:surf-a-k32,fig:surf-a-k64,fig:surf-f-r256,fig:surf-f-r512,fig:surf-f-r1366} in \Cref{app:add_exp}). Finally, thresholds $\tau\in[0.80,0.99]$ generally perform best, reducing controls from $64$--$96$ to $6$--$28$, without sacrificing adaptation quality (\Cref{fig:four_ablation_analysis}(d)).

\begin{table}[t]
\centering
\begin{minipage}[t]{0.49\linewidth}
\centering
\vspace{-0.3cm}
\caption{\da{Ablation of control grouping strategies on Mistralv3-7B-Instruct.}}
\label{tab:ablation_grouping}
\vspace{0.3em}
\renewcommand\arraystretch{1.2}
\resizebox{\linewidth}{!}{
\begin{tabular}{l|ccccc}
\Xhline{1.2pt}
\rowcolor{cyan!20}
\textbf{Method}
& \textbf{\# Ctrl.}
& \textbf{Avg} ($\uparrow$)
& \textbf{Time (h)}
& \textbf{Mem. (GB)}
& \textbf{Tok/s} \\
\Xhline{1.2pt}

Layer. Control
& 32 & $84.6 \pm 0.1$ & 3.80 & 52.8 & 6111 \\

\rowcolor{gray!10}
Uniform
& 16 & $84.9 \pm 0.1$ & 3.43 & 50.6 & 6344 \\

Random
& 16 & $85.1 \pm 0.1$ & 3.44 & 50.7 & 6346 \\

\rowcolor{surfcolor}
\textbf{Similarity-Guided}
& \textbf{16}
& $\mathbf{85.9 \pm 0.1}$
& \textbf{3.43}
& \textbf{50.6}
& \textbf{6340} \\

\Xhline{1.2pt}
\end{tabular}
}
\end{minipage}
\hfill
\begin{minipage}[t]{0.49\linewidth}
\centering
\vspace{-0.3cm}
\caption{\da{Ablation of feature sharing and routing strategies on Mistralv3-7B-Instruct.}}
\label{tab:ablation_routing}
\vspace{0.3em}
\renewcommand\arraystretch{1.25}
\resizebox{\linewidth}{!}{
\begin{tabular}{l|ccccc}
\Xhline{1.2pt}
\rowcolor{cyan!20}
\textbf{Method}
& \textbf{Avg} ($\uparrow$)
& \textbf{Param. (\%)}
& \textbf{Time (h)}
& \textbf{Mem. (GB)}
& \textbf{Tok/s} \\
\Xhline{1.2pt}

Layer. Control
& $84.6 \pm 0.1$ & 0.46 & 3.8 & 52.8 & 6111 \\

\rowcolor{gray!10}
Uniform Sharing
& $85.0 \pm 0.1$ & 0.46 & 4.4 & 56.1 & 5419 \\

MoC
& $85.1 \pm 0.3$ & 0.46 & 4.2 & 55.6 & 5669 \\

\rowcolor{surfcolor}
\textbf{MoF}
& $\mathbf{86.0 \pm 0.1}$
& \textbf{0.46}
& \textbf{4.4}
& \textbf{55.8}
& \textbf{5594} \\

\Xhline{1.2pt}
\end{tabular}
}
\end{minipage}
\end{table}

\paragraph{\da{Intervention Frequency and Grouping Locations.}}
\da{We further investigate the accuracy--efficiency trade-off
across intervention counts $C\in\{4,8,16\}$ under matched
trainable-parameter budgets (0.46\%) and training settings.
As detailed in \Cref{tab:intervention_frequency},
similarity-guided grouping achieves the highest accuracy
at each intervention count, outperforming the strongest
alternative by 0.7--1.1 percentage points with comparable
decoding latency. These single-seed comparisons complement
the three-seed grouping ablation in
\Cref{tab:ablation_grouping}.}


\paragraph{\da{Calibration Stability and Threshold Sensitivity.}}
\da{We evaluate the robustness of SURF's offline grouping using calibration sizes of $\{32,64,128,256\}$, each with five independently sampled subsets. As shown in \Cref{tab:calibration_stability}, Mistralv3-7B-Instruct produces identical groupings at 128 and 256 samples, with a boundary Jaccard similarity of $1.000$, while Gemma3-12B-Instruct remains fully consistent across all calibration sizes. These results support 128 samples as a stable calibration default. We further examine threshold sensitivity in \Cref{tab:threshold_stability}. Although the number of groups varies with $\tau$, grouping boundaries remain consistent across calibration subsets, supporting the robustness of similarity-guided grouping.}

\begin{table}[t]
\centering
\renewcommand\arraystretch{1.2}

\begin{minipage}[t]{0.48\linewidth}
\centering
\caption{\da{Calibration stability across five random subsets (mean $\pm$ std.).}}
\label{tab:calibration_stability}
\vspace{0.3em}

\resizebox{\linewidth}{!}{
\begin{tabular}{c|ccc}
\Xhline{1.2pt}
\rowcolor{cyan!20}
\textbf{Model}
& \textbf{\# Samples}
& \textbf{\# Groups}
& \textbf{Jaccard} ($\uparrow$) \\
\Xhline{1.2pt}

& 32
& $5.8 \pm 0.45$
& $0.920 \pm 0.103$ \\

\rowcolor{gray!10}
\cellcolor{white}
& 64
& $5.8 \pm 0.45$
& $0.920 \pm 0.103$ \\

\rowcolor{surfcolor}
\cellcolor{white}
& \textbf{128}
& $\mathbf{6.0 \pm 0.00}$
& $\mathbf{1.000 \pm 0.000}$ \\

\multirow{-4}{*}{Mistralv3-7B}
& 256
& $6.0 \pm 0.00$
& $1.000 \pm 0.000$ \\

\hline

& 32
& $6.0 \pm 0.00$
& $1.000 \pm 0.000$ \\

\rowcolor{gray!10}
\cellcolor{white}
& 64
& $6.0 \pm 0.00$
& $1.000 \pm 0.000$ \\

\rowcolor{surfcolor}
\cellcolor{white}
& \textbf{128}
& $\mathbf{6.0 \pm 0.00}$
& $\mathbf{1.000 \pm 0.000}$ \\

\multirow{-4}{*}{Gemma3-12B}
& 256
& $6.0 \pm 0.00$
& $1.000 \pm 0.000$ \\

\Xhline{1.2pt}
\end{tabular}
}
\end{minipage}
\hfill
\begin{minipage}[t]{0.48\linewidth}
\centering
\caption{\da{Threshold sensitivity across five random subsets (mean $\pm$ std.).}}
\label{tab:threshold_stability}
\vspace{0.3em}

\renewcommand\tabcolsep{5pt}
\renewcommand\arraystretch{1.37}

\resizebox{\linewidth}{!}{
\begin{tabular}{c|ccc}
\Xhline{1.2pt}
\rowcolor{cyan!20}
\textbf{Model}
& $\boldsymbol{\tau}$
& \textbf{\# Groups}
& \textbf{Jaccard} ($\uparrow$) \\
\Xhline{1.2pt}

& 0.83
& $5.0 \pm 0.00$
& $1.000 \pm 0.000$ \\

\rowcolor{surfcolor}
\cellcolor{white}
& \textbf{0.84}
& $\mathbf{6.0 \pm 0.00}$
& $\mathbf{1.000 \pm 0.000}$ \\

\multirow{-3}{*}{Mistralv3-7B}
& 0.85
& $10.0 \pm 0.00$
& $1.000 \pm 0.000$ \\

\hline

& 0.98
& $5.0 \pm 0.00$
& $1.000 \pm 0.000$ \\

\rowcolor{surfcolor}
\cellcolor{white}
& \textbf{0.99}
& $\mathbf{6.0 \pm 0.00}$
& $\mathbf{1.000 \pm 0.000}$ \\

\multirow{-3}{*}{Gemma3-12B}
& 0.995
& $13.0 \pm 0.00$
& $1.000 \pm 0.000$ \\

\Xhline{1.2pt}
\end{tabular}
}
\end{minipage}

\vspace{-0.3cm}
\end{table}

\paragraph{Control Types.}
We consider
$g_{\mathcal{G}_c}(\vx_c)=\alpha\,\phi_2\!\left(\mB\left(\rho_c(\vx_c)\odot \phi_1(\mA\vx_c)\right)\right)$, fix $\phi_2=\mathrm{Identity}$ and vary $\phi_1\in{\mathrm{Identity},\mathrm{SiLU},\mathrm{Tanh}}$, covering both linear and nonlinear controllers. Although nonlinear controllers (SiLU) improve Natural on ViT-Tiny and Specialized on ViT-Base (\Cref{tab:ablation_activation_vtab}), the default setting with $\phi_1=\phi_2=\mathrm{Identity}$ achieves the strongest performance with a simpler formulation. 

%% file: section/related_work.tex
\section{Related Work}
\label{related_works}
\paragraph{Parameter-Efficient Fine-Tuning (PEFT).}
As Transformer models scale \citep{vaswani2017attention, Alexey2020_ViT}, full fine-tuning becomes increasingly expensive, motivating parameter-efficient fine-tuning (PEFT). Existing approaches either update selected layers \citep{6909618, alain2018understandingintermediatelayersusing, lee2023surgicalfinetuningimprovesadaptation, kaplun2023less} or introduce lightweight trainable components while freezing the backbone, such as bottleneck adapters \citep{houlsby2019parameterefficienttransferlearningnlp, mahabadi2021compacterefficientlowrankhypercomplex} and continuous prompts \citep{lester2021powerscaleparameterefficientprompt, liu-etal-2022-p, li2021prefixtuningoptimizingcontinuousprompts}, which can be sensitive to initialization \citep{razdaibiedina2023progressivepromptscontinuallearning}.

\paragraph{Low-Rank Adaptation (LoRA).} \citep{hu2022lora} parameterizes weight updates with low-rank matrices, with extensions based on parameter sharing, quantization, adaptive rank allocation, and magnitude--direction decomposition \citep{kopiczko2023vera, dettmers2023qloraefficientfinetuningquantized, hyeonwoo2023fedparalowrankhadamardproduct, liu2024dora}. LoRA and DoRA can be merged into pretrained weights, incurring negligible inference overhead. In contrast, MoDE \citep{ning2025mode} uses input-dependent routing by sharing one low-rank projection while selecting expert-specific complementary projections, which prevents merging and adds computation at every injection site during inference. Most weight-based methods remain layer-local, limiting information sharing across depth. MoLEx \citep{teo2025molex} enables cross-layer routing, but requires additional layer evaluations.

\paragraph{Control-Theoretic View and State-Based Tuning.}
State-based tuning views deep networks as dynamical systems over feature states \citep{li2018maximumprinciplebasedalgorithms}, motivating studies on continuous-depth dynamics, stability, and optimization \citep{tabuada2024universalapproximationpowerdeep, lu2020finitelayerneuralnetworks, nguyen2024pidformertransformermeetscontrol, benning2019deeplearningoptimalcontrol}. Zhang et al. \citep{zhang2024parameter} formulate LoRA as a control input to pretrained dynamics, while Parallel Control \citep{zhangweight} reduces training memory by bypassing intermediate states. More recently, \citet{nguyen2026mixture} enable cross-layer communication through shared control information. However, they typically retain greater inference throughput overhead than weight-based PEFT and route entire control representations, limiting adaptation sharing. Our SURF addresses these limitations, improving adaptation while retaining comparable training efficiency and narrowing the inference gap with weight-based methods.




%% file: section/conclusion.tex
\section{Conclusion and Limitations}

\paragraph{Conclusion.} 
We introduce SURF, a state-based adaptation framework that improves inference efficiency, parameter efficiency, and adaptation quality while maintaining competitive training costs.
SURF uses similarity-guided coarsening to reduce non-mergeable control evaluations with sparse, token-dependent routing over shared rank-one features for cross-layer feature reuse. Across 34 datasets and 10 pretrained models, SURF matches or outperforms existing state-based methods while reducing trainable parameters by up to $3\times$, and substantially narrowing the inference-throughput gap with mergeable weight-based methods. These results highlight discretization granularity and feature-level communication as key principles for efficient state-based adaptation.
\paragraph{Limitations.}
SURF has three principal limitations. First, its model-dependent offline grouping may not transfer uniformly across architectures and tasks; jointly optimizing intervention locations and adaptation parameters may improve robustness. However, it introduces additional optimization complexity (\Cref{app:discussion}). 
\da{Second, \Cref{thm:coarse_control_expressivity} establishes exact consolidation in the linear
setting and an $O(\gamma^2)$ approximation for smooth nonlinear dynamics, but does not guarantee that the implemented shared feature dictionary and sparse routing realize the theoretical construction. Although we empirically explore nonlinear control variants (\Cref{tab:ablation_activation_vtab}), their theoretical characterization remains open}. Finally, developing an end-to-end framework that jointly learns the grouping structure and group-specific feature budgets remains a critical direction for improving the flexibility, efficiency, and generality of state-based adaptation.


%% file: section/acknowledgement.tex


\section*{Acknowledgments}
We sincerely thank Prof. Hadi Daneshmand (University of Virginia) and Prof. Fatih Porikli (Qualcomm AI Research) for their insightful feedback and valuable suggestions on this work.

%% file: section/notation.tex
\clearpage
\begin{center}
    \rule{\textwidth}{1pt}\\[0.8em]
    {\Large \textbf{Rethinking State-Control Dynamics for Unified and Efficient Transformer Adaptation}}\\[1em]
    {\large Supplementary Material}\\[0.2em]
    \rule{\textwidth}{1pt}
\end{center}

\DoToC

\newpage

\section{Notations}
\begin{table}[h]
\centering
\caption{Summary of notation used throughout the paper.}
\label{tab:notation}
\small
\renewcommand{\arraystretch}{1}
\setlength{\tabcolsep}{5pt}
\begin{tabular}{
    p{0.19\linewidth}
    p{0.56\linewidth}
    p{0.18\linewidth}
}
\toprule
\textbf{Symbol} & \textbf{Definition} & \textbf{Domain / Shape} \\
\midrule

\multicolumn{3}{l}{\textit{Backbone and grouping}} \\[1pt]
$L$ &
Number of frozen Transformer layers. &
$\mathbb{N}$ \\

$d$ &
Hidden-state dimension. &
$\mathbb{N}$ \\

$\Phi_i$ &
Frozen transition implemented by Transformer layer $i$. &
$\mathbb{R}^d\!\to\!\mathbb{R}^d$ \\

$\mathcal{D}_{\mathrm{cal}}$ &
Fixed calibration set used once to construct layer groups. &
-- \\

$\mX,\;m_X$ &
Calibration input sequence and its number of tokens. &
-- \\

$\vh_i^{(t)}(\mX)$ &
Pretrained representation of token $t$ after layer $i$. &
$\mathbb{R}^d$ \\

$\hat{\vh}_i^{(t)}(\mX)$ &
$\ell_2$-normalized version of $\vh_i^{(t)}(\mX)$. &
$\mathbb{R}^d$ \\

$S_{ij}$ &
Calibration cosine similarity between layers $i$ and $j$. &
$[-1,1]$ \\


$\tau$ &
Similarity threshold used to form contiguous groups. &
$[-1,1]$ \\

$\mathcal{G}_c$ &
$c$-th contiguous layer group,
$\mathcal{G}_c=\{s_c,\ldots,e_c\}$. &
-- \\

$C$ &
Number of layer groups. &
$\mathbb{N}$ \\

$s_c,e_c$ &
First (anchor) and last layer of group $\mathcal{G}_c$. &
$\{1,\ldots,L\}$ \\

$F_c$ &
Frozen transition across group $\mathcal{G}_c$,
$F_c=\Phi_{e_c}\circ\cdots\circ\Phi_{s_c}$. &
$\mathbb{R}^d\!\to\!\mathbb{R}^d$ \\

$\vx_c$ &
Token state entering group $\mathcal{G}_c$. &
$\mathbb{R}^d$ \\

$\mX_c$ &
Sequence of token states entering group $\mathcal{G}_c$. &
$\mathbb{R}^{m\times d}$ \\

\midrule
\multicolumn{3}{l}{\textit{Fine-grained and coarse controls}} \\[1pt]

$g_i(\vx)$ &
Fine-grained control at layer $i$. &
$\mathbb{R}^d$ \\

$\mB_i,\psi_i$ &
Output basis and coefficient map of a fine-grained control,
$g_i(\vx)=\mB_i\psi_i(\vx)$. &
$\mB_i\in\mathbb{R}^{d\times r_i}$ \\

$r_i$ &
Output rank / feature dimension of control $g_i$. &
$\mathbb{N}$ \\


$J_i$ &
Jacobian $D\Phi_i(\vx_{i-1})$ along the frozen trajectory. &
$\mathbb{R}^{d\times d}$ \\

$J_{j:i}$ &
Jacobian product $J_jJ_{j-1}\cdots J_i$;
an empty product equals $I$. &
$\mathbb{R}^{d\times d}$ \\

$g_{\mathcal{G}_c}(\vx_c)$ &
Single control correction evaluated at the boundary of group
$\mathcal{G}_c$. &
$\mathbb{R}^d$ \\

$M_c$ &
Number of layers in group $\mathcal{G}_c$, $M_c=|\mathcal{G}_c|$. &
$\mathbb{N}$ \\

$\gamma$ &
Control strength on $\mathcal{G}_c$, bounding both the magnitude
$\|g_\ell(\vx^0_{\ell-1})\|$ and the Lipschitz constant of each $g_\ell$. &
$\mathbb{R}_{+}$ \\

$\vx^0_\ell$ &
Frozen trajectory from $\vx_c$, $\vx^0_\ell=\Phi_\ell(\vx^0_{\ell-1})$. &
$\mathbb{R}^d$ \\

\midrule
\multicolumn{3}{l}{\textit{Mixture of Features}} \\[1pt]

$R$ &
Number of rank-one features in the shared feature pool. &
$\mathbb{N}$ \\

$\mA,\mB$ &
Shared input and output feature matrices. &
$\mA\in\mathbb{R}^{R\times d}$,
$\mB\in\mathbb{R}^{d\times R}$ \\

$\va_q,\vb_q$ &
Input and output vectors of shared rank-one feature $q$;
row $q$ of $\mA$ is $\va_q^\top$ and column $q$ of $\mB$ is $\vb_q$. &
$\mathbb{R}^d$ \\

$\mW_{\mathrm{gate}}$ &
Shared token-wise routing matrix. &
$\mathbb{R}^{R\times d}$ \\

$\rho_c(\vx_c)$ &
Sparse routing distribution over the shared feature pool. &
$\mathbb{R}^{R}$ \\

$k_c$ &
Number of active features allocated to group $\mathcal{G}_c$. &
$\{1,\ldots,R\}$ \\

$\alpha$ &
Scale applied to the MoF boundary correction. &
$\mathbb{R}$ \\

$\mathcal{S}_c$ &
Active feature set of group $c$ for a fixed routed token trajectory. &
$\mathcal{S}_c\subseteq[R]$ \\

$K$ &
Aggregate feature demand,
$K=\sum_{c=1}^C k_c$. &
$\mathbb{N}$ \\

$\bar{k}$ &
Average group feature budget, $\bar{k}=K/C$. &
$\mathbb{R}_{+}$ \\

\bottomrule
\end{tabular}
\end{table}

\section{Algorithm}
SURF Algorithm is presented in \Cref{alg:surf}. 
\begin{algorithm}[t]

\caption{\textbf{SURF} (Similarity-Guided Unified Routing of Features)}
\label{alg:surf}
\DontPrintSemicolon
\SetAlgoNlRelativeSize{-1}
\SetKwInput{KwIn}{\textcolor{clrOwn}{Input}}
\SetKwInput{KwOut}{\textcolor{clrOut}{Output}}
\SetKw{KwRet}{\textcolor{clrOut}{return}}

\KwIn{Input sequence state $\mX_1$; frozen layers
$\{\Phi_i\}_{i=1}^{L}$; calibration set
$\mathcal{D}_{\mathrm{cal}}$; threshold $\tau$;
shared features $\mA\in\mathbb{R}^{R\times d}$ and
$\mB\in\mathbb{R}^{d\times R}$;
shared gate $\mW_{\mathrm{gate}}\in\mathbb{R}^{R\times d}$;
feature-budget rule (fixed/ adaptive); scale $\alpha$.}
\KwOut{Adapted hidden state $\mX_{C+1}$.}

\BlankLine
\textcolor{clrRoute}{
\textbf{Stage 1 (offline preprocessing): Similarity-guided grouping}}\;

\For{$i\gets 1$ \KwTo $L$}{
    Compute $\{\vh_i^{(t)}(\mX)\}_{\mX\in\mathcal{D}_{\mathrm{cal}}}$\;
    $\hat{\vh}_i^{(t)}(\mX)\gets
    \vh_i^{(t)}(\mX)/\|\vh_i^{(t)}(\mX)\|_2$\;
}

\ForEach{$(i,j)$ such that $1\leq i<j\leq L$}{
    $S_{i,j}\gets
    \dfrac{1}{|\mathcal{D}_{\mathrm{cal}}|}
    \displaystyle\sum_{\mX\in\mathcal{D}_{\mathrm{cal}}}
    \dfrac{1}{m_{\mX}}
    \displaystyle\sum_{t=1}^{m_{\mX}}
    \left\langle
    \hat{\vh}_i^{(t)}(\mX),\hat{\vh}_j^{(t)}(\mX)
    \right\rangle$\;
}

Construct contiguous groups $\{\mathcal{G}_c\}_{c=1}^{C}$,
where $\mathcal{G}_c=\{s_c,\ldots,e_c\}$ and
$S_{j,j+1}\geq\tau, j\in\mathcal{G}_c\setminus \{e_c\}$;

Assign feature budget $k_c$ to each $\mathcal{G}_c$
according to the fixed or adaptive scheme\;

\textcolor{clrRoute}{
Freeze $\{\mathcal{G}_c\}_{c=1}^{C}$ for all subsequent
fine-tuning and inference}\;

\BlankLine
\textcolor{clrCtrl}{
\textbf{Stage 2 (fine-tuning and inference):
Group-level Mixture of Features}}\;
\For{$c\gets 1$ \KwTo $C$}{
    \textcolor{clrOwn}{
    $\mY_c\gets F_c(\mX_c)
    =\Phi_{e_c}\circ\cdots\circ\Phi_{s_c}(\mX_c)$}
    \tcp*{frozen transition}

    Initialize $\mU_c$\;

    \ForEach{token state $\vx\in\mX_c$}{
        \textcolor{clrRoute}{
        $\rho_c(\vx)\gets
        \operatorname{softmax}\!\left(
        \operatorname{TopK}
        (\mW_{\mathrm{gate}}\vx,k_c)
        \right)$}
        \tcp*{dynamic routing}

        \textcolor{clrCtrl}{
        $g(\vx)\gets
        \alpha\mB
        \left(
        \rho(\vx)
        \odot
        \mA\vx
        \right)$}
        \tcp*{token-wise control}

        Append $g(\vx)$ to $\mU_c$\;
    }

    \textcolor{clrOut}{
    $\mX_{c+1}\gets\mY_c+\mU_c$}
    \tcp*{boundary update}
}

\KwRet $\mX_{C+1}$\;
\end{algorithm}

%% file: section/appendix_theory_ver8.tex
\section{Theoretical Results}
\label{app:theory}

\subsection{Proof of \Cref{thm:coarse_control_expressivity}}
\label{sec:proof_coarse}
\begin{assumption}[Regularity on a reachable region]
\label{asm:coarse}
Fix $\mathcal G_c=\{s_c,\dots,e_c\}$, $M_c:=|\mathcal G_c|$, and let
$\vx^0_{s_c-1}=\vx_c$, $\vx^0_\ell=\Phi_\ell(\vx^0_{\ell-1})$ be the frozen
trajectory. Let $\Omega\subset\R^d$ be convex and compact with
$\{\vx^0_\ell\}_{\ell=s_c-1}^{e_c}\subset \text{int} \,\Omega$.
\begin{enumerate}
\renewcommand{\labelenumi}{(C\arabic{enumi})}
\renewcommand{\theenumi}{C\arabic{enumi}}
\item\label{asm:A1} \emph{(Smooth backbone.)} Each $\Phi_\ell$ is $C^{1}$ on
  $\Omega$: $\|D\Phi_\ell(\vx)\|\le\Lambda$ and
  $\|D\Phi_\ell(\vx)-D\Phi_\ell(\vy)\|\le H\|\vx-\vy\|$ for all $\vx,\vy \in \Omega$.
  \item\label{asm:A2} \emph{(Bounded controls.)} Each
  $g_\ell=\mB_\ell\psi_\ell$ is $L_g^{\ell}$-Lipschitz, and the control strength
  $\gamma=\max_{\ell}\{\|g_\ell(\vx^0_{\ell-1})\|,L_g^{\ell}\}$ is finite.
  
  \item\label{asm:A3} \emph{(The controlled trajectory stays in $\Omega$.)}
  $\gamma\,\Gamma_{M_c}\le\dist\bigl(\{\vx^0_\ell\},\partial\Omega\bigr)$, where
  \[
      \Gamma_j:=\sum_{i=0}^{j-1}(\Lambda+\gamma)^i,
      \qquad \Gamma_0=0 .
  \]
\end{enumerate}
We write $\theta:=\max\{1,\Lambda+\gamma\}$, so that $\Gamma_j\le j\,\theta^{\,j-1}$.
\end{assumption}

\begin{proof}[Proof of \Cref{thm:coarse_control_expressivity}]
\textbf{(i) Linear case.}
Write $\Phi_\ell(\vx)=\mW_\ell\vx$, $\psi_\ell(\vx)=\mA_\ell\vx$ and
$\mR_\ell:=\mB_\ell\mA_\ell$, so the fine-grained group map is
$\widetilde F_c=(\mW_{e_c}+\mR_{e_c})\cdots(\mW_{s_c}+\mR_{s_c})$ while
$F_c=\mW_{e_c}\cdots\mW_{s_c}$. Telescoping
$\Delta\mW_c:=\widetilde F_c-F_c$ gives
\begin{align}
    \Delta\mW_c
    =\sum_{\ell=s_c}^{e_c}
    \Bigl(\prod_{i=e_c}^{\ell+1}(\mW_i+\mR_i)\Bigr)\mR_\ell
    \Bigl(\prod_{i=\ell-1}^{s_c}\mW_i\Bigr),
    \label{eq:coarse_linear_telescoping}
\end{align}
with empty products equal to $\mI$. Since $\rank(\mR_\ell)\le r_\ell$, rank
subadditivity together with $\rank(\mA\mR\mB)\le\rank(\mR)$ yields
$\rank(\Delta\mW_c)\le\sum_{\ell=s_c}^{e_c}r_\ell$. Setting
$g_{\mathcal G_c}(\vx):=\Delta\mW_c\vx$ gives
$\vz_{e_c}=F_c(\vx_c)+g_{\mathcal G_c}(\vx_c)=\vx_{c+1}$ with the claimed rank
bound.

\medskip
\textbf{(ii) Nonlinear case.} Let $\vd_\ell:=\vz_\ell-\vx^0_\ell$, so
$\vd_{s_c-1}=\vzero$.

\emph{Step 1 (distance alignment).}
We claim $\|\vd_\ell\|\le\gamma\,\Gamma_{\ell-s_c+1}$ for every
$\ell\in\{s_c-1,\dots,e_c\}$. The case $\ell=s_c-1$ holds since $\Gamma_0=0$.
Assuming the claim at $\ell-1$, we get
$\|\vd_{\ell-1}\|\le\gamma\Gamma_{M_c}$, so $\vz_{\ell-1}\in\Omega$ by
condition~\ref{asm:A3}, and conditions~\ref{asm:A1}--\ref{asm:A2} apply:
\begin{align}
    \|\vd_\ell\|
    &\le\|\Phi_\ell(\vz_{\ell-1})-\Phi_\ell(\vx^0_{\ell-1})\|
      +\|g_\ell(\vz_{\ell-1})-g_\ell(\vx^0_{\ell-1})\|
      +\|g_\ell(\vx^0_{\ell-1})\| \nonumber\\
    &\le(\Lambda+\gamma)\|\vd_{\ell-1}\|+\gamma
     \;\le\;(\Lambda+\gamma)\,\gamma\Gamma_{\ell-s_c}+\gamma
     \;=\;\gamma\,\Gamma_{\ell-s_c+1},
\end{align}
where the first inequality uses the mean value inequality for $\Phi_\ell$ on the
convex set $\Omega$ and the last uses
$\Gamma_{j+1}=1+(\Lambda+\gamma)\Gamma_j$.

\emph{Step 2 (linearized reference).}
Let $\delta_{s_c-1}:=\vzero$ and
$\delta_\ell:=J_\ell\delta_{\ell-1}+g_\ell(\vx^0_{\ell-1})$. Unrolling,
\begin{align}
    \delta_{e_c}
    =\sum_{\ell=s_c}^{e_c}J_{e_c:\ell+1}\,g_\ell(\vx^0_{\ell-1})
    =g_{\mathcal G_c}(\vx_c),
\end{align}
so $\vx_{c+1}=\vx^0_{e_c}+\delta_{e_c}$ and
$\vz_{e_c}-\vx_{c+1}=\vd_{e_c}-\delta_{e_c}$. Writing
$\mB_\ell=[\vb_{\ell,1},\dots,\vb_{\ell,r_\ell}]$,
\begin{align}
    g_{\mathcal G_c}(\vx_c)
    =\sum_{\ell=s_c}^{e_c}\sum_{p=1}^{r_\ell}
     \bigl[\psi_\ell(\vx^0_{\ell-1})\bigr]_p\,J_{e_c:\ell+1}\vb_{\ell,p}
    \;\in\;
    \mathcal V_c:=\Span\{J_{e_c:\ell+1}\vb_{\ell,p}
      \;:\;\ell\in\mathcal G_c,\ 1\le p\le r_\ell\},
    \label{eq:coarse_subspace}
\end{align}
a span of $\sum_{\ell=s_c}^{e_c}r_\ell$ vectors, whence
$\dim\mathcal V_c\le\sum_{\ell=s_c}^{e_c}r_\ell$. Unlike the linear case, these
directions depend on the frozen trajectory and hence on $\vx_c$, so
$\mathcal V_c$ is a per-input subspace rather than a globally fixed low-rank
output space.

\emph{Step 3 (error recursion).}
Let $\vw_\ell:=\vd_\ell-\delta_\ell$ denote the discrepancy between the true
deviation and its linearization, so $\vw_{s_c-1}=\vzero$. Since
$\vz_{\ell-1}=\vx^0_{\ell-1}+\vd_{\ell-1}$, the two recursions read
\begin{align}
    \vd_\ell
    &=\Phi_\ell(\vx^0_{\ell-1}+\vd_{\ell-1})-\Phi_\ell(\vx^0_{\ell-1})
      +g_\ell(\vz_{\ell-1}),\\
    \delta_\ell
    &=J_\ell\delta_{\ell-1}+g_\ell(\vx^0_{\ell-1}).
\end{align}
Subtracting them and inserting $\pm J_\ell\vd_{\ell-1}$ in order to isolate the
propagated discrepancy $J_\ell(\vd_{\ell-1}-\delta_{\ell-1})=J_\ell\vw_{\ell-1}$
from the linearization residual, we obtain
\begin{align}
    \vw_\ell
    = J_\ell\vw_{\ell-1}
    + \underbrace{\bigl[\Phi_\ell(\vx^0_{\ell-1}+\vd_{\ell-1})
        -\Phi_\ell(\vx^0_{\ell-1})-J_\ell\vd_{\ell-1}\bigr]}_{=:\,\vt_\ell}
    + \underbrace{\bigl[g_\ell(\vz_{\ell-1})
        -g_\ell(\vx^0_{\ell-1})\bigr]}_{=:\,\Delta g_\ell
        }.
    \label{eq:error_recursion}
\end{align}
The insertion is what makes $\vt_\ell$ a genuine first-order Taylor remainder of
$\Phi_\ell$ at $\vx^0_{\ell-1}$ with increment $\vd_{\ell-1}$: by \ref{asm:A1}
and the integral form of the remainder,
\begin{align}
    \vt_\ell=\int_0^1\bigl[D\Phi_\ell(\vx^0_{\ell-1}+t\vd_{\ell-1})-J_\ell\bigr]
    \vd_{\ell-1}\,dt,
    \qquad
    \|\vt_\ell\|\le\tfrac H2\|\vd_{\ell-1}\|^2 ,
\end{align}
while \ref{asm:A2} gives
$\|\Delta g_\ell\|\le L_g^{\ell}\|\vd_{\ell-1}\|\le\gamma\|\vd_{\ell-1}\|$.
Both terms are therefore second order in the control magnitude, for different
reasons: $\vt_\ell$ through the curvature of the frozen layer, and
$\Delta g_\ell$ because $\gamma$ bounds the Lipschitz constant of the control
while $\|\vd_{\ell-1}\|=\mathcal O(\gamma)$ by Step~1. Taking norms in
\Cref{eq:error_recursion} and using $\|J_\ell\|\le\Lambda$,
\begin{align}
    \|\vw_\ell\|
    \le\Lambda\|\vw_{\ell-1}\|
    +\tfrac H2\|\vd_{\ell-1}\|^2+\gamma\|\vd_{\ell-1}\| .
    \label{eq:w_recursion}
\end{align}

\emph{Step 4 (propagation to the boundary).}
Unrolling \Cref{eq:w_recursion} from $\vw_{s_c-1}=\vzero$ gives
\begin{align}
    \|\vw_{e_c}\|
    \;\le\;\sum_{\ell=s_c}^{e_c}\Lambda^{\,e_c-\ell}
    \Bigl[\tfrac H2\|\vd_{\ell-1}\|^{2}+\gamma\|\vd_{\ell-1}\|\Bigr],
\end{align}
where $\Lambda^{\,e_c-\ell}$ is the amplification applied to the error created
at layer $\ell$ on its way to the group boundary. By Step~1 and the
monotonicity of $\Gamma_j$, every increment obeys
$\|\vd_{\ell-1}\|\le\gamma\Gamma_{\ell-s_c}\le\gamma\Gamma_{M_c-1}$ for
$\ell\in\mathcal G_c$, so the bracket admits the $\ell$-independent bound
\begin{align}
    \tfrac H2\|\vd_{\ell-1}\|^{2}+\gamma\|\vd_{\ell-1}\|
    \;\le\;
    \tfrac H2\gamma^{2}\Gamma_{M_c-1}^{2}+\gamma^{2}\Gamma_{M_c-1}
    \;=\;
    \gamma^{2}\,\Gamma_{M_c-1}\Bigl(1+\tfrac H2\,\Gamma_{M_c-1}\Bigr),
    \end{align}
    both terms being quadratic in $\gamma$: one factor from the coefficient and one
from $\|\vd_{\ell-1}\|$. Factoring $\gamma^2\Gamma_{M_c-1}$ out and re-indexing
the geometric sum with $i=e_c-\ell$,
\begin{align}
    \sum_{\ell=s_c}^{e_c}\Lambda^{\,e_c-\ell}
    =\sum_{i=0}^{M_c-1}\Lambda^{i}
    \;\le\;\sum_{i=0}^{M_c-1}(\Lambda+\gamma)^{i}=\Gamma_{M_c},
\end{align}
so that, using $\vz_{e_c}-\vx_{c+1}=\vw_{e_c}$ from Step~2,
\begin{align}
    \bigl\|\vz_{e_c}-\vx_{c+1}\bigr\|
    \;\le\;
    \underbrace{\Gamma_{M_c}\,\Gamma_{M_c-1}
    \Bigl(1+\tfrac H2\,\,\Gamma_{M_c-1}\Bigr)}_{=:\,C_c}\,\gamma^{2}.
    \label{eq:coarse_gap_sharp}
\end{align}
For $M_c=1$ we have $\Gamma_{M_c-1}=\Gamma_0=0$ and hence $C_c=0$: the only
increment entering the sum is $\vd_{s_c-1}=\vzero$
(see \Cref{rem:singleton}).

\emph{Step 5 (uniformity in $\gamma$).}
$C_c$ still involves $\gamma$ through $\Gamma_j$, but $\Gamma_j$ and hence $C_c$
are nondecreasing in $\gamma$. Thus for any $\gamma_0>0$ and all
$\gamma\le\gamma_0$, writing $\theta_0:=\max\{1,\Lambda+\gamma_0\}$ and using
$\Gamma_{M_c}\le M_c\theta_0^{\,M_c-1}$ and
$\Gamma_{M_c-1}\le(M_c-1)\theta_0^{\,M_c-2}$,
\begin{align}
    C_c\;\le\;M_c(M_c-1)\,\theta_0^{\,2M_c-3}
    \Bigl(1+\tfrac H2\,(M_c-1)\,\theta_0^{\,M_c-2}\Bigr),
\end{align}
a quantity depending only on $M_c,\Lambda,H,\gamma_0$ and not on $\gamma$ or
$\vx_c$.
This proves \Cref{eq:coarse_gap_main} and shows the rate
$\mathcal O(\gamma^2)$ is uniform on $(0,\gamma_0]$; in particular
$\|\vz_{e_c}-\vx_{c+1}\|\to0$ as $\gamma\to0$. This proves the \Cref{thm:coarse_control_expressivity}.
\end{proof}

\begin{remark}[Singleton groups: the gap vanishes]
\label{rem:singleton}
For $M_c=1$ the coarse control is exact, with no smoothness required: $e_c=s_c$,
the Jacobian product $J_{e_c:s_c+1}$ is empty and equals $\mI$, so
\[
    g_{\mathcal G_c}(\vx_c)=\mB_{s_c}\psi_{s_c}(\vx^0_{s_c-1})=g_{s_c}(\vx_c),
    \qquad
    \vx_{c+1}=\Phi_{s_c}(\vx_c)+g_{s_c}(\vx_c)=\vz_{s_c}=\vz_{e_c}.
\]
Hence, the single summand in Step~4 carries
$\|\vd_{s_c-1}\|\le\gamma\Gamma_0=0$. The reason is structural: the group-entry
state coincides with the state at which the fine-grained control is evaluated,
so no error source in \Cref{eq:error_recursion} is activated. 
\end{remark}

\subsection{Proof of \Cref{prop:compression-reuse}}
\label{app:proof-compression-reuse}

\begin{proof}
Fix the routed trajectory and corresponding active sets
$\{\mathcal{S}_c\}_{c=1}^{C}$.
For each feature $q\in[R]$, define its cross-group usage count
\begin{align}
    n_q
    :=
    \sum_{c=1}^{C}
    \mathbbm{1}[q\in\mathcal{S}_c].
\end{align}
Since $|\mathcal{S}_c|=k_c$,
\begin{align}
    \sum_{q=1}^{R}n_q
    =
    \sum_{c=1}^{C}|\mathcal{S}_c|
    =
    \sum_{c=1}^{C}k_c
    =
    K.
    \label{eq:total-feature-assignment}
\end{align}

A feature used by $n_q$ groups contributes
$\binom{n_q}{2}$ pairwise overlaps. Hence,
\begin{align}
    \sum_{m<n}
    |\mathcal{S}_m\cap\mathcal{S}_n|
    &=
    \sum_{q=1}^{R}\binom{n_q}{2}
    \nonumber\\
    &=
    \frac{1}{2}
    \left(
        \sum_{q=1}^{R}n_q^2-K
    \right).
    \label{eq:pairwise-overlap-count}
\end{align}
By Cauchy--Schwarz,
\begin{align}
    \sum_{q=1}^{R}n_q^2
    \geq
    \frac{1}{R}
    \left(
        \sum_{q=1}^{R}n_q
    \right)^2
    =
    \frac{K^2}{R}.
\end{align}
Substituting into \Cref{eq:pairwise-overlap-count} gives
\begin{align}
    \sum_{m<n}
    |\mathcal{S}_m\cap\mathcal{S}_n|
    \geq
    \frac{K}{2}
    \left(
        \frac{K}{R}-1
    \right),
\end{align}
which proves \Cref{eq:compression-reuse-bound}.

If $K>R$, the lower bound is strictly positive, so
$\mathcal{S}_m\cap\mathcal{S}_n\neq\varnothing$
for at least one pair $m<n$.

Finally, since $\bar{k}=K/C$ and
$\binom{C}{2}=C(C-1)/2$,
\begin{align}
    \frac{1}{\binom{C}{2}}
    \sum_{m<n}
    \frac{|\mathcal{S}_m\cap\mathcal{S}_n|}{\bar{k}}
    &\geq
    \frac{
        \frac{K}{2}
        \left(
            \frac{K}{R}-1
        \right)
    }{
        \binom{C}{2}\frac{K}{C}
    }
    \nonumber\\
    &=
    \frac{K/R-1}{C-1},
\end{align}
which proves \Cref{eq:normalized-compression-reuse}.
\end{proof}

\section{Relation to Existing State-Based Controls}
We next relate this routing granularity to existing state-based controls.
\label{sec:appendix-state-based-relation}
All state-based controls considered here can be written in a common
feature-level form. For a group $\mathcal G_c$ with input state $\vx$,
\begin{align}
    g_{\mathcal G_c}(\vx)
    =\alpha\sum_{c'=1}^{C}\sum_{q}\omega_{c,c',q}(\vx)\,\vb_q\va_q^\top\vx,
    \label{eq:unified_control}
\end{align}
where $q$ indexes rank-one features, $c'$ indexes the control site that
\emph{owns} feature $q$, and $\omega_{c,c',q}(\vx)$ specifies how much of that
feature is routed into group $c$. The three methods differ only in $\omega$.

\paragraph{Parallel Control \citep{zhangweight}.}
Parallel Control uses independent controllers at each site:
\begin{equation}
\omega^{\mathrm{PC}}_{c,c',q}=\mathbbm 1[c=c'].
\label{eq:mof-pc}
\end{equation}
Thus, each group accesses only its own features, yielding the
\emph{no-sharing} case.

\paragraph{Mixture-of-Control~\citep{nguyen2026mixture}.}
MoC routes complete controllers across depth. Its router acts on the
sequence-level representation $\bar{\vx}=\frac{1}{m_X}\sum_{t}\vx^{(t)}$, so a
single decision is shared by all tokens: let $\pi(\mX)\in\R^{C}$ denote the
resulting distribution over the $C$ controllers, with $\pi_{c'}(\mX)$ the
weight assigned to the source controller $c'$, and let $\beta$ be the mixing
hyperparameter. The communication strategy is
\begin{equation}
    \omega^{\mathrm{MoC}}_{c,c',q}(\mX)
    =\beta\,\mathbbm 1[c=c']+(1-\beta)\,\pi_{c'}(\mX),
\label{eq:mof-moc}
\end{equation}
which is independent of $q$: every feature inside controller $c'$ receives the
same coefficient.

\paragraph{Mixture-of-Features (Ours).}
MoF draws from a single shared pool, so ownership disappears: every group may
use any feature, and the coefficient depends on the feature itself,
\begin{align}
    \omega^{\mathrm{MoF}}_{c,c',q}(\vx)=\rho_{c,q}(\vx)\,\mathbbm 1[c'=1],
\end{align}
where the single pool is indexed by $c'=1$ and $\rho_c$ is the sparse router of
\Cref{eq:surf-group-controller}. The dependence on $q$ distinguishes MoF from MoC:
routing is performed per rank-one feature, and per token state rather than per pooled sequence, enabling flexible feature reuse across groups while retaining the efficiency of a compact shared pool.

%% file: section/appendix_exp.tex
\section{Experimental Details}
\label{appendix:exp_details}

This section provides comprehensive details about our experimental setup, including hyperparameter configurations, dataset specifications, and implementation details for all models across different tasks evaluated in this work.



\subsection{Dataset Details}
\label{subsec:datasets}
To comprehensively evaluate the effectiveness and generalizability of our proposed method, we conduct experiments across a diverse collection of benchmarks spanning natural language generation, vision, reasoning and time-series forecasting.


\paragraph{Language}
For language tasks, we focus on Natural Language Generation (NLG), where we utilize eight benchmark datasets: BoolQ~\citep{clark2019boolq}, PIQA~\citep{bisk2020piqa}, Social IQa~\citep{sap-etal-2019-social}, HellaSwag~\citep{zellers2019hellaswag}, WinoGrande~\citep{sakaguchi2021winogrande}, ARC-Easy/ Challenge~\citep{clark2018think}, and OpenBookQA~\citep{mihaylov2018can}. These datasets assess model understanding of complex reasoning, physical commonsense, and social dynamics.

\paragraph{Vision.}
For vision tasks, we adopt the Visual Task Adaptation Benchmark (VTAB-1K)~\citep{zhai2019large}, which consists of 19 image classification tasks with only 1,000 labeled training examples per task. The benchmark covers diverse visual domains and is organized into three categories: Natural, consisting of images from natural scenes and objects; Specialized, containing images from domains such as medicine and remote sensing; and Structured, which emphasizes geometric, spatial, and structural reasoning.

\paragraph{Reasoning.}
For reasoning tasks, we fine-tune on OpenR1-Math-220k \citep{openr1}, an open reconstruction of mathematical reasoning data generated with DeepSeek-R1 \citep{guo2025deepseek}. We use the default configuration and train on curated \texttt{(problem, verified trace)} pairs, masking the loss to the assistant reasoning tokens. For training efficiency, we use a 4{,}096-token budget and discard longer examples rather than truncating them, yielding approximately 37.6k long-CoT training examples. We evaluate on GSM8K \citep{cobbe2021training}, MATH-500 \citep{hendrycks2021measuring}, and AMC23 (American Mathematics Competition 2023)\footnote{The AMC23 dataset is publicly available at \url{https://maa.org/subject/amc/}}. GSM8K contains 1,319 grade-school math word problems requiring multi-step arithmetic reasoning; MATH-500 consists of 500 competition-level problems spanning diverse mathematical domains; and AMC23 contains 40 problems from the 2023 American Mathematics Competitions. Together, these benchmarks span mathematical reasoning from grade-school word problems to competition-level mathematics.



\paragraph{Time Series.}
For time-series forecasting, we evaluate our method on three widely used benchmarks: ETT, Electricity (ECL), and Weather.

\textbf{ETT (Electricity Transformer Temperature).}
We use ETTh1 and ETTm1 from the ETT benchmark~\citep{zhou2021informer}\footnote{The ETT dataset is publicly available at \url{https://github.com/zhouhaoyi/ETDataset}.}. The dataset contains two years of measurements collected from electricity transformers in China. Each observation consists of six power-load features and the oil temperature (\texttt{OT}) as the target variable. ETTh$_1$ is recorded at an hourly resolution, whereas ETTm$_1$ is recorded every 15 minutes. Following the standard benchmark protocol, the data are chronologically divided into training, validation, and test sets.

\textbf{Electricity (ECL).}
The Electricity Load Diagrams dataset\footnote{The ECL dataset is publicly available at \url{https://archive.ics.uci.edu/ml/datasets/ElectricityLoadDiagrams20112014}.} contains electricity consumption measurements from 321 clients. Following prior work~\citep{li2019enhancing}, the data are converted into hourly consumption measurements and used for multivariate time-series forecasting. We follow the standard chronological training, validation, and test partition adopted in prior forecasting studies.

\textbf{Weather.}
The Weather dataset\footnote{The Weather dataset is publicly available from the NOAA Local Climatological Data repository at \url{https://www.ncei.noaa.gov/data/local-climatological-data/}.} contains multivariate climatological measurements collected from U.S. weather stations. The observations include variables such as temperature, humidity, pressure, and wind-related measurements. We follow the standard preprocessing and chronological training, validation, and test split commonly used in long-term time-series forecasting benchmarks.

\subsection{Model Architecture and Training Configuration}
\label{app:model_config}



\paragraph{Natural Language Generation Tasks.} We utilized some Large scale models as the backbones, including LLaMA2-7B~\citep{touvron2023llama}, Mistral-7B-Instruct~\citep{jiang2023mistral7b}, Gemma3-12B-Instruct~\citep{gemmateam2025gemma3technicalreport}, and Qwen2.5-14B-Instruct~\citep{qwen2025qwen25technicalreport}. These pretrained models are also finetuned across our methods as well as the baselines. The detailed hyperparameter configurations for the decoder-only models are illustrated in \Cref{tab:llama_hyperparameters}. 



\paragraph{Vision Tasks.} We finetune ViT-Tiny/Base backbones (Pretrained on \texttt{ImageNet-21K} and then Finetuned on \texttt{ImageNet-1K}) on VTAB datasets, under batch size 32, 100 epochs, learning rate 0.001, learning decay 0.0001 to ensure fair comparison.

\paragraph{Mathematical Reasoning Tasks.}
We fine-tune two instruction-tuned backbones of different architecture: the dense
Qwen2.5-7B-Instruct \citep{qwen2025qwen25technicalreport} ($L{=}28$ layers, $d{=}3584$) and the
Mixture-of-Experts Qwen3-30B-A3B-Instruct \citep{yang2025qwen3technicalreport} ($L{=}48$, $d{=}2048$, 128 experts per
layer with 8 routed per token; 30.5B total and 3.3B active parameters). On the dense
backbone, modules are inserted at \texttt{q\_proj}, \texttt{k\_proj},
\texttt{v\_proj}, \texttt{up\_proj} and \texttt{down\_proj}; on the MoE backbone we
insert LoRA to the attention projections \texttt{q\_proj}, \texttt{k\_proj},
\texttt{v\_proj} and \texttt{o\_proj}, since the feed-forward projections are
replicated inside all 128 experts of every layer and targeting them by name would
instantiate 6{,}144 adapted projections per model instead of 48, making rank
calibration meaningless. Within each backbone, every method receives the same
trainable-parameter budget (48.4M, $0.64\%$, on Qwen2.5-7B-Instruct; 137.6M,
$0.45\%$, on Qwen3-30B-A3B), so differences in accuracy reflect where capacity is
placed rather than how much of it there is. All runs share a single recipe with the
backbone frozen in bfloat16: one epoch, batch size 16, AdamW at learning rate
$3\times10^{-4}$ with linear decay after 100 warmup steps, weight decay 0.01, maximum sequence length 4{,}096.
Qwen2.5-7B-Instruct trains on a single H100 80GB GPU, while Qwen3-30B-A3B requires two
GPUs H100 80GB under model parallelism, as its bfloat16 weights exceed a single card; checkpoints are decoded greedily within the same 4{,}096-token budget used in training.

\paragraph{Time-Series Tasks.}
We fine-tune GPT-2 (12 layers, $d{=}768$) and GPT-2-Large (36 layers, $d{=}1280$)
\citep{radford2019language} for long-term forecasting, keeping the pretrained self-attention and feed-forward
blocks frozen. Each input window is instance-normalised, cut into patches of length
16 with stride 8 (16 for ETTm1), and linearly embedded; following the
channel-independent convention, one sample is a single (variate, window) pair.
The look-back is 512 steps (336 for ETTh1) and we train a separate model for each
horizon $H\in\{96,192,336,720\}$. Training minimises MSE for at most 10 epochs with
early stopping (patience 3) on validation MSE, which also selects the reported
checkpoint. We use Adam at $10^{-4}$ for GPT-2 and AdamW at $5\times10^{-5}$ for
GPT-2-Large, a cosine schedule ($T_{\max}{=}20$, $\eta_{\min}{=}10^{-8}$) stepped
per epoch, and dropout 0.3.

For ETTh1, ETTm1 and Weather every epoch covers the full training split. Electricity
has 321 variates and thus ${\sim}5.7$M channel-independent samples per epoch, while
consecutive windows overlap by $T{-}1$ steps; we therefore cap each epoch at 700
batches (716{,}800 samples at batch size 1024 for GPT-2; 89{,}600 at batch size 128
for GPT-2-Large), drawn uniformly without replacement and resampled every epoch so
that the union over epochs still covers the split. Electricity validation uses one
fixed seed-derived subset of 50{,}000 samples, keeping the early-stopping signal
comparable across epochs; not subsampled in the test set. \Cref{tab:ts-config}
gives the per-dataset configuration.


\paragraph{\da{Hyperparameter and checkpoint selection.}} \da{For commonsense reasoning, we use \texttt{commonsense\_170k.json}, randomly holding out
2,000 examples for training-time validation (seed 0).} \da{SURF's grouping thresholds, feature-allocation schemes, routing budgets, pool sizes, and checkpoints are selected based exclusively on the 2,000 held-out
training examples, without accessing downstream
benchmark evaluation sets. The eight commonsense
benchmarks are used only for final evaluation.}

\paragraph{\da{Baseline Comparability.}}
For Control and MoC, we follow their published
controller configurations, including rank-64 subblock controls, and the shared training settings
summarized in \Cref{tab:llama_hyperparameters}.
For MoC, we use Top-1 expert routing, a mixing coefficient of $0.95$, and a load-balancing weight
of $0.01$. For comparable controller configurations and parameter budgets, we retain previously reported results where available, marked with an asterisk (*)
in \Cref{tab:main_llm}. All newly evaluated baselines follow their published method-specific configurations and share the training settings summarized in \Cref{tab:llama_hyperparameters}.

\begin{table}[t]
\centering
\caption{Time-series training configurations. For ETTh1, ETTm1, and Weather, each epoch covers the full training split. For Electricity, each epoch is capped at 700 batches due to the substantially larger number of channel-independent samples.}
\label{tab:ts-config}
\renewcommand{\arraystretch}{1.2}
\resizebox{\linewidth}{!}{%
\begin{tabular}{l|ccccccc}
\Xhline{1.2pt}
\textbf{Dataset} & \textbf{Sampling} & \textbf{$T$} & \textbf{\#Vars} & \textbf{Patch/Strid}e & \textbf{Batch Size (Base/Large)} & \textbf{Precision} & \textbf{Samples/Epoch} \\
\Xhline{1.2pt}
Weather     & 10 min & 512 & 21  & 16/8  & 64 / 8     & fp32 & Full split \\
ETTh1       & 1 h    & 336 & 7   & 16/8  & 256 / 32   & fp32 & Full split \\
ETTm1       & 15 min & 512 & 7   & 16/16 & 256 / 32   & fp32 & Full split \\
Electricity & 1 h    & 512 & 321 & 16/8  & 1024 / 128 & bf16 & 700 batches \\
\Xhline{1.2pt}
\end{tabular}%
}
\end{table}

\paragraph{SURF Configurations.}
Across all experiments, we consider alpha scaling $\alpha=1$
\da{and search over
grouping thresholds $\tau\in\{0.80,0.81,\ldots,0.99\}$,
motivated by prior observations of high inter-layer similarity in pretrained models \citep{men2025shortgpt,he2024matters}. We further verify the robustness of this choice through threshold
sensitivity analyses in \Cref{sec:ablation}}. We consider both the \textbf{Fixed}
and \textbf{Adaptive} allocation schemes, and select the routing budget from
$\text{Top-}k\in\{8,16,32,64,128\}$. For the shared feature-pool size $R$,
we construct the search space relative to the parameter budget of the
corresponding Control baseline. Let $N$ denote the number of control sites, (e.g., $N=2L$ for Control/ MoC),
$d$ the hidden dimension, and $r$ the rank of each Control module. The
parameter budgets can be decomposed as
\[
\begin{aligned}
P_{\mathrm{Control}}
&=
\underbrace{Ndr}_{\text{down projections}}
+
\underbrace{Nrd}_{\text{up projections}}
=
2dNr,
\\[3pt]
P_{\mathrm{SURF}}
&=
\underbrace{dR}_{\text{shared down features}}
+
\underbrace{Rd}_{\text{shared up features}}
+
\underbrace{dR}_{\text{shared routing weights}}
=
3dR.
\end{aligned}
\]
Matching the SURF parameter budget to that of the original Control baseline
therefore gives
\[
\begin{aligned}
P_{\mathrm{SURF}} = P_{\mathrm{Control}}
&\Longrightarrow
3dR = 2dNr
\\
&\Longrightarrow
\boxed{R=\frac{2Nr}{3}}.
\end{aligned}
\]
We use this equal-budget pool size as a reference and additionally consider
smaller pool sizes to study the trade-off between parameter efficiency and
adaptation performance.

\begin{table}[t]
\centering
\caption{Hyperparameter settings and Mixture-of-Control configuration for LLaMA2-7B, Mistralv3-7B-Instruct, Gemma3-12B-Instruct, and Qwen2.5-14B-Instruct. Settings are chosen to balance performance and training efficiency.}
\renewcommand{\arraystretch}{1.2}
\renewcommand{\tabcolsep}{6pt}
\resizebox{0.95\linewidth}{!}{
\begin{tabular}{l|cccc}
\Xhline{1.2pt}
\textbf{Parameter} & \textbf{LLaMA2-7B} & \textbf{Mistralv3-7B} & \textbf{Gemma3-12B}  & \textbf{Qwen2.5-14B} \\
\Xhline{1.2pt}
Learning rate & $3 \times 10^{-4}$ & $3 \times 10^{-4}$ & $3 \times 10^{-4}$ & $3 \times 10^{-4}$ \\
Batch size & 16 & 16 & 12 & 12 \\
Gradient accumulation steps & 2 & 2 & 2 & 2 \\
Max sequence length & 256 & 256 & 256 & 256 \\
Training epochs & 3 & 3 & 3 & 3 \\
Weight decay & 0.01 & 0.01 & 0.01 & 0.01 \\
\Xhline{1.2pt}
\end{tabular}
}
\label{tab:llama_hyperparameters}
\end{table}

\paragraph{Inference Throughput.}
We measure the inference throughput of different LLMs across batch sizes, as shown in \Cref{fig:inference_throughput}. Given 100 random samples, we run batched inference and compute throughput as the number of generated tokens divided by the inference time for each batch. We then report the average throughput across all batches for each model.

\paragraph{Compute Resources.} The compute resource used in our experiments consists of 8 NVIDIA H100 GPUs, each with 80GB of memory.

\subsection{Additional Experiments}
\label{app:add_exp}

\begin{figure}[t]
    \centering
    \includegraphics[width=\linewidth]{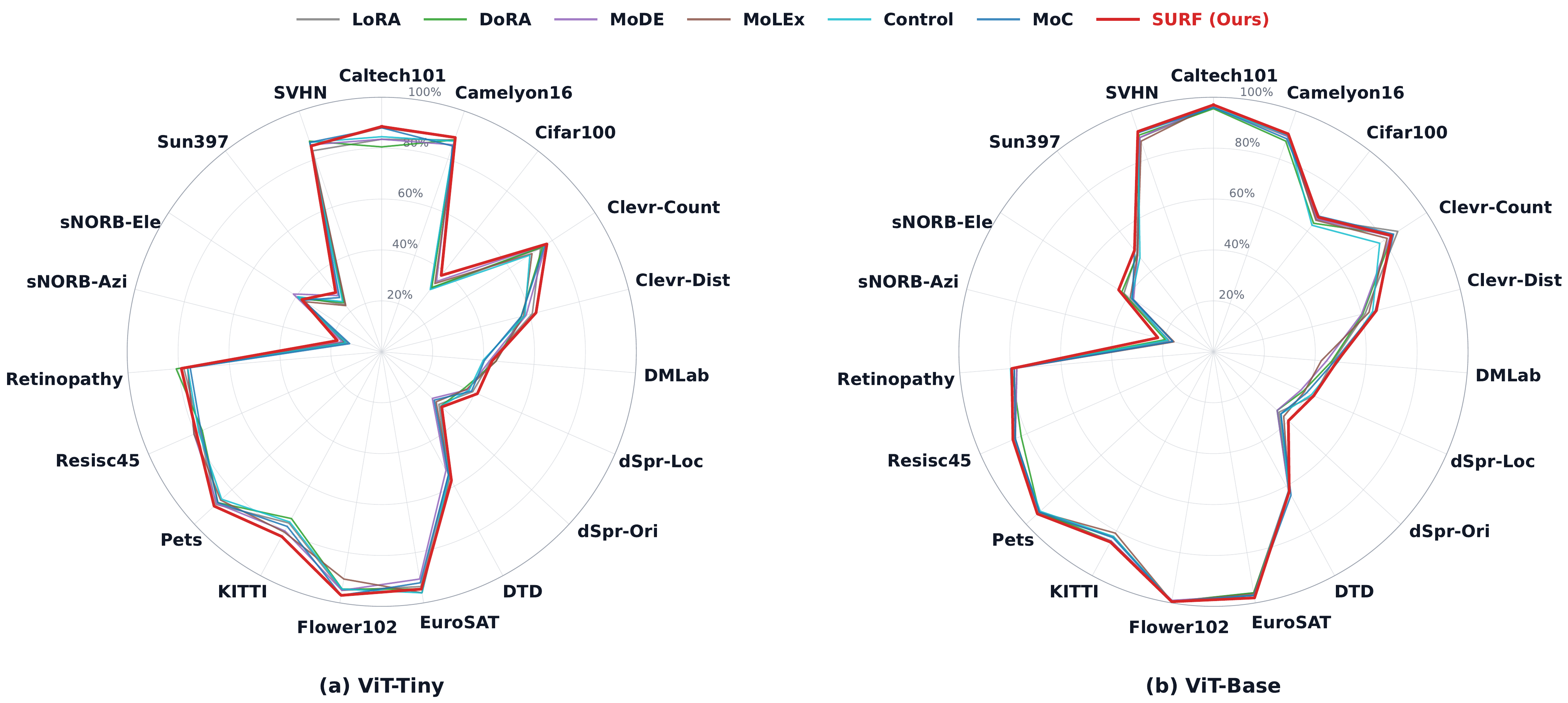}
\caption{Benchmark comparison of LoRA, DoRA, MoDE, MoLEx, Control, MoC, and SURF on VTAB across 19 datasets, shown separately for ViT-Tiny (left) and ViT-Base (right). Values indicate classification accuracy, with the outer ring corresponding to 100\%.}
\label{fig:vit_radar_surf}
\end{figure}

\paragraph{Vision Tasks.} We report detailed results for all methods across the 19 VTAB datasets and the two pretrained models, together with radar-chart visualizations for a more comprehensive comparison. See \Cref{table:vit_detailed_accuracy} and \Cref{fig:vit_radar_surf} for details.

\begin{table}[t]
\centering
\caption{Single-request inference latency on Mistralv3-7B with batch size $1$, KV caching, and $128$ generated tokens. We report autoregressive decoding latency (ms/token) and prefill latency (ms) for prompt lengths of $512$ and $1024$. Lower is better.}
\label{tab:decode_latency}
\resizebox{\linewidth}{!}{
\begin{tabular}{lcccccc}
\toprule
& \multicolumn{3}{c}{Prompt Length 512}
& \multicolumn{3}{c}{Prompt Length 1024} \\
\cmidrule(lr){2-4}\cmidrule(lr){5-7}
Method
& Decode (ms/tok) & vs. LoRA & Prefill (ms)
& Decode (ms/tok) & vs. LoRA & Prefill (ms) \\
\midrule
LoRA (Merged)
& $\mathbf{13.045 \pm 0.005}$ & $\mathbf{1.00\times}$ & $\mathbf{34.6}$
& $\mathbf{13.210 \pm 0.002}$ & $\mathbf{1.00\times}$ & $\mathbf{57.2}$ \\

MoDE
& $18.289 \pm 0.003$ & $1.40\times$ & $43.1$
& $18.418 \pm 0.006$ & $1.39\times$ & $69.8$ \\

MoLEx
& $51.189 \pm 0.481$ & $3.92\times$ & $86.2$
& $54.399 \pm 1.008$ & $4.12\times$ & $130.9$ \\

Control
& $14.377 \pm 0.005$ & $1.10\times$ & $37.3$
& $14.529 \pm 0.003$ & $1.10\times$ & $60.7$ \\

MoC
& $36.878 \pm 0.114$ & $2.83\times$ & $56.6$
& $36.224 \pm 0.386$ & $2.74\times$ & $78.9$ \\

SURF
& $\mathbf{13.678 \pm 0.003}$ & $\mathbf{1.05\times}$ & $\mathbf{36.7}$
& $\mathbf{13.821 \pm 0.003}$ & $\mathbf{1.05\times}$ & $\mathbf{60.9}$ \\
\bottomrule
\end{tabular}
}
\end{table}


\begin{table}[t]
\centering
\caption{\da{Decomposition of single-request decode latency on Mistral-7B (batch size $1$, KV cache, $128$ generated tokens; same GPU and totals as \Cref{tab:decode_latency}). SURF uses $6$ grouped interventions (shared rank $2731$, top-$32$); Control uses $64$ sub-block interventions with the same parameter budget ($33.6$M). Components are paired differences between nested variants of the same model (backbone $\to$ wrappers $\to$ +movement $\to$ +controller $\to$ +routing) over $20$ prompts.}}
\label{tab:rebuttal_breakdown}
\resizebox{\linewidth}{!}{
\begin{tabular}{lcccc}
\toprule
& \multicolumn{2}{c}{\da{Prompt Length 512}} & \multicolumn{2}{c}{\da{Prompt Length 1024}} \\
\cmidrule(lr){2-3}\cmidrule(lr){4-5}
\da{Component} & \da{Decode (ms/tok)} & \da{Share} & \da{Decode (ms/tok)} & \da{Share} \\
\midrule
\da{LoRA (Merged) / backbone} & \da{$13.045$} & \da{--} & \da{$13.210$} & \da{--} \\
\da{\quad + Wrapper dispatch} & \da{$0.000$} & \da{$0\%$} & \da{$0.000$} & \da{$0\%$} \\
\da{\quad + Activation movement} & \da{$0.082$} & \da{$13\%$} & \da{$0.077$} & \da{$13\%$} \\
\da{\quad + Controller computation} & \da{$0.231$} & \da{$36\%$} & \da{$0.225$} & \da{$37\%$} \\
\da{\quad + Routing (gate, top-$k$, softmax)} & \da{$0.320$} & \da{$51\%$} & \da{$0.309$} & \da{$51\%$} \\
\midrule
\da{SURF ($6$ interventions)} & \da{$\mathbf{13.678}$ ($1.05\times$)} & \da{$100\%$} & \da{$\mathbf{13.821}$ ($1.05\times$)} & \da{$100\%$} \\
\da{Per-layer SURF ($32$ interventions, same controller)} & \da{$16.265$ ($1.25\times$)} & & \da{$16.394$ ($1.24\times$)} & \\
\da{Control ($64$ sub-block interventions, same params)} & \da{$14.377$ ($1.10\times$)} & & \da{$14.529$ ($1.10\times$)} & \\
\midrule
\da{Offline grouping (once per model, before training)} & \multicolumn{4}{c}{\da{$2.3$\,s ($\approx 0.01\%$ of one fine-tuning run); not part of inference latency}} \\
\bottomrule
\end{tabular}
}
\end{table}

\paragraph{Single-Token Autoregressive Decoding Latency.}
Beyond batched throughput, we evaluate single-request autoregressive
decoding with KV caching, where each decoding step processes one new
token ($m_X=1$). \da{Here we use NVIDIA RTX PRO 6000 to benchmark across the methods}. As shown in \Cref{tab:decode_latency}, SURF incurs only
a $1.05\times$ latency overhead relative to merged LoRA, requiring
$13.68$ and $13.82$ ms/token for prompt lengths of $512$ and $1024$,
respectively. This is lower than Control ($1.10\times$), MoDE
($1.39$--$1.40\times$), MoC ($2.74$--$2.83\times$), and MoLEx
($3.92$--$4.12\times$). Thus, dynamic Top-$k$ feature routing and
groupwise projections introduce limited additional latency even in the
batch-$1$ KV-cached regime. Decode latency also remains nearly unchanged
as the prompt length doubles, consistent with effective KV caching.
Together with the batched-throughput results, these results show that
SURF improves throughput while remaining close to the decoding latency
of a statically merged adapter.

\paragraph{\da{Inference Efficiency Breakdown.}}
\da{To further analyze SURF's inference efficiency, we decompose
single-request decoding latency into activation movement, controller computation, and routing overhead
(\Cref{tab:rebuttal_breakdown}). Similarity-guided grouping reduces the number of interventions, eliminating approximately $80$--$81\%$ of the per-layer adaptation overhead while retaining the same controller. For SURF, routing accounts for $51\%$
of the remaining overhead, followed by controller computation ($36\%$) and activation movement ($13\%$).
Despite these additional costs, SURF achieves only
$1.05\times$ the decoding latency of merged LoRA,
compared with $1.10\times$ for Control.
Offline grouping takes approximately $2.3$ seconds
($0.011\%$ of fine-tuning time) and is performed only
once before training, introducing no additional
inference-time grouping cost.}

\paragraph{Time-Series Tasks.} We report detailed results for four representative methods across the 4 time-series datasets and the two pretrained models, across different output prediction lengths. See \Cref{tab:gpt2_base_ts_full} and \Cref{tab:gpt2_large_ts_full} for details.
\begin{table*}[t]
\caption{Full long-term forecasting results using GPT2. 
We use prediction length $H \in \{96,192,336,720\}$. 
Lower MSE and MAE indicate better performance. 
\textbf{Black}: best, {\color{red}\textbf{Red}}: second best.}
\label{tab:gpt2_base_ts_full}
\vskip 0.15in
\begin{center}
\begin{small}
\scalebox{0.90}{
\setlength\tabcolsep{6pt}
\begin{tabular}{c|c|cc|cc|cc|cc}
\toprule

\multicolumn{2}{c|}{Methods}
& \multicolumn{2}{c|}{LoRA}
& \multicolumn{2}{c|}{Control}
& \multicolumn{2}{c|}{MoC}
& \multicolumn{2}{c}{SURF} \\

\midrule

\multicolumn{2}{c|}{Metric}
& MSE & MAE
& MSE & MAE
& MSE & MAE
& MSE & MAE \\

\midrule

\multirow{5}{*}{\rotatebox{90}{$Weather$}}
& 96  & 0.152 & 0.205 & 0.150 & 0.201 & 0.154 & 0.204 & 0.148 & 0.201 \\
& 192 & 0.195 & 0.242 & 0.200 & 0.249 & 0.206 & 0.254 & 0.193 & 0.243 \\
& 336 & 0.251 & 0.286 & 0.248 & 0.287 & 0.272 & 0.299 & 0.246 & 0.281 \\
& 720 & 0.326 & 0.338 & 0.324 & 0.339 & 0.344 & 0.347 & 0.315 & 0.331 \\
& Avg
& \color{red}\textbf{0.231} & \color{red}\textbf{0.268}
& \color{red}\textbf{0.231} & 0.269
& 0.244 & 0.276
& \textbf{0.226} & \textbf{0.264} \\

\midrule

\multirow{5}{*}{\rotatebox{90}{$ETTh1$}}
& 96  & 0.388 & 0.406 & 0.378 & 0.399 & 0.386 & 0.403 & 0.360 & 0.386 \\
& 192 & 0.436 & 0.432 & 0.424 & 0.423 & 0.419 & 0.421 & 0.408 & 0.411 \\
& 336 & 0.457 & 0.446 & 0.454 & 0.440 & 0.452 & 0.441 & 0.440 & 0.438 \\
& 720 & 0.492 & 0.480 & 0.510 & 0.485 & 0.479 & 0.472 & 0.460 & 0.463 \\
& Avg
& 0.443 & 0.441
& 0.441 & 0.437
& \color{red}\textbf{0.434} & \color{red}\textbf{0.434}
& \textbf{0.417} & \textbf{0.425} \\

\midrule

\multirow{5}{*}{\rotatebox{90}{$ETTm1$}}
& 96  & 0.303 & 0.353 & 0.305 & 0.352 & 0.293 & 0.350 & 0.290 & 0.345 \\
& 192 & 0.333 & 0.372 & 0.338 & 0.376 & 0.337 & 0.376 & 0.324 & 0.365 \\
& 336 & 0.368 & 0.392 & 0.370 & 0.396 & 0.376 & 0.395 & 0.358 & 0.382 \\
& 720 & 0.420 & 0.429 & 0.414 & 0.426 & 0.426 & 0.420 & 0.406 & 0.405 \\
& Avg
& \color{red}\textbf{0.356} & 0.386
& 0.357 & 0.387
& 0.358 & \color{red}\textbf{0.385}
& \textbf{0.345} & \textbf{0.374} \\

\midrule

\multirow{5}{*}{\rotatebox{90}{$ECL$}}
& 96  & 0.135 & 0.231 & 0.133 & 0.228 & 0.135 & 0.230 & 0.130 & 0.225 \\
& 192 & 0.151 & 0.246 & 0.151 & 0.246 & 0.151 & 0.246 & 0.150 & 0.244 \\
& 336 & 0.166 & 0.261 & 0.165 & 0.260 & 0.167 & 0.262 & 0.164 & 0.258 \\
& 720 & 0.206 & 0.295 & 0.204 & 0.292 & 0.206 & 0.295 & 0.204 & 0.294 \\
& Avg
& 0.165 & 0.258
& \color{red}\textbf{0.163} & \color{red}\textbf{0.257}
& 0.165 & 0.258
& \textbf{0.162} & \textbf{0.255} \\

\midrule

\multicolumn{2}{c|}{Average}
& \color{red}\textbf{0.299} & 0.338
& 0.298 & \color{red}\textbf{0.337}
& 0.300 & 0.338
& \textbf{0.287} & \textbf{0.329} \\

\bottomrule
\end{tabular}
}
\end{small}
\end{center}
\vskip -0.1in
\end{table*}

\begin{table*}[t]
\caption{Full long-term forecasting results using GPT2-Large. 
We use prediction length $H \in \{96,192,336,720\}$. 
Lower MSE and MAE indicate better performance. 
\textbf{Black}: best, {\color{red}\textbf{Red}}: second best.}
\label{tab:gpt2_large_ts_full}
\vskip 0.15in
\begin{center}
\begin{small}
\scalebox{0.90}{
\setlength\tabcolsep{6pt}
\begin{tabular}{c|c|cc|cc|cc|cc}
\toprule

\multicolumn{2}{c|}{Methods}
& \multicolumn{2}{c|}{LoRA}
& \multicolumn{2}{c|}{Control}
& \multicolumn{2}{c|}{MoC}
& \multicolumn{2}{c}{SURF} \\

\midrule

\multicolumn{2}{c|}{Metric}
& MSE & MAE
& MSE & MAE
& MSE & MAE
& MSE & MAE \\

\midrule

\multirow{5}{*}{\rotatebox{90}{$Weather$}}
& 96  & 0.158 & 0.208 & 0.161 & 0.211 & 0.155 & 0.207 & 0.150 & 0.199 \\
& 192 & 0.228 & 0.263 & 0.208 & 0.265 & 0.219 & 0.262 & 0.199 & 0.247 \\
& 336 & 0.314 & 0.324 & 0.290 & 0.307 & 0.275 & 0.301 & 0.251 & 0.287 \\
& 720 & 0.398 & 0.380 & 0.384 & 0.374 & 0.375 & 0.380 & 0.319 & 0.339 \\
& Avg
& 0.275 & 0.294
& 0.261 & 0.289
& \color{red}\textbf{0.256} & \color{red}\textbf{0.288}
& \textbf{0.230} & \textbf{0.268} \\

\midrule

\multirow{5}{*}{\rotatebox{90}{$ETTh1$}}
& 96  & 0.387 & 0.406 & 0.400 & 0.418 & 0.409 & 0.419 & 0.370 & 0.390 \\
& 192 & 0.436 & 0.435 & 0.460 & 0.447 & 0.439 & 0.439 & 0.425 & 0.423 \\
& 336 & 0.519 & 0.495 & 0.445 & 0.445 & 0.459 & 0.454 & 0.436 & 0.434 \\
& 720 & 0.485 & 0.476 & 0.477 & 0.468 & 0.570 & 0.530 & 0.475 & 0.468 \\
& Avg
& 0.457 & 0.453
& \color{red}\textbf{0.446} & \color{red}\textbf{0.444}
& 0.469 & 0.461
& \textbf{0.427} & \textbf{0.429} \\

\midrule

\multirow{5}{*}{\rotatebox{90}{$ETTm1$}}
& 96  & 0.316 & 0.364 & 0.320 & 0.365 & 0.322 & 0.362 & 0.302 & 0.350 \\
& 192 & 0.359 & 0.386 & 0.352 & 0.387 & 0.362 & 0.390 & 0.343 & 0.381 \\
& 336 & 0.385 & 0.404 & 0.405 & 0.414 & 0.378 & 0.402 & 0.377 & 0.402 \\
& 720 & 0.455 & 0.449 & 0.442 & 0.439 & 0.440 & 0.443 & 0.418 & 0.427 \\
& Avg
& 0.379 & 0.401
& 0.380 & 0.401
& \color{red}\textbf{0.375} & \color{red}\textbf{0.399}
& \textbf{0.360} & \textbf{0.390} \\

\midrule

\multirow{5}{*}{\rotatebox{90}{$ECL$}}
& 96  & 0.137 & 0.235 & 0.136 & 0.234 & 0.141 & 0.239 & 0.130 & 0.229 \\
& 192 & 0.154 & 0.250 & 0.152 & 0.246 & 0.155 & 0.252 & 0.145 & 0.244 \\
& 336 & 0.168 & 0.264 & 0.167 & 0.264 & 0.168 & 0.264 & 0.164 & 0.257 \\
& 720 & 0.211 & 0.301 & 0.206 & 0.295 & 0.212 & 0.302 & 0.201 & 0.289 \\
& Avg
& 0.167 & 0.262
& \color{red}\textbf{0.165} & \color{red}\textbf{0.260}
& 0.169 & 0.264
& \textbf{0.160} & \textbf{0.255} \\

\midrule

\multicolumn{2}{c|}{Average}
& 0.319 & 0.353
& \color{red}\textbf{0.313} & \color{red}\textbf{0.349}
& 0.317 & 0.353
& \textbf{0.294} & \textbf{0.335} \\

\bottomrule
\end{tabular}
}
\end{small}
\end{center}
\vskip -0.1in
\end{table*}

\paragraph{Feature Communication.}
We analyze feature reuse across different pool sizes $R$, Top-$k$ budgets, and
fixed/adaptive routing schemes. For each setting, we evaluate $256$ randomly
sampled prompts from each of the eight commonsense reasoning datasets under
$\tau=0.96$, yielding $28$ groups. Since feature selection is token-dependent,
we summarize routing by how frequently each feature is selected. Let $C_{c,r}$
be the number of valid tokens for which group $c$ selects feature $r$, and let
$N_c$ be the total number of valid tokens processed by that group. We define
the empirical selection frequency $\nu_{c,r}=C_{c,r}/N_c$, i.e., the fraction
of tokens at group $c$ that select feature $r$. Since each token selects $k_c$
features, $\sum_{r=1}^{R}\nu_{c,r}=k_c$. 

We report three quantities. \textbf{Budget Reuse} is
$1-\sum_r\max_c\nu_{c,r}/\sum_c k_c$ and measures how much of the aggregate
routing budget is reused across groups rather than assigned to group-specific
features. \textbf{Shared Features} is the share of the aggregate selection
frequency that is duplicated across groups,
$\sum_r\nu^{(2)}_r/\sum_r\max_c\nu_{c,r}$, where $\nu^{(2)}_r$ denotes the
second-largest selection frequency at feature $r$; it is $0$ when every feature
serves a single group and approaches $1$ when all groups route identically.
\textbf{Average Pairwise Jaccard} averages the frequency-weighted overlap
$\sum_r\min(\nu_{i,r},\nu_{j,r})/\sum_r\max(\nu_{i,r},\nu_{j,r})$
over all $\binom{28}{2}=378$ group pairs. All three reduce to their set-based
counterparts when $\nu$ is binary.

\begin{figure}[t]
\centering
\includegraphics[width=\linewidth]{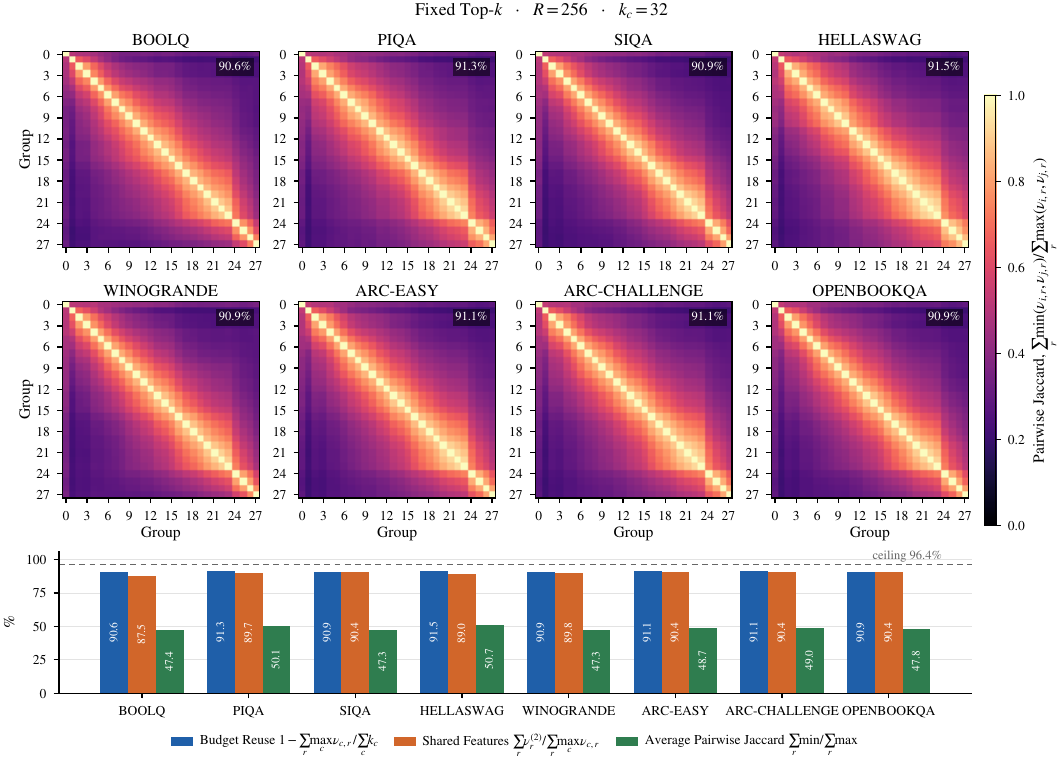}
\caption{SURF Feature Communication: Fixed Scheme, $R=256$, $\tau=0.96$, Top-$k=32$.}
\label{fig:surf-f-r256}
\end{figure}

\begin{figure}[t]
\centering
\includegraphics[width=\linewidth]{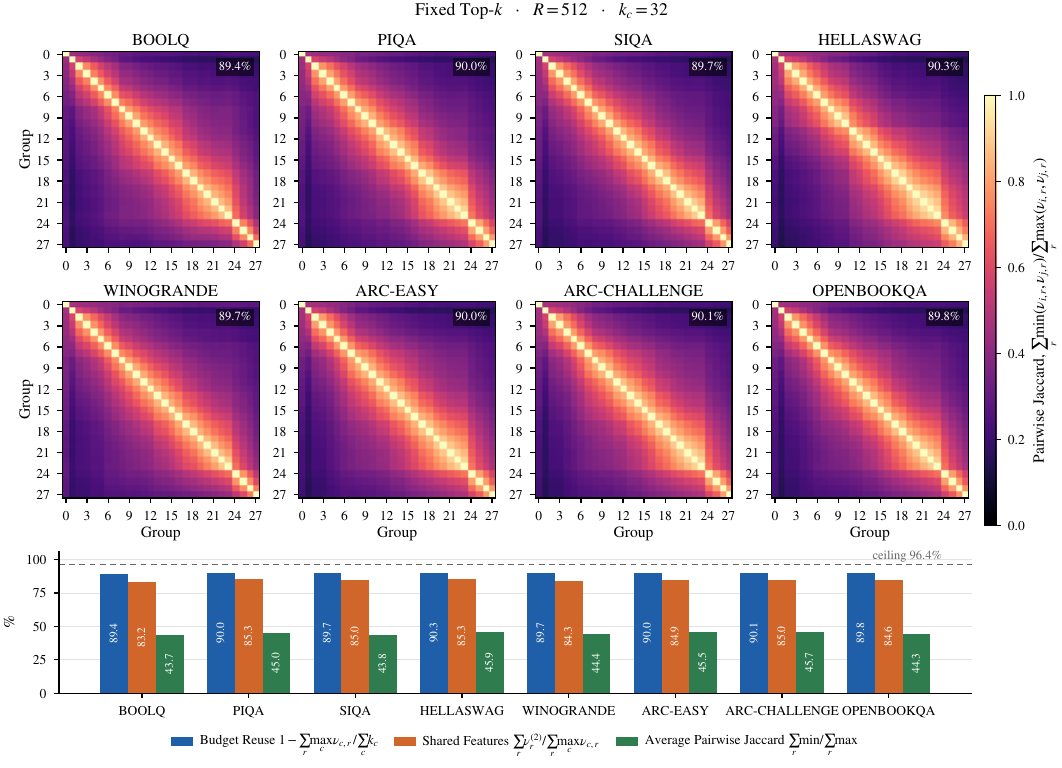}
\caption{SURF Feature Communication: Fixed Scheme, $R=512$, $\tau=0.96$, Top-$k=32$.}
\label{fig:surf-f-r512}
\end{figure}

\begin{figure}[t]
\centering
\includegraphics[width=\linewidth]{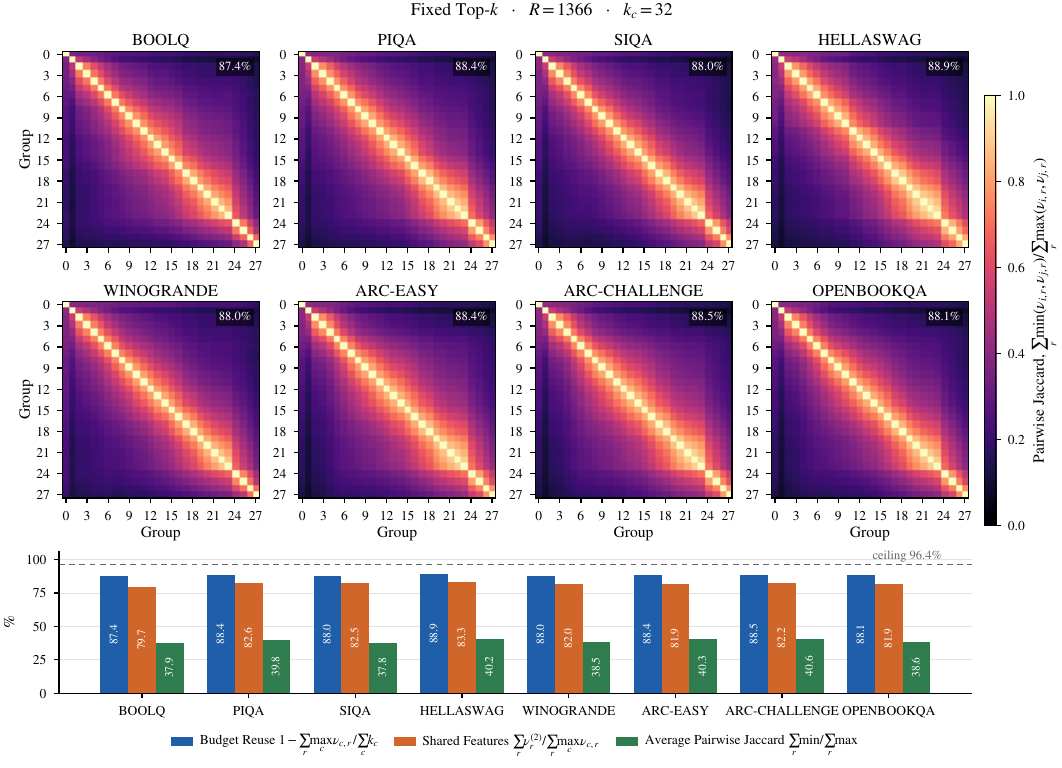}
\caption{SURF Feature Communication: Fixed Scheme, $R=1366$, $\tau=0.96$, Top-$k=32$.}
\label{fig:surf-f-r1366}
\end{figure}

\begin{figure}[t]
\centering
\includegraphics[width=\linewidth]{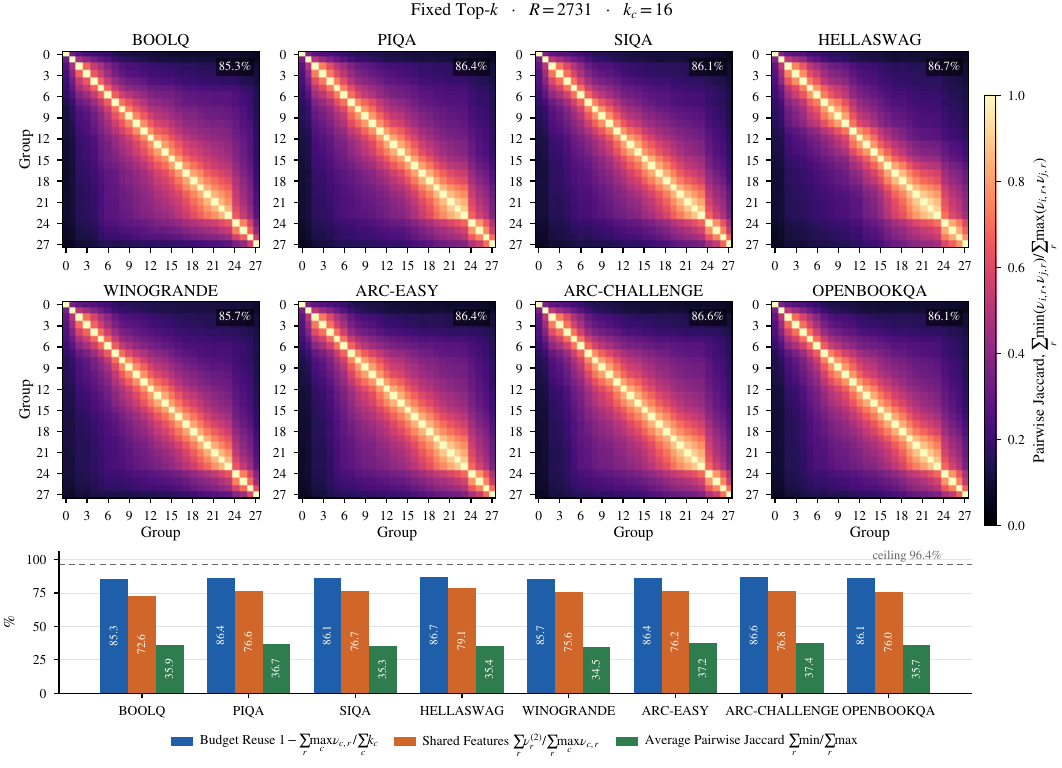}
\caption{SURF Feature Communication: Fixed Scheme, $R=2731$, $\tau=0.96$, Top-$k=16$.}
\label{fig:surf-f-k16}
\end{figure}

\begin{figure}[t]
\centering
\includegraphics[width=\linewidth]{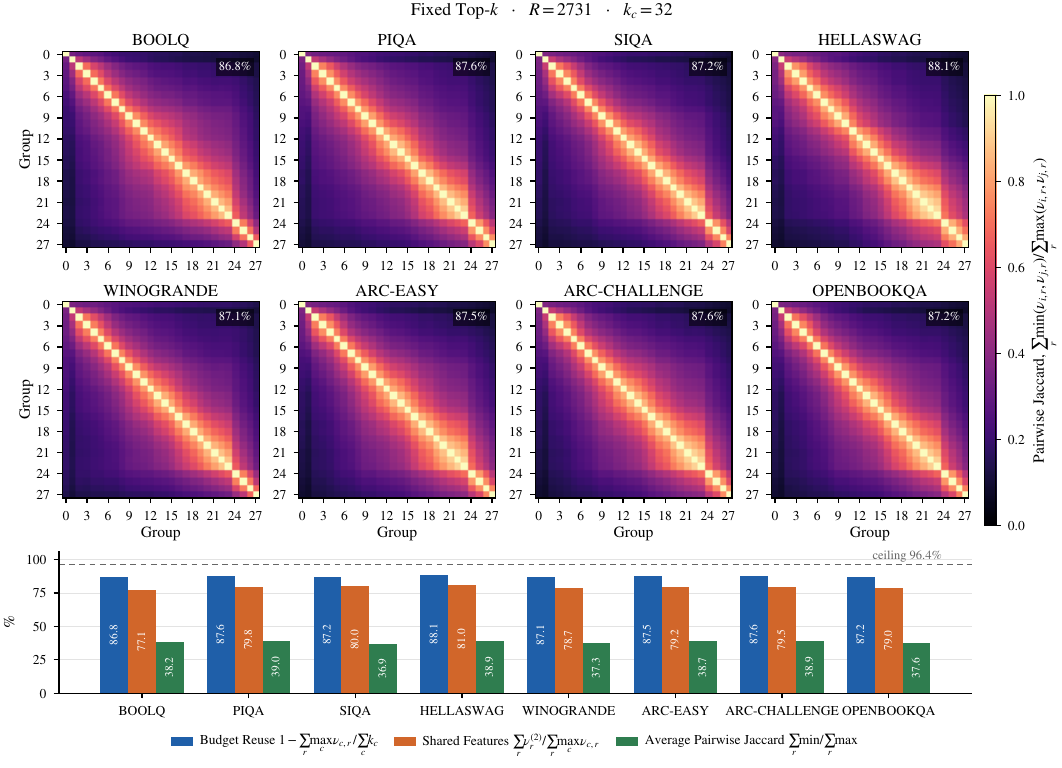}
\caption{SURF Feature Communication: Fixed Scheme, $R=2731$, $\tau=0.96$, Top-$k=32$.}
\label{fig:surf-f-k32}
\end{figure}

\begin{figure}[t]
\centering
\includegraphics[width=\linewidth]{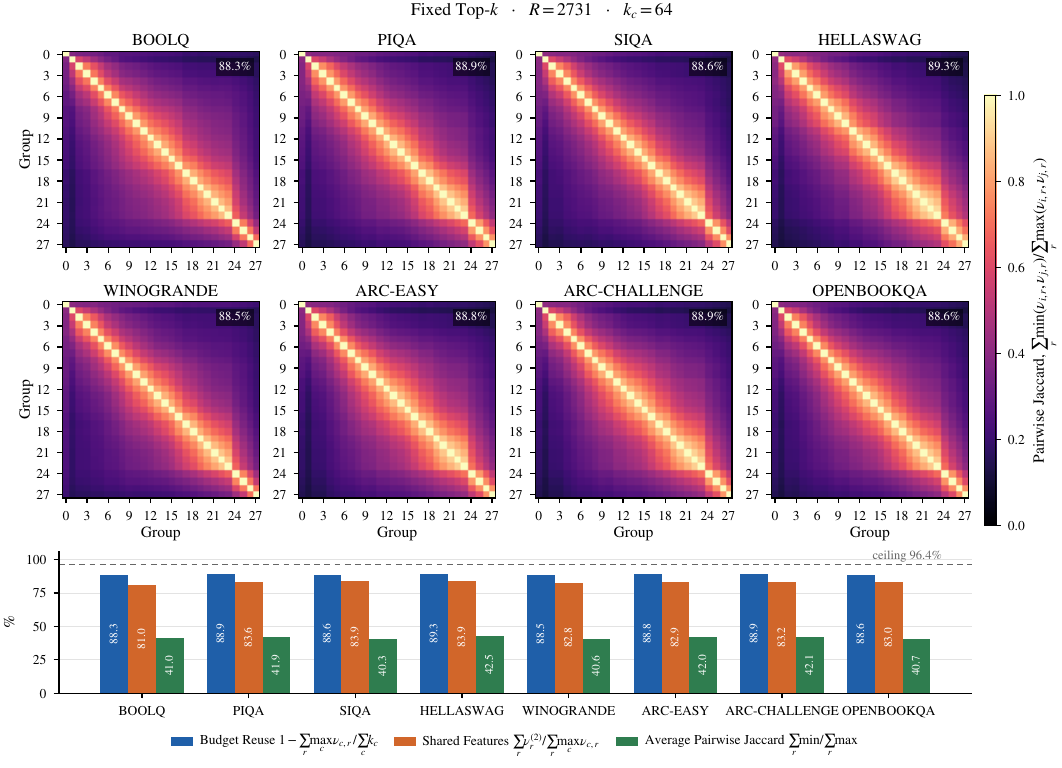}
\caption{SURF Feature Communication: Fixed Scheme, $R=2731$, $\tau=0.96$, Top-$k=64$.}
\label{fig:surf-f-k64}
\end{figure}

\begin{figure}[t]
\centering
\includegraphics[width=\linewidth]{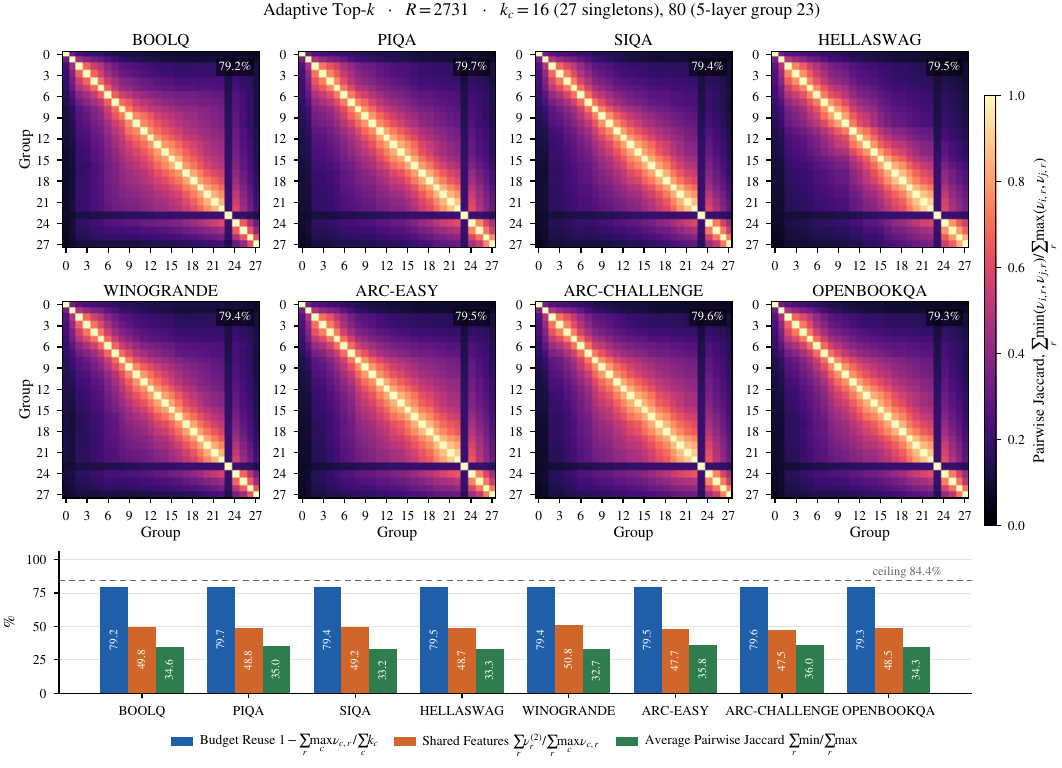}
\caption{SURF Feature Communication: Adaptive Scheme, $R=2731$, $\tau=0.96$, Top-$k=16$.}
\label{fig:surf-a-k16}
\end{figure}

\begin{figure}[t]
\centering
\includegraphics[width=\linewidth]{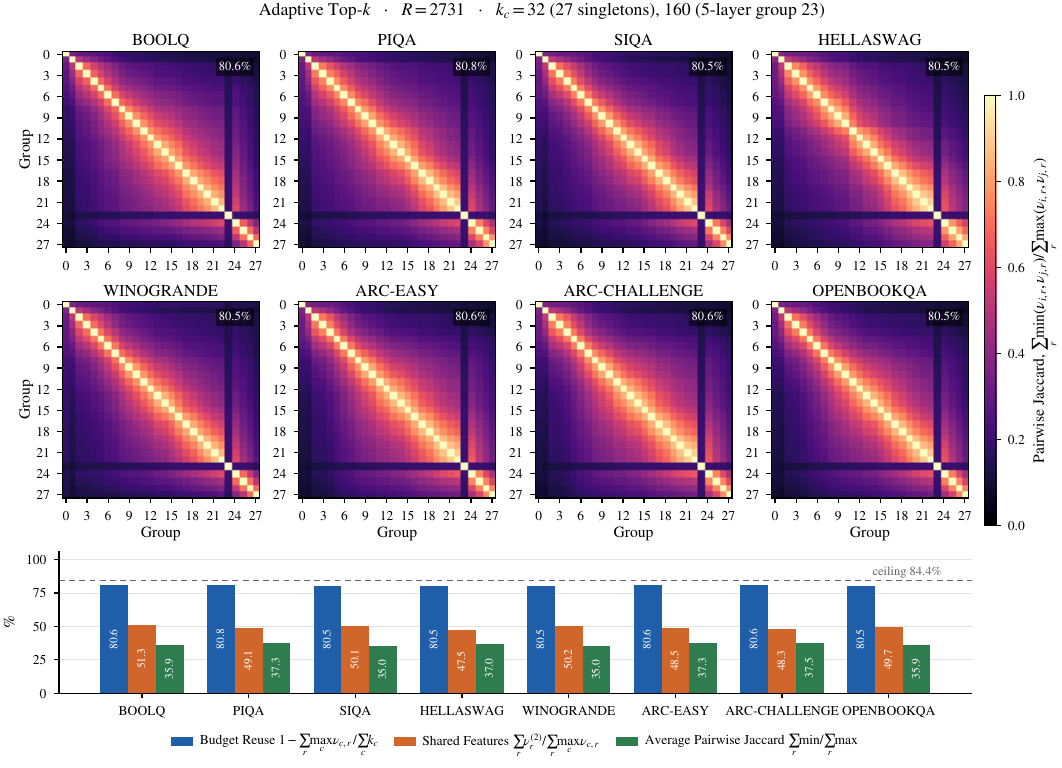}
\caption{SURF Feature Communication: Adaptive Scheme, $R=2731$, $\tau=0.96$, Top-$k=32$.}
\label{fig:surf-a-k32}
\end{figure}

\begin{figure}[t]
\centering
\includegraphics[width=\linewidth]{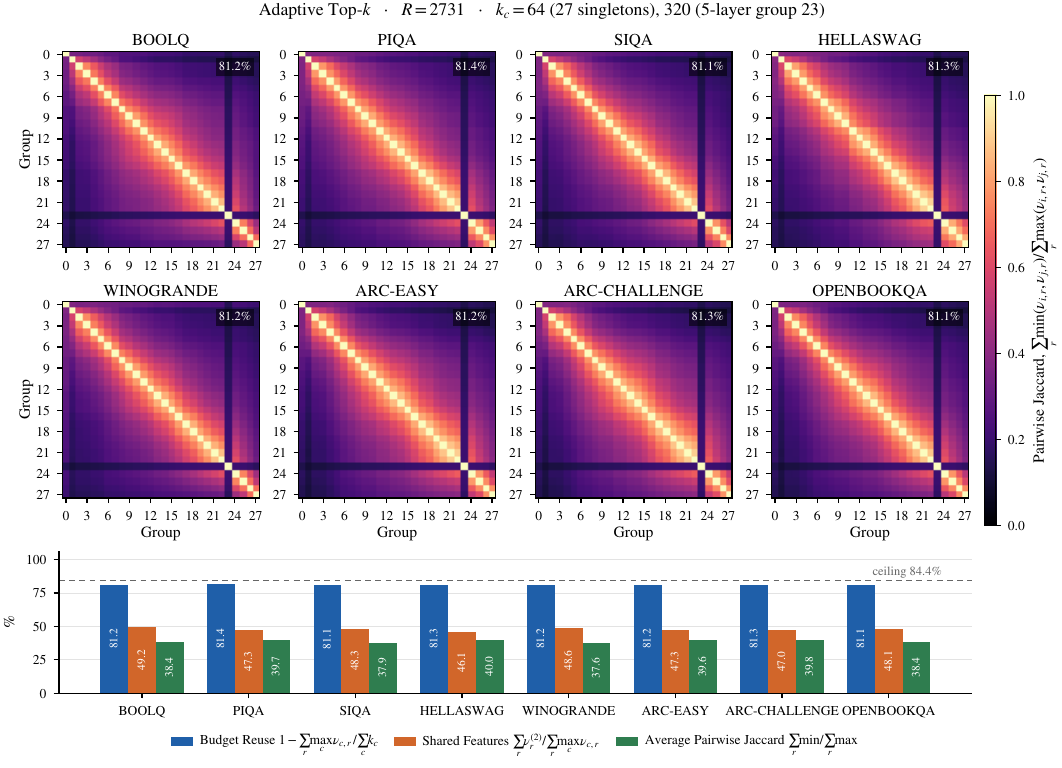}
\caption{SURF Feature Communication: Adaptive Scheme, $R=2731$, $\tau=0.96$, Top-$k=64$.}
\label{fig:surf-a-k64}
\end{figure}

Because each feature can contribute at most one unit of selection frequency to
a group, a finite pool necessarily induces reuse when $\sum_c k_c>R$. In this
regime Budget Reuse is bounded below by $1-R/\sum_c k_c$ and above by
$1-\max_c k_c/\sum_c k_c$; the lower bound is attained only by maximally
disjoint routing and is therefore a floor, not a target. See \Cref{fig:surf-f-r256,fig:surf-f-r512,fig:surf-f-r1366,fig:surf-f-k16,fig:surf-f-k32,fig:surf-f-k64,fig:surf-a-k16,fig:surf-a-k32,fig:surf-a-k64} for the details.

\section{Ablation Studies}\label{appendix:ablation}

\subsection{\da{Intervention Frequency and Grouping Locations}}
\label{app:intervention_frequency}

\da{We further examine the effects of intervention frequency and
grouping locations on Mistralv3-7B-Instruct without MoF.
We vary the number of interventions $C\in\{4,8,16\}$
across Uniform, Random, and Similarity-Guided grouping.
All configurations use identical training settings and
matched trainable-parameter budgets ($0.46\%$), with controller ranks allocated proportionally
to group size ($r_c = r_{\mathrm{base}}|G_c|$),
preserving the aggregate controller capacity.
We report single-seed average accuracy across eight
commonsense benchmarks and decoding latency for 512-token prompts.}

\begin{table}[t]
\centering

\caption{\da{Accuracy and decoding latency across intervention
counts and grouping strategies on Mistralv3-7B-Instruct
without MoF (single seed). All settings use matched
trainable-parameter budgets ($0.46\%$).
Parentheses indicate latency overhead relative to merged LoRA
($13.045$ ms/token; presented in \Cref{tab:decode_latency}).}}

\label{tab:intervention_frequency}
\renewcommand\arraystretch{1.2}
\resizebox{\linewidth}{!}{
\begin{tabular}{c|c|cc|cc|cc}
\Xhline{1.2pt}
\rowcolor{cyan!20}
\textbf{\# Ctrl.}
& \textbf{Param. (\%)}
& \multicolumn{2}{c|}{\textbf{Uniform}}
& \multicolumn{2}{c|}{\textbf{Random}}
& \multicolumn{2}{c}{\textbf{Similarity-Guided}} \\
\cline{3-8}
& & \textbf{Avg}
& \textbf{Latency (ms/tok)}
& \textbf{Avg}
& \textbf{Latency (ms/tok)}
& \textbf{Avg}
& \textbf{Latency (ms/tok)} \\
\hline

4 & 0.46
& 82.9 & 13.310 (+0.265)
& 80.2 & 13.324 (+0.279)
& \textbf{84.0} & \textbf{13.299 (+0.254)} \\

\rowcolor{gray!10}
8 & 0.46
& 84.2 & 13.548 (+0.503)
& 83.8 & 13.522 (+0.477)
& \textbf{85.2} & \textbf{13.375 (+0.330)} \\

\rowcolor{surfcolor}
16 & 0.46
& 84.8 & 13.551 (+0.506)
& 85.1 & 13.614 (+0.569)
& \textbf{85.8} & \textbf{13.495 (+0.450)} \\

\Xhline{1.2pt}
\end{tabular}
}
\end{table}

\da{At matched intervention counts, similarity-guided
grouping achieves the highest accuracy, outperforming
the strongest alternative by $0.7$--$1.1$ percentage
points with comparable decoding latency.
Increasing interventions from $4$ to $16$ improves
its accuracy from $84.0\%$ to $85.8\%$, while
increasing latency by only $0.196$ ms/token ($1.5\%$).
These results suggest that intervention frequency
and grouping locations both influence the
accuracy--efficiency trade-off.
The three-seed grouping evaluation at $C=16$
is additionally reported in \Cref{tab:ablation_grouping}.}

\paragraph{Comparison with Full SURF.}
The latency results in \Cref{tab:intervention_frequency}
isolate the effect of grouping using conventional low-rank controllers without MoF, whereas \Cref{tab:rebuttal_breakdown}
evaluates full SURF with feature-level sharing and routing. Despite comparable trainable-parameter budgets, the two configurations differ in their per-intervention computational costs. In particular, MoF introduces additional operations for gating, Top-$k$ selection, and feature aggregation. This explains why full SURF with six interventions (13.678 ms/token) incurs slightly higher latency than the grouping-only control with sixteen interventions (13.495 ms/token).

When the controller architecture is held fixed, reducing the intervention count from 32 to 6 decreases decoding latency from 16.265 to 13.678 ms/token, as shown
in \Cref{tab:rebuttal_breakdown}.
These results highlight the importance of considering
both intervention frequency and per-intervention
computational cost when evaluating inference efficiency.

\subsection{\da{Training Memory Analysis}}
\label{app:memory_analysis}

\paragraph{\da{Stage-wise Memory Analysis.}}
\da{We examine the training-memory behavior of SURF by
isolating its similarity-guided grouping stage without
MoF on LLaMA2-7B and Mistralv3-7B-Instruct.
As shown in \Cref{tab:stage1_memory}, Stage 1 reduces
peak GPU memory by $7.0$ GB and $3.0$ GB relative
to LoRA, respectively, demonstrating that state-based
adaptation can provide memory savings on LLMs.
Incorporating Stage 2 improves average accuracy by
$2.4$ and $1.4$ percentage points, respectively,
at the cost of additional memory, bringing full
SURF's memory usage close to LoRA. These results
illustrate the memory--accuracy trade-off associated
with feature-level sharing and routing.}

\paragraph{\da{Memory Scaling with Trainable Parameters.}}
\da{We further compare LoRA and SURF across five
approximately matched trainable-parameter budgets
on Mistralv3-7B-Instruct
(\Cref{tab:memory_scaling}).
As the parameter budget increases from approximately
$0.1\%$ to $1.81\%$, peak GPU memory grows from
$51.8$ to $55.0$ GB for LoRA and from
$51.6$ to $55.4$ GB for SURF.
SURF achieves higher average accuracy across all
evaluated budgets while maintaining comparable
training memory. The modest changes in peak memory
relative to the substantial variation in trainable
parameters suggest that backbone storage and other
shared training costs contribute substantially to
the total memory footprint. Thus, reducing adapter
parameters alone does not guarantee proportional
reductions in peak training memory.}

\begin{table}[t]
\centering
\caption{\da{Training memory and performance comparison on
LLaMA2-7B and Mistralv3-7B-Instruct. SURF (Stage 1)
uses similarity-guided grouping without MoF, while
full SURF incorporates feature-level sharing and routing. LoRA, Control$^{*}$, and SURF are repeated from \Cref{tab:main_llm}.}}
\label{tab:stage1_memory}
\renewcommand\tabcolsep{6pt}
\renewcommand\arraystretch{1.2}
\resizebox{\linewidth}{!}{
\begin{tabular}{c|l|cccc}
\Xhline{1.2pt}
\rowcolor{cyan!20}
\textbf{Model}
& \textbf{Method}
& \textbf{\% Params}
& \textbf{Avg ($\uparrow$)}
& \textbf{Time (h) ($\downarrow$)}
& \textbf{GPU Mem. (GB) ($\downarrow$)} \\
\Xhline{1.2pt}

\multirow{4}{*}{LLaMA2-7B}
& LoRA
& 0.52 & 80.0 & 5.5 & 47.5 \\

& \cellcolor{gray!10}Control$^*$
& \cellcolor{gray!10}0.50
& \cellcolor{gray!10}79.6
& \cellcolor{gray!10}4.0
& \cellcolor{gray!10}42.6 \\

& SURF (Stage 1)
& 0.50 & 79.0 & 3.6 & \textbf{40.5} \\

\rowcolor{surfcolor}
\cellcolor{white}
& \textbf{SURF}
& \textbf{0.50}
& \textbf{81.4}
& 5.3 & 47.2 \\

\hline

\multirow{4}{*}{Mistralv3-7B}
& LoRA
& 0.49 & 77.5 & 5.8 & 54.3 \\

& \cellcolor{gray!10}Control$^*$
& \cellcolor{gray!10}0.46
& \cellcolor{gray!10}83.1
& \cellcolor{gray!10}4.0
& \cellcolor{gray!10}53.2 \\

& SURF (Stage 1)
& 0.46 & 85.2 & 3.8 & \textbf{51.3} \\

\rowcolor{surfcolor}
\cellcolor{white}
& \textbf{SURF}
& \textbf{0.46}
& \textbf{86.6}
& 6.0 & 54.9 \\

\Xhline{1.2pt}
\end{tabular}
}
\end{table}

\begin{table}[t]
\centering
\caption{\da{Accuracy, training time, and peak GPU memory
of LoRA and SURF across approximately matched
trainable-parameter budgets on Mistralv3-7B-Instruct.}}
\label{tab:memory_scaling}
\renewcommand\tabcolsep{7pt}
\renewcommand\arraystretch{1.2}
\resizebox{0.85\linewidth}{!}{
\begin{tabular}{l|cccc}
\Xhline{1.2pt}
\rowcolor{cyan!20}
\textbf{Method}
& \textbf{\% Params}
& \textbf{Avg ($\uparrow$)}
& \textbf{Time (h) ($\downarrow$)}
& \textbf{GPU Mem. (GB) ($\downarrow$)} \\
\Xhline{1.2pt}

& 0.10 & 76.6 & 3.8 & 51.8 \\
& 0.24 & 76.7 & 4.0 & 52.2 \\
& 0.49 & 77.5 & 5.8 & 54.3 \\
& 0.92 & 78.8 & 6.3 & 54.7 \\
\multirow{-5}{*}{LoRA}
& 1.81 & 79.6 & 6.6 & 55.0 \\

\hline

\rowcolor{surfcolor}
& 0.09 & \textbf{85.9} & 3.8 & 51.6 \\

\rowcolor{surfcolor}
& 0.23 & \textbf{86.3} & 3.9 & 52.1 \\

\rowcolor{surfcolor}
& 0.46 & \textbf{86.6} & 6.0 & 54.9 \\

\rowcolor{surfcolor}
& 0.92 & \textbf{86.5} & 6.3 & 55.2 \\

\rowcolor{surfcolor}
\multirow{-5}{*}{\textbf{SURF}}
& 1.81 & \textbf{86.5} & 6.7 & 55.4 \\

\Xhline{1.2pt}
\end{tabular}
}
\end{table}

\begin{figure}
    \centering
    \includegraphics[width=\linewidth]{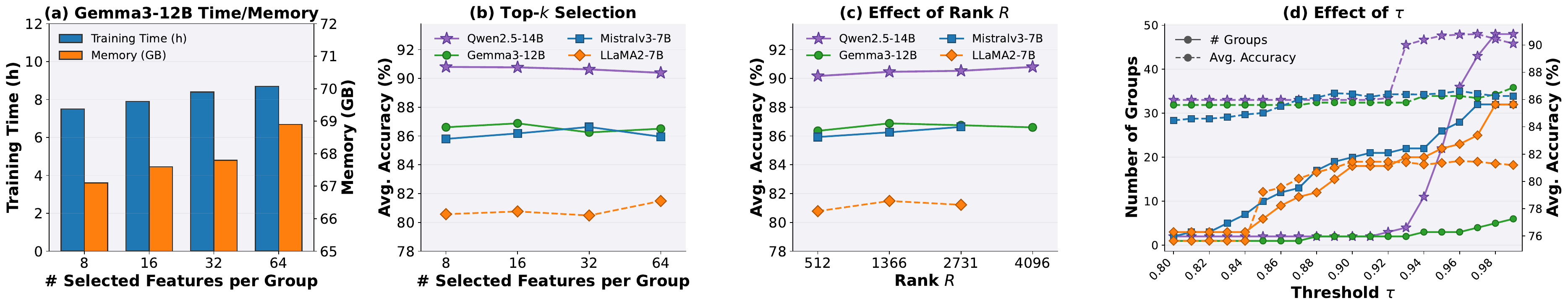}
    \caption{SURF ablations: (a) training time and GPU memory versus features per group on Gemma3-12B-Instruct; (b--d) performance across LLM backbones under varying (b) feature budget, (c) pool size $R$, and (d) cosine threshold $\tau$. Colors in (d) follow (b--c).}
    \label{fig:four_ablation_analysis}
\end{figure}

\subsection{\da{Fine-Grained vs. Coarse-Grained Control}}
\label{app:control_granularity}

We further investigate the effects of intervention granularity
and controller capacity on Mistralv3-7B-Instruct. We compare subblock-level and layerwise Control using the same linear controller architecture, $g(x)=BAx$, under matched parameter budgets and per-intervention ranks.
We also compare subblock-level MoF, layerwise MoF, and SURF using the same shared feature pool and Top-$k$ routing architecture under matched trainable-parameter budgets.

As shown in  \Cref{tab:control_granularity_appendix}, increasing subblock-level Control from rank 64 to 128 improves average accuracy from 83.1\% to 83.7\%, but underperforms rank-128 Layerwise Control (84.5\%), despite using twice as many trainable parameters. Under the same MoF architecture and parameter budget, accuracy increases from 85.3\% with 64 subblock interventions to 86.1\% with 32 layerwise interventions, and further to 86.6\% with only 6 similarity-guided interventions.

These findings suggest that adaptation quality depends not only on intervention frequency but also on how adaptation capacity is distributed across intervention
locations. However, they do not establish the general superiority of coarse-grained control. In particular, while we examine increased controller ranks for conventional subblock-level Control, we do not evaluate fine-grained MoF with additional feature capacity. A more comprehensive characterization of the interaction between intervention granularity, controller capacity, and optimization dynamics remains an important direction for future work.

\begin{table}[t]
\centering

\begin{minipage}{0.41\linewidth}
\vspace{0pt}
\centering
\caption{Ablation of SURF components under fixed and adaptive settings.}
\vspace{0.5em}
\label{tab:surf_component_ablation}
\renewcommand\arraystretch{1.2}
\resizebox{\linewidth}{!}{
\begin{tabular}{c|l|cc}
\Xhline{1.2pt}
\rowcolor{cyan!20}
\textbf{Model}
& \textbf{SURF}
& \textbf{Fixed} ($\uparrow$)
& \textbf{Adaptive} ($\uparrow$) \\
\Xhline{1.2pt}

\multirow{3}{*}{Mistralv3-7B}
& \cellcolor{surfcolor}\textbf{Full}
& \cellcolor{surfcolor}\textbf{86.6}
& \cellcolor{surfcolor}\textbf{86.2} \\

& w/o grouping
& 86.1
& -- \\

& \cellcolor{gray!10}w/o MoF
& \cellcolor{gray!10}86.2
& \cellcolor{gray!10}85.2 \\

\hline

\multirow{3}{*}{Gemma3-12B}
& \cellcolor{surfcolor}\textbf{Full}
& \cellcolor{surfcolor}\textbf{86.7}
& \cellcolor{surfcolor}\textbf{86.9} \\

& w/o grouping
& 85.1
& -- \\

& \cellcolor{gray!10}w/o MoF
& \cellcolor{gray!10}84.4
& \cellcolor{gray!10}85.6 \\

\Xhline{1.2pt}
\end{tabular}
}
\end{minipage}
\hfill
\begin{minipage}{0.58\linewidth}
\vspace{0pt}
\centering
\caption{Ablation of SURF across generalized control families on VTAB benchmarks.}
\vspace{0.5em}
\label{tab:ablation_activation_vtab}
\renewcommand\arraystretch{1.2}
\resizebox{\linewidth}{!}{
\begin{tabular}{c|l|cccc}
\Xhline{1.2pt}
\rowcolor{cyan!20}
\textbf{Model}
& \textbf{Activation}
& \textbf{Natural} ($\uparrow$)
& \textbf{Specialized} ($\uparrow$)
& \textbf{Structured} ($\uparrow$)
& \textbf{Avg} ($\uparrow$) \\
\Xhline{1.2pt}

\multirow{3}{*}{ViT-Tiny}
& \cellcolor{surfcolor}Identity
& \cellcolor{surfcolor}69.4
& \cellcolor{surfcolor}\textbf{85.5}
& \cellcolor{surfcolor}\textbf{49.3}
& \cellcolor{surfcolor}\textbf{64.3} \\

& SiLU
& \textbf{69.6}
& 84.3
& 47.5
& 63.4 \\

& \cellcolor{gray!10}Tanh
& \cellcolor{gray!10}68.6
& \cellcolor{gray!10}83.0
& \cellcolor{gray!10}45.7
& \cellcolor{gray!10}62.0 \\

\hline

\multirow{3}{*}{ViT-Base}
& \cellcolor{surfcolor}Identity
& \cellcolor{surfcolor}\textbf{80.3}
& \cellcolor{surfcolor}88.5
& \cellcolor{surfcolor}\textbf{54.1}
& \cellcolor{surfcolor}\textbf{71.0} \\

& SiLU
& 78.1
& \textbf{89.1}
& 52.4
& 69.6 \\

& \cellcolor{gray!10}Tanh
& \cellcolor{gray!10}77.9
& \cellcolor{gray!10}87.4
& \cellcolor{gray!10}50.7
& \cellcolor{gray!10}68.4 \\

\Xhline{1.2pt}
\end{tabular}
}
\end{minipage}
\end{table}

\begin{table}[t]
\centering
\caption{\da{Comparison of fine-grained and coarse-grained
control on Mistralv3-7B-Instruct. Capacity/site denotes
controller rank for Control and selected features for MoF.
Avg is the mean accuracy across eight commonsense benchmarks.}}
\label{tab:control_granularity_appendix}
\begingroup
\small
\setlength{\tabcolsep}{4pt}
\begin{tabular}{lcccc}
\toprule
Configuration & \# Ctrl. & Capacity/site & Params (\%) & Avg. ($\uparrow$) \\
\midrule
Subblock Control  & 64 & Rank-64  & 0.46 & 83.1 \\
Subblock Control  & 64 & Rank-128 & 0.92 & 83.7 \\
Layerwise Control & 32 & Rank-128 & 0.46 & 84.5 \\
\midrule
Subblock MoF      & 64 & Top-32 & 0.46 & 85.3 \\
Layerwise MoF     & 32 & Top-32 & 0.46 & 86.1 \\
SURF (Ours)       &  6 & Top-32 & 0.46 & \textbf{86.6} \\
\bottomrule
\end{tabular}
\endgroup
\end{table}

\section{Discussion}
\label{app:discussion}
\paragraph{Beyond layerwise control.}
Layerwise discretization removes the immediate intra-layer overhead of state-based adaptation, but a depth-$L$ model still requires up to $L$ explicit state-dependent interventions. In \Cref{sec:method}, we address this issue through an inexpensive offline similarity-guided grouping procedure, which provides an effective model-dependent strategy for reducing the number of control evaluations. However, such an offline, preprocessing scheme may not be equally suitable for every architecture or task. This raises a broader question: $``$can the locations of state interventions be identified directly through optimization, rather than prescribed by an offline grouping rule?$"$

This perspective is closely related to the classical \emph{maximum hands-off control} problem \citep{nagahara2015maximum}, which seeks control trajectories with minimal support while satisfying a prescribed control objective. Motivated by this sparsity-promoting principle, we consider a simple two-stage formulation. After training a layerwise controller, we introduce a learnable scalar gate $u_\ell$, initialized as 1 for each layer:
\begin{equation}
    \vz_\ell
    =
    \Phi_\ell(\vz_{\ell-1})
    +
    u_\ell g_\ell(\vz_{\ell-1}),
\end{equation}
and optimize
\begin{equation}
    \mathcal{L}
    =
    \mathcal{L}_{\mathrm{task}}
    +
    \lambda
    \sum_{\ell=1}^{L}|u_\ell|.
    \label{eq:sparse-control-motivation}
\end{equation}
The $\ell_1$ penalty encourages minimizing intervention without compromising the performance, allowing the optimization process itself to determine which control sites remain important, 
without assuming a priori that a particular layer is redundant.

\begin{figure}[t]
    \centering
    \includegraphics[width=\linewidth]{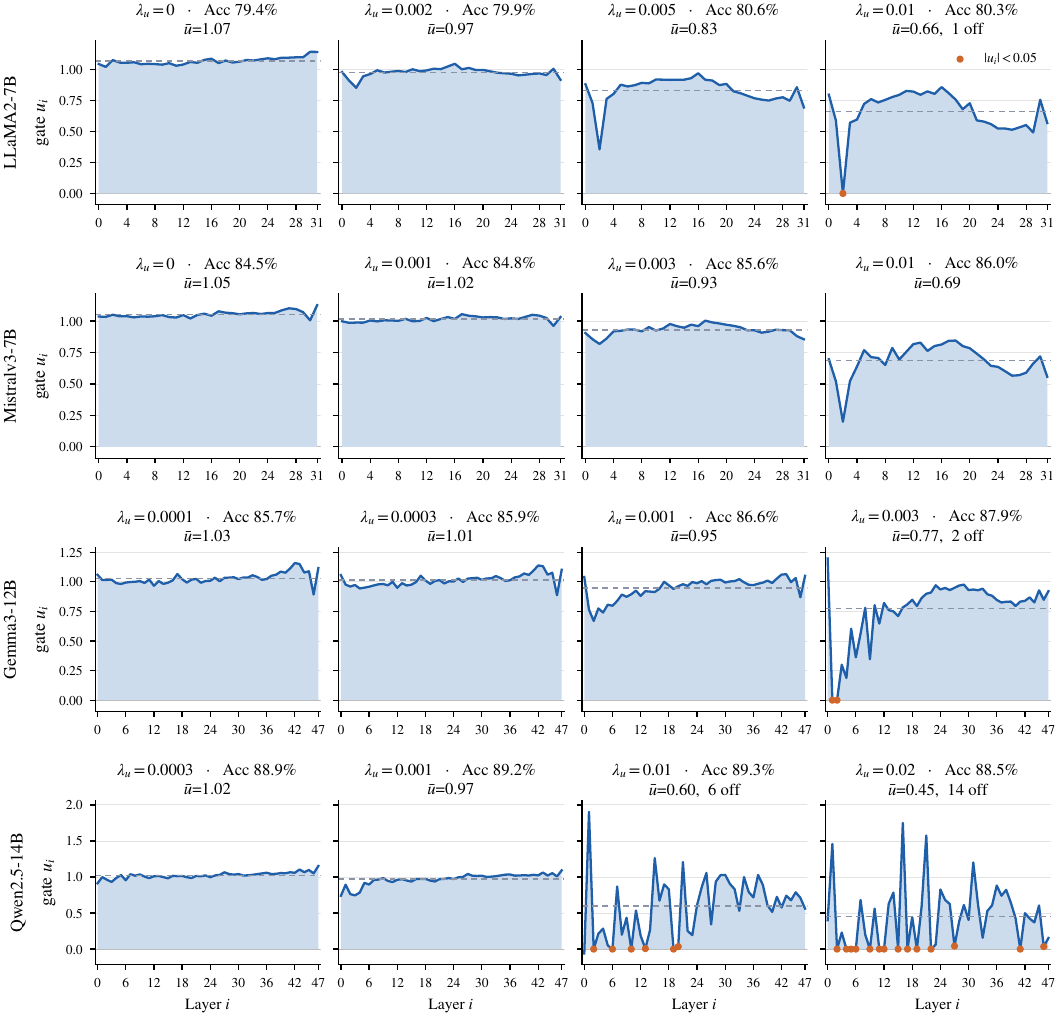}
    \caption{
    \textbf{Exploring learned sparse intervention through two-stage optimization.}
    Starting from a trained Layerwise Control model, we introduce learnable
    layer-wise gates $u_\ell$ and optimize them with an $\ell_1$ penalty controlled
    by $\lambda$. We report the resulting gate behavior together with the average
    accuracy over eight commonsense reasoning datasets across four model backbones.
    The heterogeneous sparsity patterns suggest that intervention importance is
    model-dependent and motivate future work on jointly learning where state-based
    controls should be applied. Such sparse intervention schemes may further narrow
    the inference-efficiency gap with mergeable weight-based adaptation and enable
    implementation-level optimizations that skip inactive control sites.
    }
    \label{fig:gate_u_vs_lambda_4models_xt8}
\end{figure}

We finetune over 3 epochs, learning rate 0.01, batch size/ micro batch size 16/ 8 for LLaMA2/ Mistralv3-7B-Instruct, 12/ 6 for Gemma3-12B-Instruct/ Qwen2.5-14B-Instruct. As shown in \Cref{fig:gate_u_vs_lambda_4models_xt8}, the learned intervention patterns vary substantially across backbones, suggesting that the need for control is inherently model-dependent. For some models and regularization strengths, only a subset of layers remains strongly active, while others retain more distributed control across depth. These observations suggest a more general direction in which intervention locations are learned jointly with adaptation, potentially replacing fixed grouping with data-driven sparse control placement. Such a formulation could further reduce inference overhead and provide a natural interface for implementation-level optimizations that exploit sparse intervention patterns. We leave the development of a fully joint and dynamically learned intervention scheme to future work.

\begin{table*}[ht]
\centering
\caption{\texttt{VTAB-1K} results evaluated by Top-1 accuracy. All methods fine-tune the comparable set of LoRA parameters on ViT-Tiny/Base models pre-trained on \texttt{ImageNet-21K} and subsequently fine-tuned on \texttt{ImageNet-1K}.}
\renewcommand\arraystretch{1.2}
\renewcommand\tabcolsep{2pt}
\small
\resizebox{\linewidth}{!}{
\begin{tabular}{cccccccc|cccc|cccccccc|c}
\toprule
\cellcolor[HTML]{FFFFFF}&
\multicolumn{7}{c|}{\textbf{Natural}}&
\multicolumn{4}{c|}{\textbf{Specialized}}&
\multicolumn{8}{c|}{\textbf{Structured}}&
\cellcolor[HTML]{FFFFFF} \\
\cmidrule(lr){2-8} \cmidrule(lr){9-12} \cmidrule(lr){13-20}
\rowcolor[HTML]{FFFFFF}
\multicolumn{1}{c}{\cellcolor[HTML]{FFFFFF}\textbf{Method}} &
\cellcolor[HTML]{FFFFFF}\rot{Cifar100} &
\cellcolor[HTML]{FFFFFF}\rot{Caltech101} &
\cellcolor[HTML]{FFFFFF}\rot{DTD} &
\cellcolor[HTML]{FFFFFF}\rot{Flower102} &
\cellcolor[HTML]{FFFFFF}\rot{Pets} &
\cellcolor[HTML]{FFFFFF}\rot{SVHN} &
\cellcolor[HTML]{FFFFFF}\rot{Sun397} &
\cellcolor[HTML]{FFFFFF}\rot{Camelyon16} &
\cellcolor[HTML]{FFFFFF}\rot{EuroSAT} &
\cellcolor[HTML]{FFFFFF}\rot{Resisc45} &
\cellcolor[HTML]{FFFFFF}\rot{Retinopathy} &
\cellcolor[HTML]{FFFFFF}\rot{Clevr-Count} &
\cellcolor[HTML]{FFFFFF}\rot{Clevr-Dist} &
\cellcolor[HTML]{FFFFFF}\rot{DMLab} &
\cellcolor[HTML]{FFFFFF}\rot{KITTI} &
\cellcolor[HTML]{FFFFFF}\rot{dSpr-Loc} &
\cellcolor[HTML]{FFFFFF}\rot{dSpr-Ori} &
\cellcolor[HTML]{FFFFFF}\rot{sNORB-Azi} &
\cellcolor[HTML]{FFFFFF}\rot{sNORB-Ele} &
\cellcolor[HTML]{FFFFFF}\textbf{Mean} \\
\midrule 
\multicolumn{21}{c}{\textbf{ViT-Tiny}} \\
\midrule

\cellcolor[HTML]{FFFFFF}{LoRA}
& 31.5
& 83.5
& 55.0
& 95.0
& 88.5
& 83.5
& 23.5
& 88.0
& 93.5
& 78.0
& 78.0
& 74.5
& 61.0
& 43.0
& 76.5
& 39.0
& 30.5
& 14.0
& \textbf{39.5}
& 61.9 \\

\rowcolor{gray!10}
\cellcolor[HTML]{FFFFFF}{DoRA}
& 32.0\up{0.5}
& 80.5\dn{3.0}
& \textbf{57.5}\up{2.5}
& 94.5\dn{0.5}
& 87.5\dn{1.0}
& \textbf{87.5}\up{4.0}
& 24.5\up{1.0}
& 88.0\up{0.0}
& 94.5\up{1.0}
& 77.0\dn{1.0}
& \textbf{81.0}\up{3.0}
& 75.5\up{1.0}
& 56.5\dn{4.5}
& \textbf{45.0}\up{2.0}
& 74.5\dn{2.0}
& 35.5\dn{3.5}
& 31.5\up{1.0}
& 15.0\up{1.0}
& 38.0\dn{1.5}
& 61.9\up{0.0} \\

\cellcolor[HTML]{FFFFFF}{MoDE}
& 35.0\up{3.5}
& 83.5\up{0.0}
& 53.0\dn{2.0}
& 95.0\up{0.0}
& 88.0\dn{0.5}
& 86.0\up{2.5}
& 28.0\up{4.5}
& 86.0\dn{2.0}
& 90.5\dn{3.0}
& \textbf{80.5}\up{2.5}
& 76.5\dn{1.5}
& 77.0\up{2.5}
& 58.5\dn{2.5}
& 42.5\dn{0.5}
& 80.0\up{3.5}
& 37.0\dn{2.0}
& 27.0\dn{3.5}
& 16.0\up{2.0}
& \textbf{41.5}\up{2.0}
& 62.2\up{0.3} \\

\rowcolor{gray!10}
\cellcolor[HTML]{FFFFFF}{MoLEx}
& 34.0\up{2.5}
& 88.0\up{4.5}
& 56.0\up{1.0}
& 90.5\dn{4.5}
& 86.0\dn{2.5}
& 85.5\up{2.0}
& 23.0\dn{0.5}
& \textbf{89.0}\up{1.0}
& \textbf{96.0}\up{2.5}
& \textbf{80.5}\up{2.5}
& 76.5\dn{1.5}
& 70.5\dn{4.0}
& 57.5\dn{3.5}
& \textbf{45.0}\up{2.0}
& 80.5\up{4.0}
& 36.5\dn{2.5}
& 29.0\dn{1.5}
& 15.0\up{1.0}
& 36.0\dn{3.5}
& 61.8\dn{0.1} \\

\cellcolor[HTML]{FFFFFF}{Control}
& 31.0\dn{0.5}
& 84.5\up{1.0}
& 55.5\up{0.5}
& 94.5\dn{0.5}
& 85.5\dn{3.0}
& 87.0\up{3.5}
& 25.0\up{1.5}
& 87.5\dn{0.5}
& \textbf{96.0}\up{2.5}
& 78.5\up{0.5}
& 76.5\dn{1.5}
& 69.5\dn{5.0}
& 58.0\dn{3.0}
& 40.0\dn{3.0}
& 76.0\dn{0.5}
& 37.5\dn{1.5}
& 31.5\up{1.0}
& 14.5\up{0.5}
& 39.5\up{0.0}
& 61.5\dn{0.4} \\

\rowcolor{gray!10}
\cellcolor[HTML]{FFFFFF}{MoC}
& \textbf{38.0}\up{6.5}
& 88.0\up{4.5}
& 55.0\up{0.0}
& \textbf{97.0}\up{2.0}
& 87.5\dn{1.0}
& 87.0\up{3.5}
& 27.0\up{3.5}
& 85.5\dn{2.5}
& 92.0\dn{1.5}
& 77.5\dn{0.5}
& 75.5\dn{2.5}
& 76.5\up{2.0}
& 56.5\dn{4.5}
& 40.5\dn{2.5}
& 78.0\up{1.5}
& 38.5\dn{0.5}
& 28.0\dn{2.5}
& 13.0\dn{1.0}
& 37.0\dn{2.5}
& 62.0\up{0.1} \\

\rowcolor{surfcolor}
\cellcolor{surfcolor}\textbf{SURF}
& \textbf{38.0}\up{6.5}
& \textbf{88.5}\up{5.0}
& \textbf{57.5}\up{2.5}
& \textbf{97.0}\up{2.0}
& \textbf{89.5}\up{1.0}
& 85.5\up{2.0}
& \textbf{29.5}\up{6.0}
& \textbf{89.0}\up{1.0}
& 94.5\up{1.0}
& 79.5\up{1.5}
& 79.0\up{1.0}
& \textbf{77.5}\up{3.0}
& \textbf{62.5}\up{1.5}
& 43.5\up{0.5}
& \textbf{82.5}\up{6.0}
& \textbf{41.0}\up{2.0}
& \textbf{32.0}\up{1.5}
& \textbf{18.0}\up{4.0}
& 37.5\dn{2.0}
& \textbf{64.3}\up{2.4} \\

\midrule 

\multicolumn{21}{c}{\textbf{ViT-Base}} \\
\midrule

\cellcolor[HTML]{FFFFFF}{LoRA}
& 66.0
& 96.0
& 62.0
& \textbf{99.5}
& \textbf{94.0}
& 89.0
& 49.0
& 89.5
& 96.0
& 85.0
& 77.5
& \textbf{86.5}
& 61.5
& 47.0
& 82.5
& \textbf{43.0}
& 35.0
& 18.0
& 42.0
& 69.4 \\

\rowcolor{gray!10}
\cellcolor[HTML]{FFFFFF}{DoRA}
& 64.0\dn{2.0}
& 95.5\dn{0.5}
& 62.5\up{0.5}
& \textbf{99.5}\up{0.0}
& 93.0\dn{1.0}
& 90.0\up{1.0}
& 48.5\dn{0.5}
& 87.5\dn{2.0}
& 96.0\up{0.0}
& 82.5\dn{2.5}
& 79.5\up{2.0}
& 84.0\dn{2.5}
& 60.5\dn{1.0}
& 46.5\dn{0.5}
& 84.5\up{2.0}
& 38.5\dn{4.5}
& 34.0\dn{1.0}
& 19.5\up{1.5}
& 43.0\up{1.0}
& 68.9\dn{0.5} \\

\cellcolor[HTML]{FFFFFF}{MoDE}
& 66.0\up{0.0}
& \textbf{97.0}\up{1.0}
& 62.0\up{0.0}
& 99.0\dn{0.5}
& \textbf{94.0}\up{0.0}
& 89.0\up{0.0}
& 48.5\dn{0.5}
& 89.5\up{0.0}
& 97.0\up{1.0}
& 85.0\up{0.0}
& 77.5\up{0.0}
& 83.0\dn{3.5}
& 60.0\dn{1.5}
& 44.5\dn{2.5}
& 84.5\up{2.0}
& 37.5\dn{5.5}
& 34.0\dn{1.0}
& 16.5\dn{1.5}
& 37.5\dn{4.5}
& 68.5\dn{0.9} \\

\rowcolor{gray!10}
\cellcolor[HTML]{FFFFFF}{MoLEx}
& 65.5\dn{0.5}
& \textbf{97.0}\up{1.0}
& 62.5\up{0.5}
& \textbf{99.5}\up{0.0}
& 93.0\dn{1.0}
& 87.5\dn{1.5}
& 48.5\dn{0.5}
& 90.0\up{0.5}
& 96.5\up{0.5}
& 85.0\up{0.0}
& 78.5\up{1.0}
& 81.5\dn{5.0}
& 63.0\up{1.5}
& 42.5\dn{4.5}
& 81.0\dn{1.5}
& 39.0\dn{4.0}
& 37.5\up{2.5}
& 16.0\dn{2.0}
& 39.0\dn{3.0}
& 68.6\dn{0.8} \\

\cellcolor[HTML]{FFFFFF}{Control}
& 63.0\dn{3.0}
& 96.0\up{0.0}
& 62.0\up{0.0}
& \textbf{99.5}\up{0.0}
& 92.5\dn{1.5}
& \textbf{91.5}\up{2.5}
& 47.0\dn{2.0}
& 90.0\up{0.5}
& 97.0\up{1.0}
& 85.5\up{0.5}
& \textbf{80.0}\up{2.5}
& 78.0\dn{8.5}
& 64.5\up{3.0}
& \textbf{49.0}\up{2.0}
& 82.5\up{0.0}
& 42.0\dn{1.0}
& 36.0\up{1.0}
& 18.5\up{0.5}
& 38.5\dn{3.5}
& 69.1\dn{0.3} \\

\rowcolor{gray!10}
\cellcolor[HTML]{FFFFFF}{MoC}
& \textbf{67.5}\up{1.5}
& 96.0\up{0.0}
& \textbf{64.0}\up{2.0}
& \textbf{99.5}\up{0.0}
& 93.0\dn{1.0}
& 91.0\up{2.0}
& \textbf{50.5}\up{1.5}
& 88.5\dn{1.0}
& 97.0\up{1.0}
& 85.0\up{0.0}
& 78.5\up{1.0}
& 84.5\dn{2.0}
& 65.5\up{4.0}
& 47.5\up{0.5}
& 83.0\up{0.5}
& 40.0\dn{3.0}
& 36.0\up{1.0}
& 16.5\dn{1.5}
& 38.0\dn{4.0}
& 69.6\up{0.2} \\

\rowcolor{surfcolor}
\cellcolor{surfcolor}\textbf{SURF}
& 67.0\up{1.0}
& \textbf{97.0}\up{1.0}
& 62.5\up{0.5}
& \textbf{99.5}\up{0.0}
& \textbf{94.0}\up{0.0}
& \textbf{91.5}\up{2.5}
& \textbf{50.5}\up{1.5}
& \textbf{90.5}\up{1.0}
& \textbf{98.0}\up{2.0}
& \textbf{86.0}\up{1.0}
& 79.5\up{2.0}
& 83.5\dn{3.0}
& \textbf{66.0}\up{4.5}
& 48.5\up{1.5}
& \textbf{85.0}\up{2.5}
& \textbf{43.0}\up{0.0}
& \textbf{40.0}\up{5.0}
& \textbf{22.5}\up{4.5}
& \textbf{44.5}\up{2.5}
& \textbf{71.0}\up{1.6} \\

\bottomrule
\end{tabular}
}
\label{table:vit_detailed_accuracy}
\end{table*}

